\pdfoutput=1
\documentclass{article}

\usepackage{arxiv}

\usepackage[utf8]{inputenc}
\usepackage[T1]{fontenc}
\usepackage[numbers,sort&compress]{natbib}
\usepackage{authblk}

\usepackage{float}
\usepackage{graphicx}
\usepackage{algorithm}
\usepackage{algpseudocode}
\usepackage{amsmath}
\usepackage[version=4]{mhchem}
\usepackage[]{caption}
\usepackage{siunitx}
\usepackage{multirow}
\usepackage{rotating}
\usepackage{longtable,tabularx}
\usepackage{comment}
\usepackage{xcolor}
\usepackage{soul}
\usepackage{enumitem}

\usepackage{amsfonts}

\usepackage{url}

\usepackage[]{xcolor}
\definecolor{RedOrange}{rgb}{1,0.27,0}

\algtext*{EndWhile}% Remove "end while" text
\algtext*{EndIf}% Remove "end if" text
\algtext*{EndFor}% Remove "end if" text
\algtext*{EndFunction}% Remove "end if" text

\usepackage[hidelinks]{hyperref}

\title{Trustworthy Agentic AI for High-fidelity Multidisciplinary Design Optimization of Aircraft}

\author{Ping He\thanks{Corresponding author: \texttt{phe@iastate.edu}}}
\author{Lean Fang}
\author{Jiawei Chen}
\author{Seth Zoppelt}
\author{Christian Psenica}
\affil{Department of Aerospace Engineering, Iowa State University}

\renewcommand{\shorttitle}{Trustworthy Agentic AI for High-fidelity Aircraft MDO}
\date{}

\begin{document}
\maketitle

\begin{abstract}
Agentic artificial intelligence (AI) is an emerging technology that leverages large language models (LLMs) to automate and orchestrate complex numerical simulation workflows. However, its application to high-fidelity aircraft design remains challenging because such workflows require repeated execution and coordination across heterogeneous design tools. Many existing agentic AI approaches are too open-ended to reliably manage complex design workflows, often leading to unconstrained and unpredictable agent actions, costly and unnecessary correction loops, and limited traceability and reproducibility. To address these challenges, this paper proposes a trustworthy agentic AI framework that bounds agent behavior through four principles: narrowly scoped agents for specific design tasks, strictly constrained agent actions, robust review and correction mechanisms, and fully transparent and reproducible workflows. The proposed framework enables end-to-end agentic design workflows that are initiated by user prompts and autonomously execute geometry modification, mesh generation, numerical simulation, optimization, and post-processing. The agent achieves near-100\% success rates in reproducibility and reliability tests, and its performance is insensitive to the LLM provider and version, with comparable reliability attained even by locally hosted LLMs. Other salient features include compatibility with remote computing environments, interactive visualization without transferring simulation data, extensibility to proprietary or in-house tools and applications, expert-guided design reasoning, and low LLM costs (only a few cents per task). The framework is demonstrated on a broad range of agent-automated analysis, design, and optimization tasks involving airfoils, wings, and customized full aircraft configurations. More advanced reasoning capabilities include mesh sensitivity analysis with experimental validation, rapid analysis of design tradeoffs, adaptive generation of surrogate-model training data, assessment of geometry parameterization complexity, and verification of optimized designs with refined meshes. The proposed framework is publicly available and lays the foundation for transforming next-generation aircraft design workflows through reliable, scalable, and autonomous AI agents.
\end{abstract}


\section{Introduction}
\label{sec_introduction}

Large language model (LLM)-based artificial intelligence (AI) agents are an emerging technology that can translate natural-language user prompts into concrete actions on computers.
By combining language understanding with structured tool use, these agents can perform tasks such as sending emails, scheduling meetings, modifying code, and drafting or revising text.
More importantly, they can automate multi-step engineering workflows that would otherwise require substantial manual coordination across software tools and analysis steps.
This capability can reduce human effort in routine setup, execution, and reporting tasks, while making advanced computational workflows more accessible, scalable, and less dependent on continuous human supervision.

Agentic AI has already been applied to analysis-oriented workflows for engineering systems, where the main goal is to automate numerical simulation, physics analysis, or scientific discovery.
Early work in this area focused on CFD automation within the OpenFOAM framework.
\citet{chu2025openfoamgpt} developed a computational fluid dynamics (CFD) agent, OpenFOAMGPT, which uses retrieval-augmented generation to map user requests to simulation configuration and execution steps, and \citet{chu2025openfoamgpt2} extended this line of work to a specialized multi-agent workflow with separate pre-processing, simulation, and post-processing roles, together with an emphasis on end-to-end reliability and reproducibility.
Related efforts explored different ways of structuring the CFD workflow itself.
For example, \citet{wang2025cfdagent} proposed a zero-shot multi-agent system that begins from natural-language or visual input, uses the hybrid text-to-3D diffusion model Point-E for geometry generation, performs automatic meshing, runs an immersed-boundary flow solver, and returns post-processed aerodynamic results and visualizations.
In contrast, \citet{zhang2026chatcfd} emphasized structured knowledge and reasoning for end-to-end CFD automation, particularly for more difficult OpenFOAM setup decisions that are not handled reliably by generic prompting alone.
Other studies concentrated on workflow modularity and configuration generation.
\citet{pan2025foamagent2} presented Foam-Agent 2.0 as a composable OpenFOAM automation framework in which meshing, case setup, job submission, and visualization are exposed as coordinated agent services, whereas \citet{pan2025foamgpt} focused more narrowly on fine-tuning an LLM on OpenFOAM cases so that the agent can generate more executable CFD input files from natural-language instructions.
The broader organization of such systems has also been reviewed by \citet{pan2026automatingcfd}, who summarized how LLM-based multi-agent architectures are being assembled for CFD automation across case setup, solver execution, and workflow management.
Beyond direct workflow execution, studies have focused on how language models should interface with simulation software in a more structured and reliable way.
\citet{shenoy2026naturallanguage} proposed an intermediate-representation compiler that translates natural language into validated CFD problem descriptions before deterministic conversion to solver-ready inputs.
At the software-integration level, \citet{zhang2026toolrosetta} and \citet{di2026code2mcp} addressed the tool-access problem by converting existing repositories into structured, agent-usable services, including Model Context Protocol (MCP)-compatible interfaces.
Agentic AI has also been explored for broader scientific discovery tasks beyond direct case execution.
In turbulence modeling, \citet{liu2025autoturb} used LLMs for automatic algebraic model discovery, while \citet{yang2025turbulence} treated the LLM as an iterative collaborator that proposes, revises, and reasons about wall-model formulations under different flow conditions. \citet{chen2026automated} leverages LLM reasoning to develop new length scales for detached eddy simulations (DES).
For turbulence-physics discovery, \citet{chen2026physminer} developed PhysMiner, which combines triple-decomposition-based flow analysis, literature-guided reasoning, and iterative review to extract physical mechanisms and generate turbulence-modeling recommendations from CFD data.
Moving into adjacent physics domains, \citet{xiao2026combustion} developed a literature-aware and self-corrective agent for combustion-modeling workflows that combines domain literature knowledge with repeated execution and correction of CFD-based modeling tasks.
At a larger scientific-workflow scale, \citet{vinuesa2026pde} investigated agentic exploration of parameterized PDE spaces, \citet{pan2026aicfdscientist} coupled literature-guided ideation, validated CFD execution, physics verification from rendered flow fields, and figure-grounded manuscript writing within a single discovery-oriented loop, and \citet{karniadakis2026graft} studied self-improving agentic teams for autonomous discovery of numerical algorithms and scientific solution strategies across multiple domains.

Beyond analysis and discovery, recent studies have also begun to apply agentic AI directly to engineering design and optimization.
Some of this work has focused on aerodynamic design workflows for lifting surfaces.
\citet{cinar2025specializedagentic} proposed a specialized agentic AI framework that generates, executes, and analyzes aerodynamic optimization scripts for aircraft wing design using OpenAeroStruct~\cite{jasa2018opensource}, while \citet{idesign2026conversational} developed a conversational agent for airfoil and wing studies that performs geometry generation, meshing, CFD analysis, optimization, and design visualization from natural-language user requests.
Other studies have broadened the scope to more general engineering design tasks.
\citet{ahmed2024concept} evaluated vision-language models across conceptual design, CAD-related tasks, topology optimization, manufacturability assessment, and other multimodal engineering activities, and \citet{ahmed2025caragents} then moved more directly into agentic design by proposing a multi-agent framework for aesthetic and aerodynamic car development that combines styling operations, shape generation, CFD meshing, simulation, and performance assessment.
Their recent work \cite{Stewart2026TOAgents} further developed a multi-agent framework for topology optimization that translates natural-language design preferences into optimization inputs and iteratively refines designs.
In more optimization-centered settings, \citet{mi2026airfoilagent} used multi-agent collaboration, aerodynamic knowledge retrieval, and optimization reasoning to improve airfoil aerodynamic performance through an LLM-guided design process.
\citet{zhang2025mdoagent} expanded the design perspective to a broader multidisciplinary design optimization workflow by connecting natural-language intent, parametric CAD modeling, engineering analysis such as finite element analysis (FEA), and iterative optimization within one agent-driven loop.
Related work by \citet{Zhu2026MecSOAgent} introduced an LLM-based multi-agent framework that translates natural-language engineering requirements into executable optimization workflows.
The same trend extends to other design domains: \citet{karniadakis2026risk} developed a risk-aware set-based engineering design framework in which multiple coordinated agents explore and prune candidate airfoil designs under uncertainty, \citet{jiang2026uav} applied agentic AI to multi-UAV trajectory optimization by coordinating the components needed for trajectory planning, and \citet{du2026turboagent} demonstrated an autonomous multi-agent framework for turbomachinery aerodynamic design that links requirement analysis, geometry generation, performance prediction, optimization, and high-fidelity CFD validation.
\citet{Wu2026LLM} further investigated LLM-driven aerodynamic optimization for airfoils and three-dimensional transonic compressor rotors.
\citet{Zheng2025CSTLLM} enhanced the class-shape transformation (CST) parameterization method for aerodynamic shape optimization using LLMs.
\citet{fang2027agentic} developed an agentic AI framework for aircraft conceptual design that integrates models of various fidelity levels, including sizing methods, vortex-lattice solvers, and CFD simulations.

Although the above studies demonstrate rapidly growing capability, the focus in engineering is increasingly moving from whether an agent can automate a workflow to whether its outputs can be trusted and used in research or product development.
In high-consequence applications such as aircraft design, unconstrained or unpredictable agent actions, excessive correction loops, weak verification, and limited workflow traceability or reproducibility can all undermine confidence in the final result, even when the agent appears to complete the task successfully.
To address the above challenge, we propose a trustworthy agentic AI framework built on four principles: narrowly scoped agents for common aircraft design tasks, strictly constrained agent actions, robust review and correction mechanisms, and fully transparent and reproducible workflows.
The proposed framework aims to enable an end-to-end agentic aircraft design workflow, initiated from a user prompt and capable of autonomously executing geometry modification, mesh generation, simulation, optimization, and post-processing.
We will also systematically evaluate the reproducibility and reliability of the agent across different LLM providers and versions, including locally hosted LLMs.
To demonstrate the framework, we will conduct agent-automated analysis, design, and optimization for airfoils, wings, and customized full aircraft configurations.
Beyond workflow automation, we will demonstrate expert-guided analysis and design reasoning capabilities, such as mesh sensitivity analysis with experimental validation, rapid analysis of design tradeoffs, adaptive generation of surrogate-model training data, assessment of geometry parameterization complexity, and verification of optimized designs with refined meshes.
The proposed framework is publicly available, together with detailed installation instructions and tutorials.\footnote{\url{https://dafoam.github.io/ai-agent-overview.html}}

The remainder of this paper is structured as follows.
Section~\ref{sec_method} introduces the proposed framework and its core software architecture.
Section~\ref{sec_results} presents representative workflows and discusses how the framework supports trustworthy and scalable MDO automation.
The final section summarizes the main conclusions and future directions.

\section{Method}
\label{sec_method}

This section describes the proposed trustworthy agentic AI framework for high-fidelity aircraft MDO.
We first present the overall framework architecture, then introduce the execution logic that governs agent behavior, and finally describe the key workflow components and how they interact to support reliable, transparent, and reproducible agentic aircraft design workflows.

\subsection{Overall agentic AI framework}
\label{sec_method_framework}

\begin{figure*}[!t]
  \centering
  \includegraphics[width=0.9\linewidth]{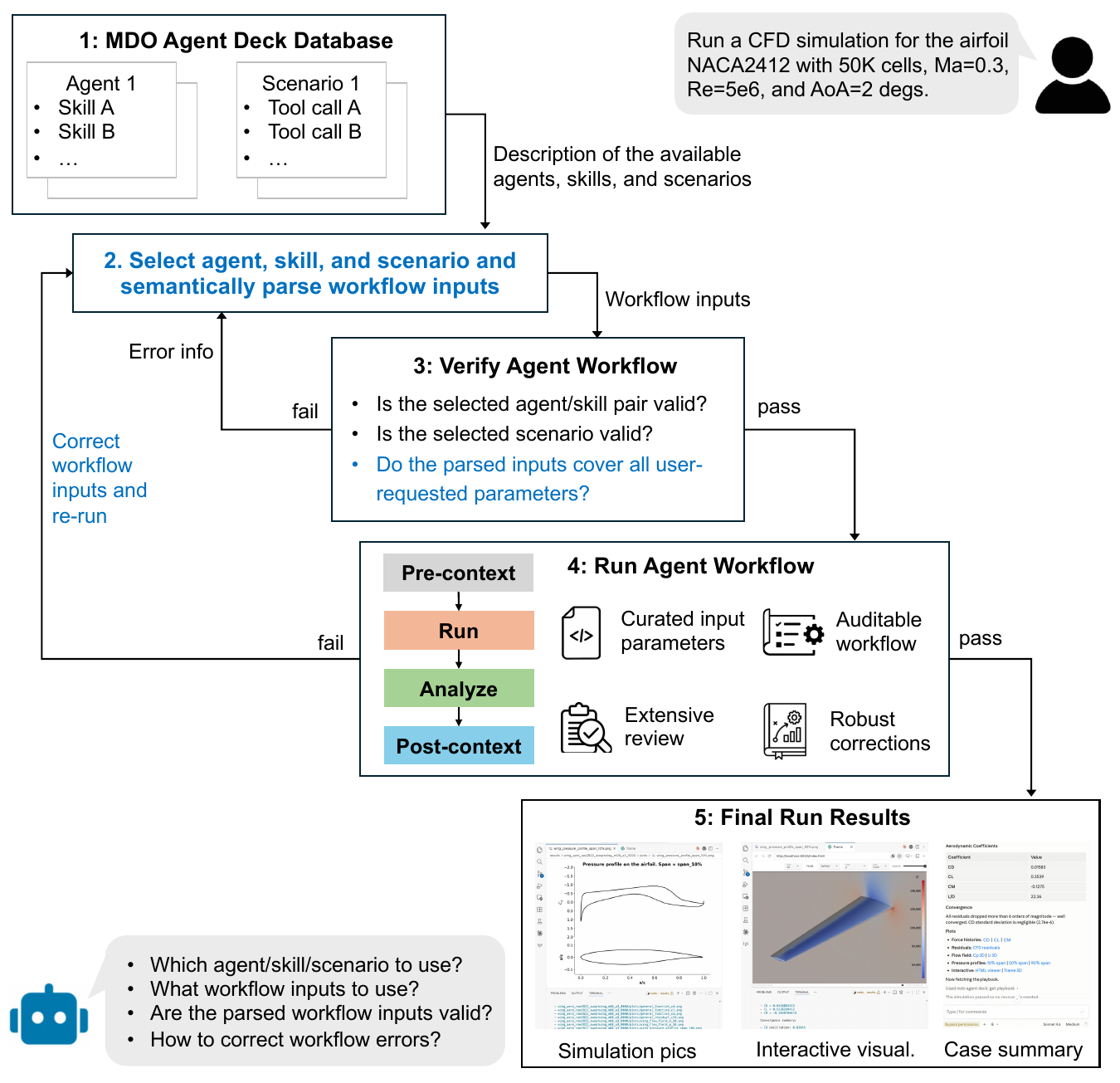}
  \caption{Overall architecture of the proposed trustworthy and scalable agentic AI framework for aircraft aerodynamic and aerostructural design. Cyan text indicates steps requiring agent reasoning, while black text indicates deterministic workflow steps.}
  \label{fig_overall_framework}
\end{figure*}

Figure~\ref{fig_overall_framework} illustrates the overall architecture of the proposed trustworthy agentic AI framework for aircraft aerodynamic and aerostructural design.
The framework follows a fixed workflow from a user prompt to the final engineering result.
Based on the user's prompt, the agent deck first selects the most relevant agent, skill, and scenario from the MDO Agent Deck database.
Here we define domain-specific agents for narrowly scoped design problems involving airfoils, wings, and aircraft. Each agent is equipped with skills such as generating CFD meshes, running CFD simulations, and performing aerodynamic optimization.
The scenario includes predefined workflows for common tasks, such as running one simulation with one skill, running multiple simulations with one skill, or running multiple simulations with prerequisite and downstream skills.
As elaborated later in this section, the agentic framework maximizes the use of predefined, deterministic steps while minimizing the agent's reasoning effort to maximize reliability. In an end-to-end workflow, the agent is responsible only for deciding: (1) which agent–skill pair to use, (2) which scenario to use, (3) what input parameters to provide for that scenario, and (4) how to follow the provided instructions to correct the scenario inputs if a skill encounters an error. All remaining steps in the workflow are fully deterministic.

To be more specific, the agent first reads the description of available agents, skills, and scenarios (Step 1 in Fig.~\ref{fig_overall_framework}). 
Then, it interprets the user's prompt and selects the skill and scenario that best match the requested task. It also reads the input descriptions associated with the selected skill and semantically maps the parameters specified by the user into the input format required by the scenario workflow (Step 2).
The inputs of each skill are divided into standard and advanced. Standard inputs are commonly used design-related parameters, such as the Mach number, whereas advanced parameters are less frequently modified settings, such as the number of mesh smoothing iterations. To save context length, the agent always reads the standard input descriptions, whereas the advanced parameter descriptions are loaded only when the user explicitly requests one.
Before executing the workflow, the agent sends the selected skill, scenario, and parsed inputs to the workflow verification tool (Step 3). This tool verifies that the selected skill and scenario are valid and, critically, that the parsed inputs are fully consistent with the user's request. This verification step ensures that the agent does not omit, add, or modify any user-specified input in a way that could misrepresent the user's intent.
If the verification passes, the agent executes the predefined steps in the selected scenario workflow fully deterministically (Step 4). Once the workflow is completed, the agent returns the final results to the user, including simulation figures, access to an interactive visualization server, and a summary of the completed case (Step 5).

For example, if a user asks, ``Run a CFD simulation for the NACA2412 airfoil with 50K cells, Ma=0.3, Re=5e6, and AoA=2 degs," the framework first identifies the \texttt{airfoil} agent, the \texttt{run-cfd-simulation} skill together with its prerequisite \texttt{generate-cfd-mesh} skill, and the \texttt{single-skill-with-prereq-single-run} scenario that best matches the request.
The framework then semantically parses the user-specified parameters into the scenario inputs as \texttt{airfoil\_profile=naca2412}, \texttt{mach\_number=0.3}, \texttt{reynolds\_number=5e6}, \texttt{mesh\_cells=50000}, and \texttt{angle\_of\_attacks=2}. Next, the workflow verification tool confirms that the selected agent, skills, scenario, and parsed inputs are valid and fully consistent with the user's request. Upon successful verification, the job is passed to the run-workflow tool, which first copies a case template from the agent's assets folder and then executes the predefined commands for mesh generation and CFD simulation using the verified inputs.
If mesh generation or CFD simulation encounters an error, the issue is detected by the review components embedded in the predefined workflow. The agent then follows predefined post-context instructions to adjust only the necessary inputs, for example, by increasing mesh smoothing to address poor mesh quality or preparing a better initial condition to improve CFD convergence. The workflow is then re-executed according to the predefined procedure.
Once the run passes all required checks, the framework uses pre-defined scripts to generate the final results for the user, including a case summary containing $C_D$, $C_L$, and $C_M$, function and residual convergence histories, flow-field contours, pressure profiles, and an interactive visualization server for exploring the computed flow fields.

\subsection{Four principles for agent trustworthiness}
\label{sec_method_principle}

As discussed in the introduction, the proposed framework is built on four principles to promote agent trustworthiness in aircraft design workflows.

\textbf{Principle 1: Narrowly scoped, domain-specific agents.}
At the highest level, the framework is organized as an MDO agent deck that exposes a database of agents, skills, and scenarios. Each agent is designed for a narrowly scoped application domain, such as airfoils, wings, or full aircraft configurations, rather than giving a single general-purpose agent broad and unconstrained access to all available tools.
The skill set includes common aircraft design tasks such as CFD mesh generation, CFD simulation, and aerostructural optimization.
If a user request does not match any supported agent-skill combination in the framework, the system does not attempt open-ended execution outside its predefined scope.
For example, if a user requests a CFD simulation for a flapped airfoil but no corresponding skill exists in the framework, the agent terminates the workflow and returns a clear unsupported-task message rather than attempting ad hoc modifications to the configuration files.
This scoped-agent design is important for engineering design because it reduces ambiguity and uncertainty in tool selection, narrows the range of possible agent actions, and makes the resulting workflow easier to verify and debug than a more general-purpose open-ended agent architecture such as those explored in \citet{chu2025openfoamgpt2,pan2025foamagent2,pan2026aicfdscientist,zhang2025mdoagent}.
The limitation is that new capabilities must be explicitly implemented as new agents or skills with predefined workflows, but this tradeoff is worthwhile in high-consequence engineering design applications where reliability, verifiability, and controlled execution are more important than unrestricted flexibility.
Currently, the framework supports three agents: airfoil, wing, and aircraft, and we are working to extend its capabilities to additional agents.

\begin{figure*}[!t]
  \centering
  \includegraphics[width=0.99\linewidth]{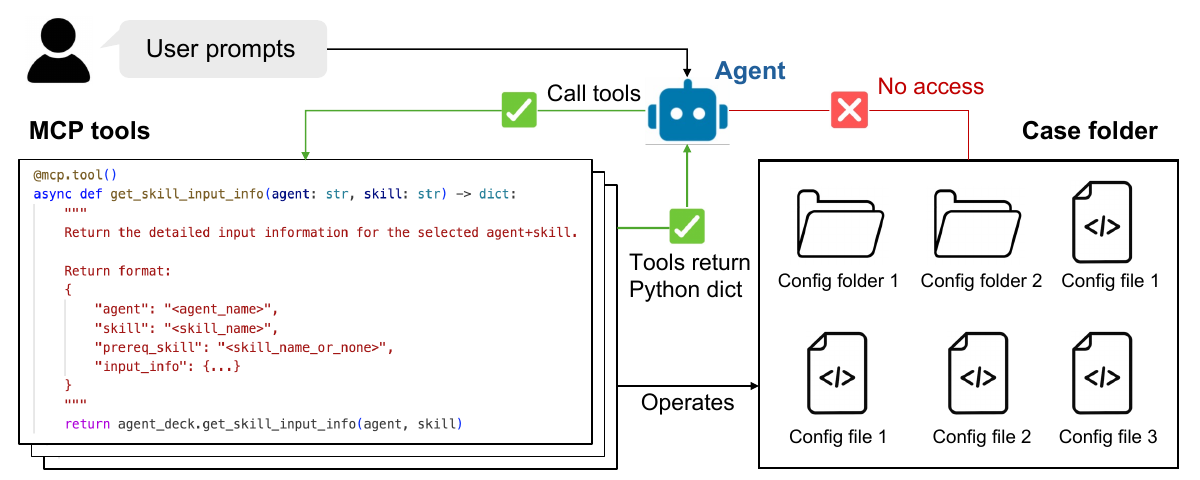}
  \caption{Schematic of constrained agent actions. The agent interacts with the MCP tools by selecting which tool to call and specifying the corresponding input values. After each tool call, the agent receives only the tool output in the form of a Python dictionary and uses this information to determine the next tool call. The agent does not directly access or modify the configuration files or scripts in the case directory; these interactions are handled exclusively by the MCP tools.}
  \label{fig_restricted_actions}
\end{figure*}

\textbf{Principle 2: Strictly constrained agent actions.}
The second principle is to intentionally limit agent freedom in order to maximize reliability. In general, giving an agent more freedom can increase flexibility, but it also makes the result less reliable and more difficult to control. Conversely, tighter constraints reduce flexibility but provide a more dependable foundation for engineering design workflows in which correctness and consistency are more important than open-ended exploration.
Many existing agentic workflows rely primarily on context-based instructions together with case templates, while leaving the agent broad freedom to modify configuration files and decide how intermediate steps should be executed. In engineering applications, this level of freedom can make agent behavior difficult to predict and reproduce, can lead to unnecessary or excessive correction loops when the agent explores suboptimal setup or recovery paths, and can make it difficult to audit exactly what was changed during execution~\cite{edwards2026agentic}.
To avoid these issues, our framework uses a combination of context-based instructions and deterministic predefined workflows, while intentionally minimizing the former and maximizing the latter, as mentioned in Sec.~\ref{sec_method_framework} and shown in Fig.~\ref{fig_overall_framework}. Although context is still used to interpret the user request and select the appropriate skill, the actual execution is constrained to predefined scripts and interfaces rather than open-ended agent actions. Accordingly, the agent is not designed to directly read or modify configuration files; instead, it generates and executes predefined scripts whose input arguments are semantically parsed from the user prompt. The same philosophy is applied to auxiliary tasks such as log parsing and result extraction, for which the framework provides dedicated scripts rather than allowing the agent to write its own parsing or post-processing scripts. 
In implementation, these constraints are enforced through Model Context Protocol (MCP) tools, as illustrated in Fig.~\ref{fig_restricted_actions}. The MCP tools are Python functions with predefined inputs and outputs. Based on the user's request, the selected scenario defines the required sequence of MCP-tool calls. The agent then determines the input values for each call but cannot inspect or modify the underlying commands implemented within the MCP tools. Instead, the MCP tool reads or modifies the case configuration files and scripts in a predefined and controlled manner. After each tool call, the agent receives only a concise Python dictionary containing the MCP tool output and uses this information to determine the next action; the agent does not directly read the log or raw data generated by the tool call. Preventing the agent from directly accessing the case configuration files and raw data significantly reduces the context length and improves reliability and reproducibility.

\textbf{Principle 3: Robust review and correction.}
This principle addresses the core trustworthiness question of whether an agent-produced result can be evaluated and relied upon by an engineer. Our approach is to require the agent developer to define, in advance, the same review criteria, quality thresholds, and diagnostic outputs that a human user would normally examine when running the case manually. The framework then returns this information to the user in a structured form so that the basis for accepting or rejecting the result is explicit and deterministic rather than implicit and stochastic.
For example, in CFD mesh generation, the framework will report the number of mesh cells together with mesh-quality metrics such as maximum non-orthogonality, skewness, and aspect ratio. For CFD simulations, it will report residual-drop levels, force-oscillation magnitudes, and other convergence indicators. Accordingly, the developer defines a pair of pass and warning thresholds for each criterion, as summarized in Table~\ref{tab_review_criteria}. Each criterion is classified as pass, warning, or fail, and the overall status of a run is set by its worst criterion; any NaN or Inf value in the solution is an automatic failure. A warning status is explicitly reported to the user together with the offending metric, while the workflow continues, so the user can decide whether the result is acceptable. A fail status stops the workflow and triggers the predefined correction procedure described below.
In addition to these quantitative review criteria, the agent generates plots that support visual inspection, such as zoomed mesh views in regions prone to mesh failure, time histories of aerodynamic forces, residual traces, pressure profiles, and pressure or velocity contours. These outputs are not extra decoration; they are the same types of checks that an engineer would typically use to judge whether the case has run properly. 
The correction strategy follows the same philosophy. Many existing agents rely on open-ended correction loops in which the agent uses its own built-in knowledge and reasoning to modify failed cases and repeatedly try new recovery paths. Although flexible, that approach is less deterministic, can require many correction iterations, and can significantly increase both runtime and token cost. In contrast, our framework predefines a limited set of common failure modes together with specific recovery instructions for each one. As in Principle 2, the agent is not allowed to directly edit configuration files during correction; instead, it can only follow the prescribed recovery logic, adjust scenario input parameters, and rerun the workflow. If the observed failure mode is not covered by the post-context, the agent terminates and reports the failure rather than attempting an unvalidated fix. The limitation is that previously unseen failures will not be automatically resolved, but this tradeoff is worthwhile because it preserves a controlled and auditable correction process that follows the same predefined engineering workflow a human developer would manually set up.

\begin{table}[!t]
\centering
\small
\caption{Default review criteria and thresholds used to classify each run as pass, warning, or fail. The overall status of a run is set by its worst criterion. Residual drops are measured in orders of magnitude (log$_{10}$) from the initial residual, and the minimum drop over all solved fields is used. All thresholds are advanced parameters that can be modified by the user.}
\begin{tabular}{l l l l l}
\hline
Skill & Criterion & Pass & Warning & Fail \\
\hline
\multirow{4}{*}{CFD mesh} & Max non-orthogonality & $\le 70^\circ$ & $70^\circ$--$80^\circ$ & $> 80^\circ$ \\
 & Max skewness & $\le 4$ & 4--6 & $> 6$ \\
 & Max aspect ratio & $\le 10^3$ & $10^3$--$10^4$ & $> 10^4$  \\
\hline
\multirow{2}{*}{Steady CFD} & Min residual drop & $\ge 6$ & 3--6 & $< 3$ \\
 & Std of $C_D$ & $\le 10^{-4}$ & $10^{-4}$--$0.05$ & $> 0.05$ \\
\hline
Unsteady CFD & Max $|$slope$|$ of $C_D$, $C_L$ tail & $\le 10^{-5}$ & $10^{-5}$--$10^{-3}$ & $> 10^{-3}$ \\
\hline
\multirow{5}{*}{Aerostructural} & Coupling rel./abs. residual & $\le$ tol. & $\le 10^{2}\times$tol. & $> 10^{2}\times$tol. \\
 & $|\Delta C_D|$ between coupled iterations & $\le 10^{-5}$ & $10^{-5}$--$10^{-3}$ & $> 10^{-3}$ \\
 & $|\Delta C_L|$ between coupled iterations & $\le 10^{-4}$ & $10^{-4}$--$10^{-2}$ & $> 10^{-2}$ \\
 & Max std of $C_D$, $C_L$, $C_M$ & $\le 10^{-4}$ & $10^{-4}$--$0.05$ & $> 0.05$ \\
 & KS failure index & $\le 1$ & -- & $> 1$ \\
\hline
\multirow{5}{*}{Optimization} & Objective reduction & $\ge 5\%$ & 1\%--5\% & $< 1\%$ \\
 & Final feasibility & $\le 10^{-4}$ & $10^{-4}$--$10^{-2}$ & $> 10^{-2}$ \\
 & EGO constraint violation & $\le$ tol. & $\le 10\times$tol. & $> 10 \times$tol. \\
 & Min flow residual drop & $\ge 6$ & 3--6 & $< 3$ \\
 & Min adjoint residual drop & $\ge 5$ & 3--5 & $< 3$ \\
\hline
\end{tabular}
\label{tab_review_criteria}
\end{table}

\textbf{Principle 4: Full transparency and reproducibility.}
This final principle provides another important foundation for trustworthiness by making the agent workflow fully inspectable and repeatable. In engineering design, trust is strengthened when users can see exactly what the agent did, what information it used, and how the final result was produced, rather than treating the agent as a black box.
To support transparency, the framework generates a workflow JSON file that records the sequence of tool calls, the order in which they were executed, and the input parameters selected for each skill. If the user prompt does not specify a required input, the workflow record also makes clear when a default value from the skill definition was used. In addition, the framework records the key returned values from each skill execution, such as mesh-quality metrics, force oscillation measures, and other diagnostic outputs used in the review process described above. This record allows the user to trace how the workflow progressed from the original prompt to the final outputs and to inspect the exact evidence used by the agent when deciding whether a case passed or failed.
The framework also stores intermediate execution state in a state JSON file that would otherwise be lost after the agent session ends. This feature is especially important for long-running engineering jobs on high-performance computing (HPC) systems, where a simulation may take hours to finish. In such cases, a user can leave the agent session and later resume it after the job completes, at which point the saved state allows the framework to recover the previous context and continue from the last completed step rather than restarting the workflow from the beginning.
To support reproducibility, the framework translates the semantically parsed user request into bash scripts with predefined formats and deterministic execution logic, rather than allowing the agent to freely generate scripts with unpredictable structures and behaviors. In this sense, the agent itself is primarily executing an ordered set of bash scripts rather than carrying out hidden actions that cannot be reproduced. After the workflow finishes, the user can rerun these scripts directly to reproduce the same case setup and results outside the agent environment. Users can also manually inspect the workflow and state JSON files, and the generated bash scripts to verify the workflow logic in detail. This feature improves not only reproducibility but also practical usability, because the agent leaves behind explicit execution templates that users can directly reuse, customize, and extend for their own applications, outside of the agent environment. The limitation is that this approach is best suited to workflows that can be expressed explicitly through predefined steps, scripts, and recorded states, and is therefore less natural for ad hoc or loosely structured tasks. But this tradeoff is worthwhile because it gives both routine and advanced users a clear basis for inspection, debugging, reuse, and trust.

\subsection{Salient capabilities of the agentic AI framework}
\label{sec_method_features}

In addition to the trustworthiness principles described above, the proposed framework provides several practical capabilities that are important for real-world engineering design workflows.

\textbf{End-to-end agentic design workflow.}
As shown in Table~\ref{table_capability}, a central capability of the proposed framework is that it supports the entire high-fidelity aircraft design process end to end, starting from geometry creation and mesh generation, through aerodynamic or aero-structural analysis and optimization, to final post-processing and visualization, all initialized from natural-language user prompts without requiring manual intervention.
This end-to-end capability removes the burden of manually chaining together heterogeneous design tools, such as CAD models, CFD or FEA solvers, optimizers, and post-processing tools, and eliminates common sources of human error at the interface between tools. Moreover, the end-to-end workflow makes advanced high-fidelity MDO capabilities accessible to designers who may not have deep expertise in every tool in the toolchain, since the underlying complexity of mesh generation, adjoint sensitivity analysis, and coupled multidisciplinary simulation is handled automatically by the predefined skills described in Section~\ref{sec_method_components}. Finally, because the workflow is executed autonomously once initiated, designers can efficiently explore many design studies, such as different geometries, flow conditions, or optimization formulations, and focus their engineering judgment on interpreting the returned case summaries, diagnostic plots, and visualizations rather than on the tedious details of how to operate each individual tool or troubleshoot tool-use errors.

\begin{table}[!t]
\small
\centering
\caption{Salient capabilities of the proposed end-to-end agentic framework, all controlled via natural-language prompts.}
\begin{tabular}{>{\raggedright\arraybackslash}p{0.25\linewidth} p{0.74\linewidth}}
\hline
Capabilities & Description \\
\hline

\textbf{Geometry Creation} & \vspace{-0.08in}
\begin{itemize}[leftmargin=*, nosep, topsep=-0pt]
    \item {Airfoil}: Arbitrary airfoil profiles from the UIUC airfoil database
    \item {Wing}: Prescribed sectional profiles, twist, chord, span, sweep, and dihedral
    \item {Aircraft}: Customized baseline aircraft configurations including wings, fuselages, and tails, supporting modifications to profiles, twist, chord, span, sweep, dihedral, and relative component positioning
\end{itemize}
\\

\vspace{0.05in}
\textbf{Mesh Generation} & \vspace{0.1in}
\begin{itemize}[leftmargin=*, nosep, topsep=-0pt]
    \item {Airfoil/Wing CFD}: Extruded volume meshes with prescribed cell counts and $y^+$
    \item {Aircraft CFD}: Snappy volume meshes with prescribed cell counts and prism layers
    \item {Wingbox FEA}: Arbitrary numbers of ribs, spars, and shell elements with prescribed chordwise and spanwise extents
\end{itemize}
\\

\vspace{0.05in}
\textbf{Aerodynamic and Aerostructural Analysis} & \vspace{0.1in}
\begin{itemize}[leftmargin=*, nosep, topsep=-0pt]
    \item CFD/FSI simulations at arbitrary angles of attack, Reynolds numbers, Mach numbers (incompressible to supersonic), and geometry parameter values.
    \item Steady and unsteady simulations with the SA and $k-\omega$ SST turbulence models
    \item CFD/FSI simulations at prescribed fixed lift coefficients
\end{itemize}
\\

\vspace{0.05in}
\textbf{Aerodynamic and Aerostructural Design Optimization} & \vspace{0.1in} 
\begin{itemize}[leftmargin=*, nosep, topsep=-0pt]
    \item Drag and mass minimization using selected design variables, e.g., airfoil shape, twist, span, chord, dihedral, relative wing position, and wingbox thickness
    \item Design constraints including wing lift, volume, thickness, area, leading-edge radius, pitching moment, stability margin, root bending moment, camber curvature, force balance, and wingbox material failure and buckling.
    \item Single-point and multipoint optimization
    \item Gradient-based (e.g., UNO) and gradient-free (e.g., EGO) optimizers
\end{itemize} 
\\

\vspace{0.05in}
\textbf{Post-processing} & \vspace{0.1in} 
\begin{itemize}[leftmargin=*, nosep, topsep=-0pt]
    \item Case summaries of key performance metrics, e.g., drag, lift, and constraint violations
    \item Static plots, such as convergence history of objective and constraint functions, design variables, residual, optimality, and feasibility, flow-field contours, sectional pressure distributions, spanwise wing geometry and lift distributions, and wingbox stresses
    \item Interactive server-based mesh and field visualization for remote viewing without downloading raw simulation data
\end{itemize} 
\\

\vspace{0.05in}
\textbf{Advanced Capabilities} & \vspace{0.1in} 
\begin{itemize}[leftmargin=*, nosep, topsep=-0pt]
    \item Mesh convergence analysis and validation
    \item Adaptive sample generation for surrogate modeling
    \item Rapid analysis of design trade-offs
    \item Evaluate the impact of geometry parameterization complexity
    \item Assess coarse-mesh optimization results
\end{itemize} 
\\

\hline
\end{tabular}
\label{table_capability}
\end{table}

\textbf{Customized full aircraft geometry.}
Although the airfoil and wing agents operate on predefined parametric geometry templates, the aircraft agent additionally supports fully customized initial aircraft geometries. The framework allows a user to supply their own baseline aircraft CAD geometry in the OpenVSP~\cite{mcdonald2022open} format. The agent can interpret the user prompt and modify geometric parameters such as span, sweep, twist, and dihedral, and then conduct analysis or design optimization.
This capability highlights an important flexibility of the aircraft agent: rather than being restricted to a small library of predefined configurations, users can bring essentially any existing OpenVSP aircraft model, whether a conventional transport, an unconventional configuration, or a proprietary in-house design, into the agentic workflow and immediately apply the full range of CFD analysis and optimization capabilities to it through simple prompt-driven interaction. 
Because the aircraft agent accepts any OpenVSP geometry, it can in principle be applied beyond aircraft to other OpenVSP-representable aerodynamic geometries, such as ground or sea vehicles, using the same prompt-based CFD analysis and optimization workflow.

\textbf{Local and remote workflow compatibility.}
The framework is designed to work on both local computers and remote high-performance computing (HPC) systems. Rather than providing computation through a separate hosted web service, the framework is installed directly in the user's computing environment together with the required engineering design tools. Consequently, all simulations are executed on user-controlled hardware, whether that is a workstation or an HPC cluster. For HPC usage, both the computational software and the agent framework can be installed on the head node, and the LLM command-line interface can be launched there to submit and manage jobs. Alternatively, when supported by the chosen LLM interface (currently only the Claude Desktop App), the agent interaction can remain on the local machine while the actual engineering computation is executed remotely on the HPC system.

\textbf{Insensitivity to LLM familiarity and version.}
Because the framework minimizes context-based reasoning and maximizes deterministic workflow execution, its performance is much less sensitive to the specific large language model (LLM) being used. The LLM does not need detailed prior knowledge of the underlying computational tools, solver syntax, or configuration files, because the developer has already predefined the workflow logic, commands, and correction procedures. This is particularly important for in-house solvers or internal toolchains that are not publicly documented and therefore are unlikely to be well represented in LLM training data. As a result, our agentic workflow can operate more consistently across different model families, such as Gemini, Claude, or Codex, and is less vulnerable to behavioral changes when the backend LLM is upgraded or replaced. Moreover, the framework is built on the Model Context Protocol (MCP) and requires only a single agent orchestrator, without relying on provider-specific multi-agent capabilities. This lightweight architecture makes the framework broadly compatible with different LLM clients and providers that support MCP, further improving its portability and long-term maintainability. From a practical standpoint, this portability also allows users to seamlessly adopt the framework with their existing LLM provider subscription plan. 

\textbf{Complete local deployment without internet access.}
The framework also supports a fully local deployment mode for users with strict security or data-governance requirements. In this setting, the engineering tools, workflow logic, execution records, and generated scripts remain entirely on local or institutional computing resources, and the framework can be connected to a locally hosted LLM rather than an externally web-hosted model. This capability is important for industrial, government, or proprietary design environments in which users may not want to expose geometry, simulation setups, design studies, or performance data to external services. By avoiding any required internet connection, the framework enables agentic engineering workflows in security-sensitive settings while preserving the same deterministic execution logic.

\textbf{Interactive visualization without raw data transfer.}
In addition to returning static figures, the framework provides two lightweight HTML-based visualization services for post-processing and result inspection. The first is an image-gallery interface that collects the figures generated during the agent workflow. The second is an interactive visualization server implemented using Trame~\cite{Jourdain2025Trame}, which allows users to rotate the view, zoom in and out, select different flow-field quantities, inspect mesh structure, adjust transparency, and perform other common post-processing operations directly from a browser. A key advantage is that these capabilities can be used directly on HPC systems without downloading large raw simulation files to a local machine. In other words, users can inspect the results immediately through a lightweight web-browser interface while the underlying data remain on the remote compute system. Further details for this interactive visualization capability are provided in Fig.~\ref{fig_trame} and the accompanying discussion.

\textbf{Scalability and extensibility.}
Although the execution of a given workflow is intentionally constrained, the framework is designed to be straightforward for developers to extend. Users can modify the pre-context and post-context files to update running logic, review criteria, or correction rules, and these files are written in a human-readable Markdown format so that the workflow definition remains accessible rather than buried inside source code. More broadly, users can follow the same design pattern to create new agents and skills for additional applications, including proprietary in-house solvers that may be completely unseen by the LLM. This extensibility again follows from the same core design choice discussed above: because the framework relies on predefined workflows rather than tool-specific LLM knowledge, new capabilities can be added by explicitly defining the workflow instead of depending on the model to already understand the solver. This makes the framework scalable not only across problem sizes, but also across new engineering domains and computational toolchains. As evidence of this extensibility, the same framework has already been adapted to support UAV mission design and aircraft propeller analysis agents~\cite{zoppelt2027agentic,psenica2027agentic}.

\textbf{Expert-guided design reasoning.}
Beyond executing prescribed workflows, the framework supports higher-level analysis and design tasks, such as mesh sensitivity studies, design tradeoff analysis, surrogate training data generation, and the reformulation of optimization problems (see the advanced capabilities in Table~\ref{table_capability}). These tasks combine deterministic tool execution with expert-guided heuristic reasoning, i.e., agent reasoning that is guided by expert-defined, text-based instructions rather than relying solely on the LLM's built-in knowledge.
All simulations are still executed through the predefined skills, scenarios, and review procedures deterministically. In contrast, the reasoning built on top of these results, such as deciding how many cases to run, comparing results across cases, and drawing conclusions, is performed by the agent. To limit the associated risk of hallucination, agent-generated post-processing is restricted to visualizing data already produced by the deterministic workflows, e.g., overlaying pressure profiles of different cases, rather than performing new computations on raw simulation data.
The guidance for this reasoning comes from a \textit{playbook}, i.e., a human-readable and editable Markdown file in which the developer or user defines, for each advanced task, which scenario to use, how to set up the cases, what to plot, and which criteria to use for concluding. This approach preserves deterministic execution while enabling the flexibility for open-ended analysis.

\textbf{Low-cost agentic execution.} A key practical benefit of the proposed framework is its low LLM token usage and the associated API cost. In our tests with cloud-based frontier LLMs (see Sec.~\ref{sec_method_eval}), a typical prompt-to-result workflow cost can be as low as a few cents. This is important because context-intensive agentic workflows can incur substantially higher costs when solver documentation, configuration files, execution logs, and reasoning histories are repeatedly included in the LLM context. Prior CFD-agent studies, including OpenFOAMGPT, have identified token cost as an important practical consideration \cite{chu2025openfoamgpt}.
The low token cost of our framework is enabled by three design choices. First, we maximize deterministic workflow execution and minimize LLM decision-making. Once the agent selects the appropriate agent--skill--scenario combination and parses the user inputs, most subsequent operations follow predefined workflow logic. As a result, a typical request requires only about six MCP tool calls, limiting the number of LLM inference cycles.
Second, we deliberately minimize the context provided to the LLM. The agent does not directly read large solver logs, configuration files, or raw simulation outputs. Instead, deterministic workflow components process these data internally and return only short, structured dictionaries containing information needed for the next decision, such as execution status, detected errors, and quantities of interest. This reduces both token usage and the amount of information the agent must reason about. As a side benefit, the compact context window (around 40K tokens) also reduces memory requirements for local LLMs, making deployment on modest hardware more practical.
Third, the consistent agent performance demonstrated in the evaluation section allows the framework to use lower-cost frontier models rather than the most expensive models available. Because solver-specific knowledge, workflow logic, and correction procedures are encoded in the framework, budget frontier models can reliably execute the constrained workflow at substantially lower per-token rates. Together, the small number of MCP calls, compact context, and use of lower-cost models reduce the API cost to only a few cents, enabling the agent to serve as a practical interface for routine engineering analysis.

\subsection{Computational components}
\label{sec_method_components}

\begin{figure*}[!t]
  \centering
  \includegraphics[width=0.99\linewidth]{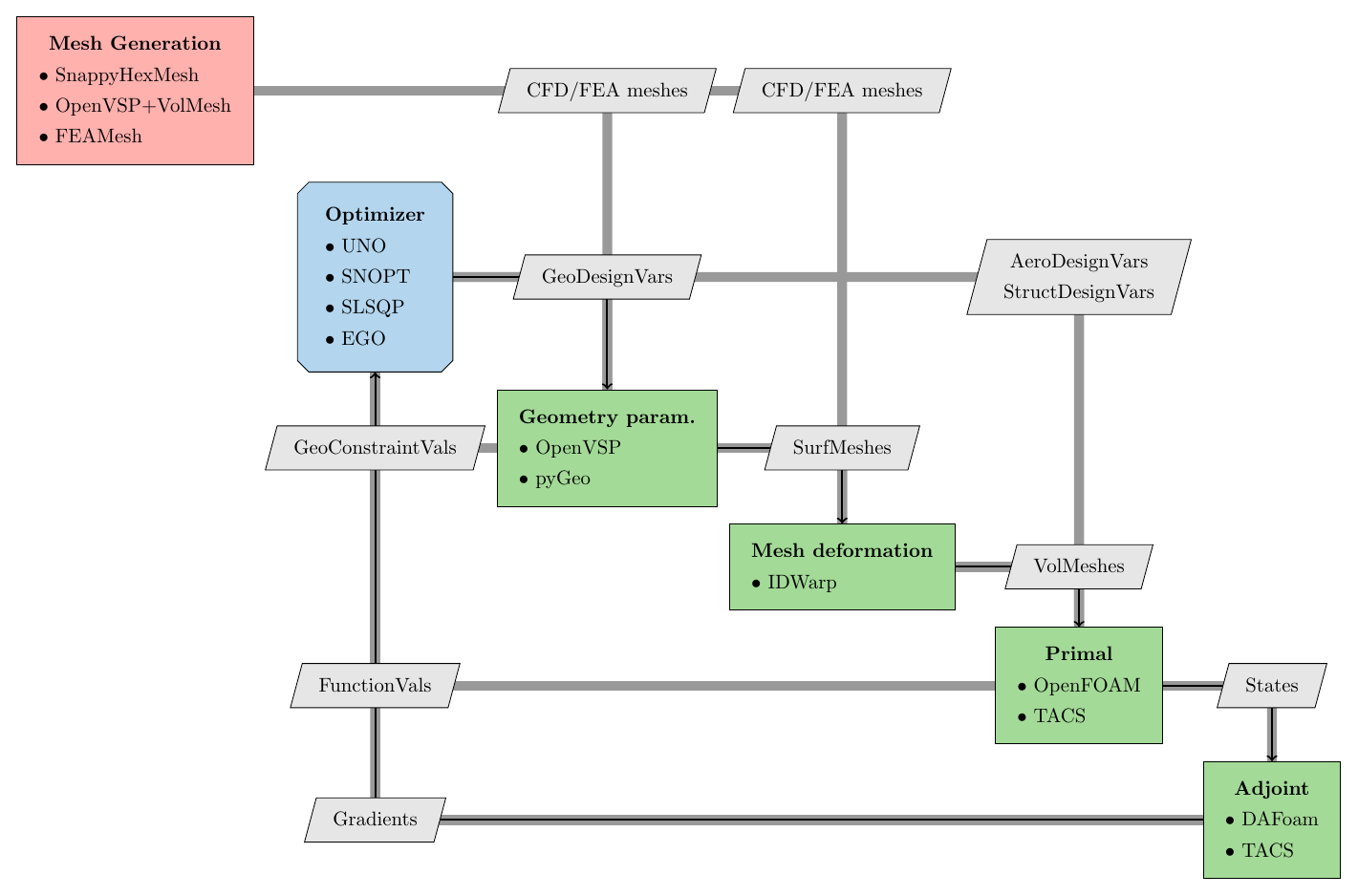}
  \caption{The aircraft analysis, design, and optimization workflow in the agentic AI framework. The diagonal blocks are components, and the off-diagonal blocks are data transfer. All the above components are controlled by the AI agents.}
  \label{fig_compute}
\end{figure*}

This subsection describes the computational components that perform the engineering analyses after the agent translates the user request into a predefined workflow. Figure~\ref{fig_compute} illustrates the aircraft analysis, design, and optimization workflow using the extended design structure matrix (XDSM) format~\cite{lambe2012extensions}. The diagonal blocks represent computational components, while the off-diagonal blocks indicate data transfers between components.

The workflow begins with a preprocessing stage in which the CFD and FEA meshes are generated. For the aircraft agent, the CFD volume mesh is generated using OpenFOAM's built-in \texttt{snappyHexMesh} utility. For the airfoil and wing agents, we use OpenVSP to generate the surface mesh and develop a \texttt{VolMesh} utility to extrude the corresponding volume mesh. We also develop a \texttt{FEAMesh} utility to generate the structural FEA mesh.
At the beginning of each optimization iteration, the optimizer assigns the current geometric design variables to the geometry parameterization component, which is based on OpenVSP and wrapped through pyGeo~\cite{hajdik2023pygeo}. This component receives the CFD/FEA meshes and updates the surface mesh and evaluates geometric constraints, such as thickness and volume constraints. The deformed surface mesh is subsequently transferred to the volume-mesh deformation component IDWarp~\cite{secco2021efficient}, which updates the CFD volume mesh accordingly.
The updated volume mesh, together with the aerodynamic and structural design variables provided by the optimizer, is then passed to the primal analysis component. This component supports both aerodynamic and aerostructural analyses using the OpenFOAM~\cite{jasak2007openfoam} and TACS~\cite{kennedy2014parallel} solvers. The resulting objective and constraint function values are returned to the optimizer.
When a gradient-based optimizer is used, the adjoint component is subsequently executed. Using the state variables obtained from the primal analysis, the adjoint solvers compute the gradients of the objective and constraint functions with respect to the design variables. These gradients are then passed back to the optimizer. After receiving the function values and, when required, their gradients, the optimizer updates the design variables and proceeds to the next iteration. The following subsections provide detailed descriptions of the individual computational components in the framework.

\subsubsection{Mesh generation.}

The framework supports two mesh-generation modes for CFD: the OpenFOAM built-in \texttt{snappyHexMesh} and an in-house agent-integrated mesh generator. The aircraft agent uses \texttt{snappyHexMesh} to handle more complex three-dimensional configurations, while the airfoil and wing agents use the in-house mesh generator for cases in which the geometry and topology are simpler. For the \texttt{snappyHexMesh} workflow, the agent does not build the mesh logic from scratch; instead, it fills in predefined meshing controls such as refinement levels, boundary-layer settings, and related quality parameters.

For the built-in mesh-generation workflow, the agent first defines the surface mesh refinement in the OpenVSP geometry, and then exports the geometry as a Plot3D surface mesh. This representation provides a structured surface description for simple cases, although for the wing the OpenVSP-exported Plot3D surface contains locally collapsed faces near the wing tip. To handle this, our in-house mesher first reads the Plot3D surface, collapses degenerate faces, merges duplicate vertices, rebuilds a watertight surface representation, and reorients the faces so that the surface normals are globally consistent. We then treat the surface as an unstructured mesh.

The volume mesh is then generated using an explicit diffusion-based extrusion procedure in \texttt{VolMesh}. Compared with implicit hyperbolic extrusion~\cite{secco2021efficient}, the explicit extrusion is simpler to implement and does not need to solve an equation for each extruded layer. Starting from the cleaned surface mesh, the code computes face normals, nodal normals, and node-neighbor smoothing stencils, and then marches the surface outward layer by layer to form the volume mesh. The layer spacing follows a geometric progression defined by the first-layer thickness $d_0$, total march distance $L$, and number of layers $N$:
\begin{equation}
d_k = d_0 r^{k-1},
\end{equation}
where the growth ratio $r$ is chosen to satisfy
\begin{equation}
\sum_{k=1}^{N} d_k = L.
\end{equation}
The node coordinates are then updated layer by layer through an explicit marching step,
\begin{equation}
\mathbf{x}^{\,k} = \mathbf{x}^{\,k-1} + d_k \mathbf{s}^{\,k},
\end{equation}
where $\mathbf{x}^{\,k}$ is the node location at layer $k$, $d_k$ is the extrusion distance for that layer, and $\mathbf{s}^{\,k}$ is the extrusion-direction vector.

To construct $\mathbf{s}^{\,k}$, the mesher first recomputes the raw nodal normals on the current front and then applies explicit neighbor-based smoothing (diffusion) over a selected $R$-ring neighbor graph. Let $\mathbf{n}_{\mathrm{raw}}^{\,k}$ denote the raw nodal normal field on layer $k$. The smoothing procedure starts from
\begin{equation}
\tilde{\mathbf{n}}_{i}^{\,0} = \mathbf{n}_{i,\mathrm{raw}}^{\,k},
\end{equation}
and for smoothing sweep $m+1$ the diffused normal at node $i$ is updated by blending its current value with an area-weighted average of its neighbors,
\begin{equation}
\tilde{\mathbf{n}}_{i}^{\,m+1} =
(1-\omega)\tilde{\mathbf{n}}_{i}^{\,m}
+ \omega
\frac{\sum_{j \in \mathcal{N}_R(i)} a_j \tilde{\mathbf{n}}_{j}^{\,m}}
{\sum_{j \in \mathcal{N}_R(i)} a_j},
\end{equation}
where $\omega$ is the relaxation factor, $\mathcal{N}_R(i)$ is the chosen $R$-ring neighbor stencil, and $a_j$ is the nodal area weight. After each sweep, the updated normals are renormalized to unit length. After $M$ smoothing sweeps, the final diffused normal is defined as
\begin{equation}
\mathbf{n}_{\mathrm{diff},i}^{\,k} = \tilde{\mathbf{n}}_{i}^{\,M}.
\end{equation}
The final extrusion direction is then obtained by blending the raw and diffused normal fields,
\begin{equation}
\mathbf{s}^{\,k} = (1-\beta_k)\mathbf{n}_{\mathrm{raw}}^{\,k} + \beta_k \mathbf{n}_{\mathrm{diff}}^{\,k},
\end{equation}
where $\mathbf{n}_{\mathrm{diff}}^{\,k}$ is the diffused normal field and the diffusion weight $\beta_k$ increases with marched distance. In the current implementation, the default relaxation factor is $\omega=1.0$, the default number of smoothing sweeps is $M=10$, and the default neighbor-ring depth is $R=10$. Therefore, each smoothing sweep replaces the current nodal direction with the full weighted neighbor average before renormalization, and the repeated sweeps determine how strongly the normal field is diffused. Larger $M$ generally produces a smoother extrusion direction and can improve robustness and reduce non-orthogonality, but it can also oversmooth the mesh and weaken the local geometric fidelity. Likewise, larger $R$ makes the smoothing more global, whereas smaller $R$ keeps the update more local and shape-preserving.

The diffusion weight $\beta$ is based on the cumulative marched distance $D_k$. Let $d_s$ denote the user-defined diffusion-onset distance. We use $\beta_k=0$ for $D_k \le d_s$, $\beta_k=1$ for $D_k \ge 2d_s$, and a smooth exponential ramp in the transition region.
By default, $d_s = 0.02c_{\mathrm{ref}}$, where $c_{\mathrm{ref}}$ is the reference chord. Therefore, the extrusion direction $\mathbf{s}^{\,k}$ is not simply the surface normal, but a blended direction that becomes progressively more diffused away from the wall. A smaller $d_s$ activates diffusion earlier and tends to improve outer-layer smoothness, whereas a larger $d_s$ preserves wall-normal behavior over a greater portion of the boundary-layer region.

During this extrusion process, the mesher evaluates layer quality using diagnostics such as minimal cell volume and maximum non-orthogonality. If a trial layer produces negative-volume cells or exceeds the prescribed non-orthogonality threshold, the same layer is retried with a more diffusive update by increasing the number of smoothing sweeps $M$ and, when needed, reducing the neighbor-ring size $R$ to change the locality of the smoothing stencil. Once all cells in the current extruded layer meet the prescribed quality criteria, the extrusion advances to the next layer.

For structural simulation, we have developed an agent-integrated in-house mesh generator (\texttt{FEAMesh}) that receives user-defined inputs such as the number of ribs and spars in the wing and the chord and spanwise extent of the wingbox. Based on these inputs, the mesher first constructs the internal rib-and-spar layout of the wingbox and then projects this layout in the vertical direction onto the upper and lower wing surfaces. It subsequently generates shell-element meshes for the wingbox structure using this projected layout. The resulting structural mesh is written in BDF format for subsequent finite-element analysis, as described in the following subsection.

\subsubsection{Optimizer}

The framework currently supports two classes of optimization methods: gradient-based and gradient-free. In both cases, the agent does not formulate an optimization problem in an open-ended manner. Instead, it maps the user request to a predefined optimization setup, including the objective function, design variables, and constraints. The aerodynamic optimization only supports drag as the objective function, while the aero-structural optimization can use drag, wing mass, or a combination of them as the objective. Physical constraints include lift, pitching moment, static stability margin, and structural failure. Geometry constraints include volume, thickness, area, and airfoil leading edge radius. The design variables include airfoil or wing shape parameters, such as sectional shape, twist, span, sweep, pitch, center of gravity (for stability constraint only), and structural sizing variables.

For gradient-based optimization, the framework primarily relies on \texttt{pyOptSparse}~\cite{wu2020pyoptsparse}, which provides access to several large-scale nonlinear optimization algorithms. In the current implementation, we support UNO~\cite{VanaretLeyffer2026,VanaretMontoison2026}, SNOPT~\cite{gill2005snopt}, and SLSQP~\cite{kraft1988softwareslsq}. Among these, UNO and SLSQP are open-source options, whereas SNOPT is commercial; in our experience, SNOPT often provides the most robust performance for the types of constrained aerodynamic and aero-structural optimization problems considered here. UNO offers the flexibility to combine different optimization strategies, including interior-point and sequential quadratic programming (SQP) methods. Therefore, UNO is used as the default optimizer with a configuration designed to mimic SNOPT, namely, an SQP method coupled with a merit-function-based line search.
Because the aerodynamic and structural solvers provide analytic derivatives through the adjoint-based workflow described above, these optimizers can be applied efficiently even when the number of design variables is large. This makes the gradient-based approach particularly suitable for high-fidelity design optimization problems in which many geometry and structural parameters must be changed simultaneously.

\begin{algorithm}[!t]
\begin{algorithmic}[1]
\label{alg1}
\caption{Constrained efficient global optimization for CFD-based shape optimization}
\Require OpenMDAO problem object \texttt{prob}, initial DOE sample size $N_{\mathrm{DOE}}$, number of max EGO optimization $N_{\mathrm{EGO}}$, and number of EI multi-start $N_\mathrm{start}$
\Ensure Best feasible design $\boldsymbol{x}^{*}$

\State $f(\boldsymbol{x})$, $\boldsymbol{x}$, 
$\boldsymbol{c}^{L}$, $\boldsymbol{c}^{N} \gets \texttt{prob}$
\Comment{Get opt. formulation from the OpenMDAO object}

\State $\boldsymbol{X}_{\mathrm{DOE}} 
\gets \mathrm{CondLHS}(N_{\mathrm{DOE}},
\boldsymbol{x}^{L},\boldsymbol{x}^{U},\boldsymbol{c}^{L})$
\Comment{Conditional LHS to ensure linearly feasiblity}

\State $\mathcal{X}_{\mathrm{valid}}\gets\emptyset$
\Comment{Initialize valid sample database}

\For{$\boldsymbol{x}_i \in \boldsymbol{X}_{\mathrm{DOE}}$} \Comment{Generate init DOE samples}
    \State $(f_i,\boldsymbol{c}^{N}_i)
    \gets\mathrm{CFD}(\boldsymbol{x}_i)$
    \Comment{Run CFD and check validity}

    \If{sample is valid}
        \State $\mathcal{X}_{\mathrm{valid}}
        \gets\mathcal{X}_{\mathrm{valid}}
        \cup\{(\boldsymbol{x}_i,f_i,\boldsymbol{c}^{N}_i)\}$
        \Comment{Store valid DOE sample}
    \EndIf
\EndFor

\For{$n=1:N_{\mathrm{EGO}}$} \Comment{EGO main loop}

    \State $\hat{f}\gets\mathrm{Kriging}(\mathcal{X}_{\mathrm{valid}})$
    \Comment{Fit objective surrogate}

    \State $\hat{c}^{N}_i\gets
    \mathrm{Kriging}(\mathcal{X}_{\mathrm{valid}}),
    \quad i=1,\ldots,N_c$
    \Comment{Fit nonlinear constraint surrogates}

    \State $\boldsymbol{X}_\mathrm{start} \gets\mathrm{CondLHS}(N_{\mathrm{start}}, \boldsymbol{x}^{L},\boldsymbol{x}^{U},\boldsymbol{c}^{L})$
    \Comment{Generate feasible multistart points}

    \For{$j=1:N_{\mathrm{start}}$} \Comment{Multi-start EI maximization loop}
    \State $\displaystyle
    \boldsymbol{x}_{\mathrm{EI}}
    \gets
    \max_{\boldsymbol{x}} \mathrm{EI}(\boldsymbol{x})$
    \Comment{Constrained EI optimization to find infill points}

    \Statex \hspace{0.4in}
    $\displaystyle
    \text{s.t.}\quad
    \boldsymbol{x}^{L}\leq\boldsymbol{x}\leq\boldsymbol{x}^{U},
    \hspace{0.1in}
    \boldsymbol{c}^{L}(\boldsymbol{x})\leq\boldsymbol{0},
    \hspace{0.1in}
    \hat{\boldsymbol{c}}^{N}(\boldsymbol{x})\leq\boldsymbol{0}
    $
\EndFor

    \State $(f_{\mathrm{EI}},
    \boldsymbol{c}^{N}_{\mathrm{EI}})
    \gets\mathrm{CFD}(\boldsymbol{x}_{\mathrm{EI}}^{\mathrm{best}})$
    \Comment{Run CFD for the best infill point}

    \If{Mesh or CFD is invalid}

        \State $\displaystyle
        \boldsymbol{x}_{v}
        \gets
        \min_{\boldsymbol{x}\in\mathcal{X}_{\mathrm{valid}}}
        \left\|
        \boldsymbol{x}-\boldsymbol{x}_{\mathrm{EI}}^\mathrm{best}
        \right\|_2$
        \Comment{Find nearest valid sample}

        \While{Mesh or CFD is invalid}
            \State $\boldsymbol{x}_{\mathrm{EI}}^\mathrm{back}
            \gets
            \mathrm{Backtrack}
            (\boldsymbol{x}_{\mathrm{EI}}^\mathrm{best},\boldsymbol{x}_{v})$
            \Comment{Backtrack toward valid sample}

            \State $(f_{\mathrm{EI}},
            \boldsymbol{c}^{N}_{\mathrm{EI}})
            \gets\mathrm{CFD}(\boldsymbol{x}_{\mathrm{EI}}^\mathrm{back})$
            \Comment{Re-evaluate backtracked design}
        \EndWhile

    \EndIf

    \State $\mathcal{X}_{\mathrm{valid}}
    \gets\mathcal{X}_{\mathrm{valid}}
    \cup\{(\boldsymbol{x}_{\mathrm{EI}},
    f_{\mathrm{EI}},
    \boldsymbol{c}^{N}_{\mathrm{EI}})\}$
    \Comment{Update valid sample database}

\EndFor

\State $\displaystyle
\boldsymbol{x}^{*}
\gets
\min_{
\boldsymbol{x}
\in\mathcal{X}_{\mathrm{valid}},
\,
\boldsymbol{c}^{N}\leq\boldsymbol{0}}
(f)$
\Comment{Return best feasible design}

\end{algorithmic}
\end{algorithm}

For gradient-free optimization, we developed our own constrained efficient global optimization (EGO) optimizer, built around the Kriging surrogate and Latin-hypercube sampling utilities provided by the Surrogate Modeling Toolbox (SMT)~\cite{bouhlel2019pythonsurrogate}. This development is motivated by the fact that, without appropriate geometric constraints such as minimum-thickness requirements, both the initial design of experiments (DOEs) sampling and subsequent EGO infill steps can generate invalid geometries, resulting in poor-quality meshes and failed CFD simulations. Overall, our implementation follows the standard EGO algorithm~\cite{jones1998efficient}: a Kriging surrogate is fit to the objective from a set of sampled designs, and new infill points are sequentially selected by maximizing the expected improvement (EI) criterion using a multistart SLSQP optimization, as shown in Algorithm 1. However, we introduce key modifications to better support constrained shape optimization, which is not natively handled by the standard SMT EGO implementation: 

\begin{itemize}
    \item Equality and inequality constraints that are linear functions of the design variables, such as geometric relationships between design variables, are identified from the OpenMDAO setup and their analytical expression $c(x)=Ax+b$ is enforced in every sampling and infill step; 

    \item The initial DOEs and every multistart initial guess for the EI maximization are generated using a sequential conditional Latin-hypercube construction that guarantees linear feasibility. In this approach, the design variables are assigned values one at a time, and the allowed range for each variable is dynamically recomputed on the fly, rather than fixed to that variable's own bounds. This avoids the drawbacks of the two common alternatives: (a) simple filtering, which becomes highly inefficient or fails outright when the feasible region is a narrow band, and (b) projection, which distorts the sample by pushing points toward the edges of the feasible region rather than preserving their intended spread. Our conditional construction instead remains both feasible and well spread throughout the feasible design space, even when the feasible region is narrowly banded; 

    \item Each nonlinear constraint is represented by its own Kriging surrogate trained alongside the objective, and its predicted mean is imposed directly as a constraint when maximizing EI, rather than folded into the objective through a penalty term. 

    \item If an invalid mesh quality or failed CFD simulation is encountered during the initial DOE, the corresponding sample is discarded. During the EGO infill stage, if a proposed design produces a poor mesh quality or a failed CFD simulation, the design is iteratively backtracked toward the nearest known valid sample until a valid CFD solution is obtained. 

    \item Each CFD simulation can be computationally expensive and therefore benefits from parallel execution. To accommodate this, once a new infill point is identified, its design variables are broadcast to all MPI ranks, which then collectively perform the CFD simulation in parallel. The surrogate training is also parallelized by distributing the Kriging models of the objective and nonlinear constraints across the MPI ranks, with each rank training its assigned models before all trained models are gathered to every rank. Similarly, the multistart EI maximization is parallelized by distributing its initial guesses across the MPI ranks and gathering the resulting candidates before selecting the best infill point. 

    \item The gradients of the EI and nonlinear constraint surrogates with respect to all design variables are computed analytically in a single pass, which significantly accelerates the multistart EI maximization; 

    \item For problems with many design variables, the standard Kriging model, which has one length-scale hyperparameter per design variable, becomes expensive to train. In this case, the user can choose Kriging with partial least squares (KPLS)~\cite{bouhlel2016improving}, which reduces the number of hyperparameters to a few principal components and significantly speeds up the training. 

\end{itemize}
The above constrained EGO improves the robustness of aerodynamic shape optimization, and it is particularly useful for full-aircraft design problems in which the user wants to modify geometric intersections, such as the wing--fuselage junction, where gradient-based parameterization and sensitivity propagation are difficult to apply. In addition, our EGO algorithm exhibits good computational scalability.  For example, in a wing aerostructural optimization with $\sim$30 design variables and $\sim$300 training samples on 96 MPI ranks, one complete EGO infill step, including training six surrogates and 100-start EI maximization, takes about 30~s, which is small compared with aerostructural analysis.

Before each optimization, we solve an inverse problem to find baseline design variables that satisfy all relevant constraints, e.g., the lift, pitching moment, and structural failure constraints. This gives the optimizer a feasible starting point while making all relevant inequality constraints active for a fair comparison between the baseline and optimized designs. To this end, we first pair each constraint with one design variable, e.g., the angle of attack with lift, the tail pitch angle with pitching moment, and the panel thickness with structural failure. Then, we solve the resulting nonlinear system using Newton's method:
\begin{equation}
  \boldsymbol{J}_k\,\Delta\boldsymbol{x}_k = \boldsymbol{R}^g, 
  \qquad
  \boldsymbol{R}^g = -\left(\boldsymbol{g}(\boldsymbol{x}_k) - \boldsymbol{g}^{*}\right),
  \qquad 
  \boldsymbol{x}_{k+1} = \boldsymbol{x}_k + \lambda_k\,\Delta\boldsymbol{x}_k,
  \label{eq:ffd_newton}
\end{equation}
where $\boldsymbol{x}$ denotes the design variables, $\boldsymbol{g}$ the constraint values from CFD or FEA simulations, $\boldsymbol{g}^{*}$ their targets, $\boldsymbol{J}_k$ the Jacobian $\partial\boldsymbol{g}/\partial\boldsymbol{x}$, and $\lambda_k$ the line-search step length. All constraints are solved together rather than one at a time because they are coupled. The off-diagonal terms of $\boldsymbol{J}_k$ capture this coupling, so each Newton step reduces all residuals ($\boldsymbol{R}^g$) simultaneously instead of fixing one constraint while disturbing another.

$\boldsymbol{J}_k$ is computed by finite differences, requiring one primal solution per design variable for forward differences or two for central differences. The Newton step is clipped to the bounds of the design variables so that the search stays within a physically reasonable range. To make the method robust, we use a backtracking line search: starting from the full step, a trial is accepted if it reduces the residual norm and is otherwise halved, up to five times. The line search also handles analysis failures. If a trial design produces a poor-quality mesh or a diverged primal solution, the step is halved.
Convergence is checked using the residual norm. A relative norm, with each residual divided by its target, is natural when all targets are nonzero, such as for lift targets alone. It is undefined for the trim constraint $C_M = 0$, so whenever trim is included, we use the absolute norm. In practice, a trimmed, fixed-lift design can be found in a few Newton iterations.

\subsubsection{Geometry parameterization and mesh deformation}

For geometry parameterization, we primarily use the OpenVSP wrapper available in the pyGeo framework. Unlike free-form deformation (FFD), which requires predefined deformation boxes, OpenVSP allows more flexible and intuitive CAD-based geometry modifications for the agentic AI framework. 
Although OpenVSP is often used through its graphical user interface, in the present framework it is accessed entirely through Python so that all geometry changes can be executed deterministically inside the agent workflow.
For the current airfoil, wing, and aircraft agents, we first prepare a template OpenVSP file that defines the baseline geometry. The corresponding agent skill then exposes a set of common geometric parameters, such as sectional airfoil profiles, twist, span, sweep, and dihedral, that can be semantically mapped from the user request. When the user asks for one of these changes, the framework modifies the geometry directly through Python and regenerates the updated parameterized representation. For the airfoil and wing agents, these geometry modifications are handled as deformations within the existing setup and do not require full remeshing at every step. By contrast, for the full-aircraft agent, geometry changes can alter component interfaces, such as the wing-fuselage junction. For analysis tasks, the framework therefore updates the original aircraft OpenVSP definition and then reloads it into the mesh-generation module before continuing the workflow, whereas during optimization, the baseline mesh is deformed using the junction blending method described below to avoid remeshing at every design evaluation.

For the airfoil and wing agents, we generally require the user to describe the target geometry through the prompt, although default parameter values are used when some inputs are omitted. For a full-aircraft configuration, however, it is not practical to expect the entire geometry to be defined from natural-language input alone. Therefore, the aircraft agent starts from a default baseline model corresponding to a conventional transport aircraft configuration similar to a Boeing 737, and the user prompt is interpreted as a request to modify that baseline geometry rather than define a completely new aircraft from scratch. To support greater flexibility, the framework also allows users to provide their customized OpenVSP aircraft model in the working directory. In that case, the same parameterized interface is used to interpret the prompt and modify common geometric parameters, such as span, sweep, twist, and related design variables, for the user-supplied aircraft configuration.

\begin{figure*}[!t]
  \centering
  \includegraphics[width=\linewidth]{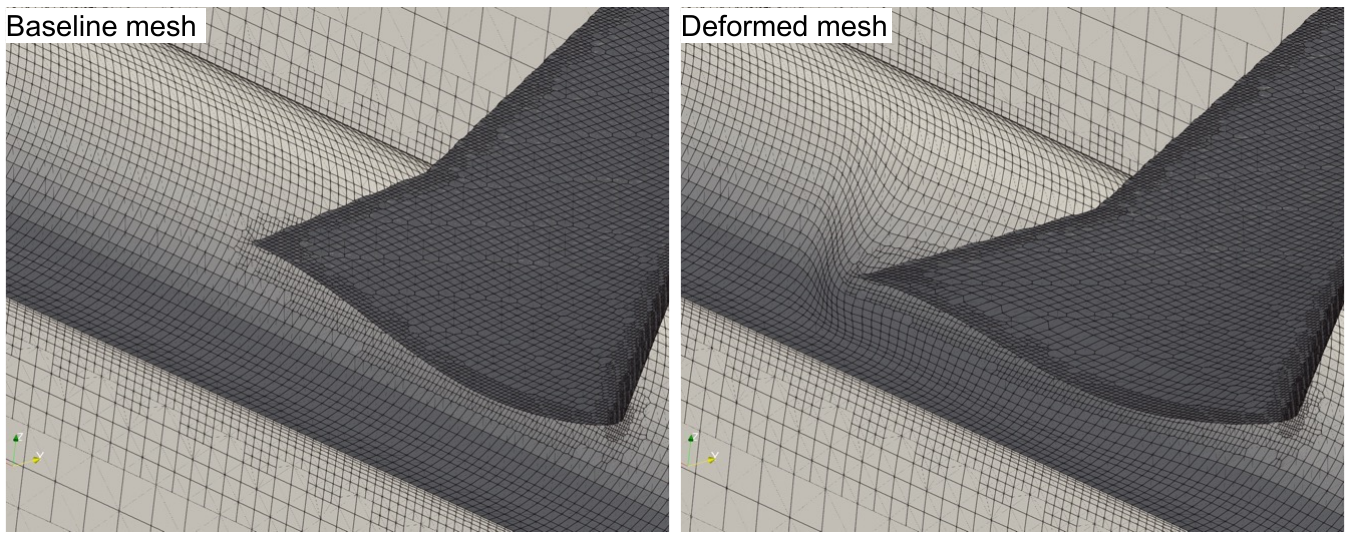}
  \caption{Blending-based surface mesh deformation at the wing–fuselage junction. Left: baseline mesh. Right: deformed mesh with a 10\% increase in chord length and a 5-degree pitch-up rotation of the wing. Both the wing and fuselage shapes are preserved during mesh deformation.}
  \label{fig_result_mesh_deform}
\end{figure*}

Once the surface geometry and mesh are updated during optimization, the volume mesh must be deformed accordingly to maintain good mesh quality. This deformation is performed using the IDWarp package, which implements an inverse-distance-weighted warping algorithm. To make geometry changes at aircraft component junctions more robust, we implement an improvement to pyGeo's OpenVSP interface. In the existing pyGeo implementation, each surface mesh point is projected once onto its closest OpenVSP component, and its parametric coordinates and offset from the component surface are stored. These quantities remain fixed during subsequent geometry changes. When the component deforms, each mesh point follows the corresponding location on that component while preserving its original offset. However, because each mesh point follows only a single component, relative motion between adjacent components, such as the wing and fuselage, can tear the surface mesh at their junction and degrade mesh quality.

To address this issue, we develop a junction blending method in which the mesh points near each junction are additionally moved in the surface coordinates of their own component, so that they follow the intersection curves between components while remaining on their component surfaces. The intersection curves are computed directly from the OpenVSP surfaces. Each curve is sampled along lines of constant parametric coordinate on one of the two components by bisecting the signed distance to the other component. To exclude buried segments, only exposed curve segments off the symmetry plane are treated as junctions. On each new design, the junction correction is based on the nearest location on the updated intersection curve. The intersection curves are classified as moving, if one of their components is a user-specified moving component (e.g., the wing or the horizontal tail), or stationary otherwise. Stationary curves also include the edges of the components on the symmetry plane of a half-model mesh.

Mesh points within a blending distance of a moving intersection curve follow its local motion, with a weight that decreases smoothly from one on the curve to zero at the blending distance. Let $\boldsymbol{X}_s$ denote the physical (Cartesian) coordinates of the surface mesh, with mapped surface parametric coordinates $\boldsymbol{\xi}_s=(u_s,w_s)$ and fixed offset vector $\boldsymbol{o}_s$. Without blending, pyGeo would compute $\boldsymbol{X}_s$ as
\begin{equation}
  \boldsymbol{X}_s = \boldsymbol{S}(\boldsymbol{\xi}_s + \delta \boldsymbol{\xi}(\boldsymbol{x})) + \boldsymbol{o}_s,
  \label{eq:pygeo_orig}
\end{equation}
where $\boldsymbol{S}$ maps the surface parametric coordinates to physical coordinates, and $\delta \boldsymbol{\xi}$ represents the changes in the component's parametric coordinates due to changes in the design variables $\boldsymbol{x}$, such as twist. In our blended deformation method, this equation is augmented as
\begin{equation}
  \boldsymbol{X}_s = \boldsymbol{S}_c\!\left(\boldsymbol{\xi}_s + \boldsymbol{B} \right) + \boldsymbol{o}_s,
  \qquad
  \boldsymbol{B} = \frac{\sum_m \beta_m\,\delta\boldsymbol{\xi}_m(\boldsymbol{x})}{\max\!\left(1,\sum_m \beta_m\right)},
  \qquad
  \beta_m = 1-3s_m^2+2s_m^3,
  \qquad
  s_m=\min\!\left(1,\frac{d_m}{L_m}\right),
  \label{eq:blend}
\end{equation}
where $\delta\boldsymbol{\xi}_m(\boldsymbol{x})$ is the local correction in surface coordinates based on the nearest location on the updated moving intersection curve $m$, $\beta_m$ is the blending weight, $d_m$ is the distance from the mesh point to curve $m$, and $L_m$ is the blending distance, set by default to 30\% of the largest extent of the curve. The cubic weight blends smoothly from full motion ($\beta_m = 1$) on the curve to none ($\beta_m = 0$) at the blending distance, with zero slope at both ends. The normalization by $\max(1,\sum_m\beta_m)$ keeps the combined weight from exceeding one where the blending regions of several curves overlap.

Near a stationary curve, mesh points are constrained to slide only along the curve's tangential direction. This maintains a closed junction on both components while improving mesh quality compared with fixing the mesh points near stationary curves. The sliding constraint gradually diminishes with increasing distance from the stationary curve. In the implementation, we first compute the mesh displacement based on the moving intersection curves and then apply a correction to enforce the sliding constraint near stationary curves.

Several safeguards make the method robust for general aircraft configurations. First, the intersection search keeps only crossings that lie on both component surfaces and considers them from both ends of each station, so that a component passing through another yields the complete junction, while spurious crossings near degenerate geometry, such as the closed tail cone of a fuselage, are discarded. Second, mesh points are associated only with the regular part of each OpenVSP surface, not with the flat end caps that close a wing at its root and tip, because a cap cannot represent motion along the adjacent surface; this matters near the symmetry plane and where one component buries the tip of another, especially when the baseline mesh is not perfectly snapped to the geometry. Third, the junction motion is normally transferred in surface coordinates, which remains exact for large deformations, but it is transferred in physical space where the surface coordinates of a mesh point run opposite to those of the junction, such as across a thin trailing edge, so that both sides of the edge move consistently. Finally, the conversion between physical and surface-coordinate motion is regularized, so that degenerate parameterizations, e.g., at sharp trailing edges, cannot amplify small displacements into large jumps.

An example of mesh deformation near the wing-fuselage junction is shown in Fig.~\ref{fig_result_mesh_deform}, where the wing root chord is increased by 10\%, and the wing is pitched up by 5 degrees. The fuselage surface mesh near the wing--fuselage junction deforms accordingly to preserve mesh quality while remaining completely on the fuselage surface.

One limitation is that, for large deformations, the intersection between two components may become partially or completely disconnected, or the mesh may fold if a junction moves by more than about two-thirds of its blending distance; a warning is issued in both cases. The current approach is therefore intended primarily for moderate deformations; large geometry changes involving component junctions generally require remeshing. Note that this blending correction is not included in pyGeo's finite-difference Jacobian and is therefore not currently applicable to gradient-based optimization. This limitation does not affect the aircraft agent considered here, which primarily uses gradient-free optimization algorithms such as EGO. A more thorough evaluation and extension of the proposed blending method for gradient-based optimization will be conducted in future work.

\subsubsection{Aerodynamic analysis and adjoint}

We use OpenFOAM to conduct computational fluid dynamics (CFD) simulations and compute both flow-field variables, such as velocity, pressure, and density, and integrated aerodynamic quantities, such as drag, lift, and moment. The framework supports multiple flow regimes and automatically selects the appropriate solver based on the prescribed Mach number and analysis type. For low-speed incompressible steady simulations, the default solver is \texttt{simpleFoam}, whereas for steady compressible cases the framework uses \texttt{rhoSimpleFoam}. For higher-speed applications, the framework also supports the use of a density-based solver called HiSA~\cite{heyns2014modelling,hisarepo} for supersonic aerodynamic analysis. Although these solver choices are selected automatically by default, the user can override the default selection and explicitly request a particular flow solver through the prompt.

The same workflow structure also supports unsteady aerodynamic simulations when time-accurate analysis is needed. In that case, the framework switches to transient solvers such as \texttt{pimpleFoam} or \texttt{rhoPimpleFoam}, depending on the flow regime. Regardless of the selected solver, the agent does not generate solver settings from scratch. Instead, it copies predefined and validated configuration files for the selected solver. This strategy is consistent with the trustworthiness principles described earlier: the LLM interprets the user request and selects the workflow, but the actual CFD execution follows a predefined solver setup and review process.

For gradient-based aerodynamic optimization, efficient sensitivity computation is essential, especially when the number of design variables is large. To support this capability, the framework uses DAFoam~\cite{he2018aerodynamic,he2020dafoam} to compute derivatives using discrete adjoint methods. DAFoam implements a Jacobian-free adjoint solution strategy~\cite{kenway2019effective} for OpenFOAM solvers, in which the required matrix-vector products are evaluated through matrix-free automatic differentiation. The resulting adjoint linear system is solved using a Krylov-based GMRES method together with a two-level preconditioner, where additive Schwarz methods are used for global parallelization and local incomplete LU factorization is used at the local level. To further improve scalability, the preconditioner Jacobian is assembled explicitly using a heuristic coloring strategy that scales well with mesh size and processor count. In the present framework, these adjoint capabilities are exposed to the agent through predefined optimization skills, so gradient evaluation, objective and constraint definition, and solver execution remain deterministic and reproducible within the overall workflow.

\subsubsection{Structure analysis and adjoint}

Structural simulations are conducted using the open-source finite-element solver TACS~\cite{kennedy2014parallel}, which is designed for large-scale parallel structural analysis and gradient-based optimization. TACS supports efficient finite-element analysis for shell, beam, and solid structural models and is particularly well suited to aircraft sizing and aeroelastic applications in which the number of structural degrees of freedom and design variables can be large. Although TACS also supports more advanced nonlinear analyses and composite materials, the present agentic framework uses a linear-elastic structural formulation for metallic materials.

Within the agentic workflow, the structural-analysis skill operates in a manner similar to the aerodynamic-analysis skill. The agent maps the user request to predefined structural inputs and then generates the corresponding structural-analysis script before executing a validated TACS workflow. The structural inputs include the number of ribs and spars in the wing, the initial panel thickness, stiffener thickness and height, the structural material, and the chord and spanwise extent of the wingbox. The structural outputs include displacements, structural failures (stress or buckling), structural mass, and other quantities required for sizing and constraint evaluation.

For gradient-based design optimization, TACS also provides adjoint-based sensitivity analysis, which is critical when many structural design variables and constraints are involved. These derivative computations are exposed through predefined optimization skills in the same way as the aerodynamic adjoint computations described earlier, allowing the agent to run coupled aero-structural optimization workflows without directly modifying the underlying solver implementation.

For aero-structural applications, the structural model is connected to the aerodynamic model through the FUNtoFEM coupling framework~\cite{kiviaho2018application,funtofemrepo}. FUNtoFEM provides the interface needed to transfer aerodynamic loads to the structural mesh and structural displacements back to the aerodynamic mesh while maintaining conservation of force and work together with a consistent coupled-derivative workflow. In the present section, we emphasize the structural solver itself; the details of the coupled aero-structural data exchange and multidisciplinary solution procedure are described in the following subsection.

\subsubsection{Aerostructural coupling}

We use OpenMDAO/MPhys~\cite{gray2019openmdao,yildirim2024mphys} as the core multidisciplinary coupling framework for aero-structural analysis and optimization. Developed by NASA, OpenMDAO is an open-source framework for multidisciplinary design, analysis, and optimization of various engineered systems such as aircraft, spacecraft, and wind turbines. Within this ecosystem, MPhys focuses more specifically on high-fidelity multiphysics applications by providing interfaces for solvers such as CFD and FEA. One of the most important features of OpenMDAO is its modular component-based architecture together with analytic gradient computation, which makes it particularly suitable for large-scale multidisciplinary design optimization problems.

For the forward aero-structural simulation, the aerodynamic and structural analyses are coupled through repeated block Gauss--Seidel iterations. In each iteration, the aerodynamic solver computes the surface loads, the FUNtoFEM transfer component maps these loads to the structural mesh, the structural solver computes the resulting displacements, and FUNtoFEM then transfers the structural displacements back to the aerodynamic surface. To improve the robustness of the coupled iteration, Aitken under-relaxation is used. In this way, the coupled variables, namely aerodynamic surface forces and structural surface displacements, are updated repeatedly until the CFD and FEA residuals are sufficiently reduced.

For the coupled derivative computation, OpenMDAO uses the modular analysis and unified derivatives (MAUD) architecture~\cite{hwang2018computational} to assemble the aero-structural adjoint system from the derivatives provided by each component, i.e., CFD, FEA, and FUNtoFEM. OpenMDAO then combines these component-level derivatives to compute the final coupled sensitivities, such as the gradients of drag, lift, mass, or stress with respect to wing shape variables or wingbox panel-thickness variables. Similar aero-structural coupling capability has been demonstrated in our recent work on UAV propeller design optimization~\cite{zoppelt2026propeller}.
At present, the framework supports only the aero-structural coupling, but the same OpenMDAO-based architecture is flexible to be extended in the future to additional coupled disciplines and agents, such as a thermal analysis agent.

\subsubsection{Postprocessing}

The postprocessing stage returns three complementary types of outputs to the user: a case summary, static figures, and interactive visualization. Together, these outputs provide substantially more information than a single objective or performance value and therefore play an important role in the trustworthiness of the overall framework. Instead of only reporting whether a simulation or optimization run has completed, the framework returns the key quantitative results, diagnostic plots, and field visualizations that engineers would normally inspect when judging whether the result is meaningful and reliable.

The first type of output is the case summary. This summary is parsed directly from the solver log files generated by the aerodynamic or aero-structural simulations. Typical entries include aerodynamic coefficients such as drag and lift, convergence-related quantities such as standard deviations or force oscillation levels, mesh quality-related metrics such as max-non-orthogonality and skewness, and other case-specific metrics needed for design evaluation. As discussed earlier, these parsing operations are performed by built-in postprocessing scripts provided by the agentic framework. This again follows the same trustworthiness philosophy so that result extraction is deterministic, standardized, and auditable.

The second type of output is a set of static figures generated after the simulation is complete. The framework extracts surface fields and writes them to VTK files, which contain the geometry together with the relevant field data in a lightweight format. These files are then used to generate standard engineering plots such as surface pressure distributions, pressure profiles, velocity-field visualizations, and mesh plots. In parallel, the framework also plots scalar data parsed from the log files, such as residual histories, time series of drag and lift, and other convergence or performance traces. These static figures provide a quick and portable record of the run and are useful both for immediate inspection and for later reporting or comparison. The raw data of these plots are also saved for reproducibility and further plot modifications.

\begin{figure*}[!t]
  \centering
  \includegraphics[width=\linewidth]{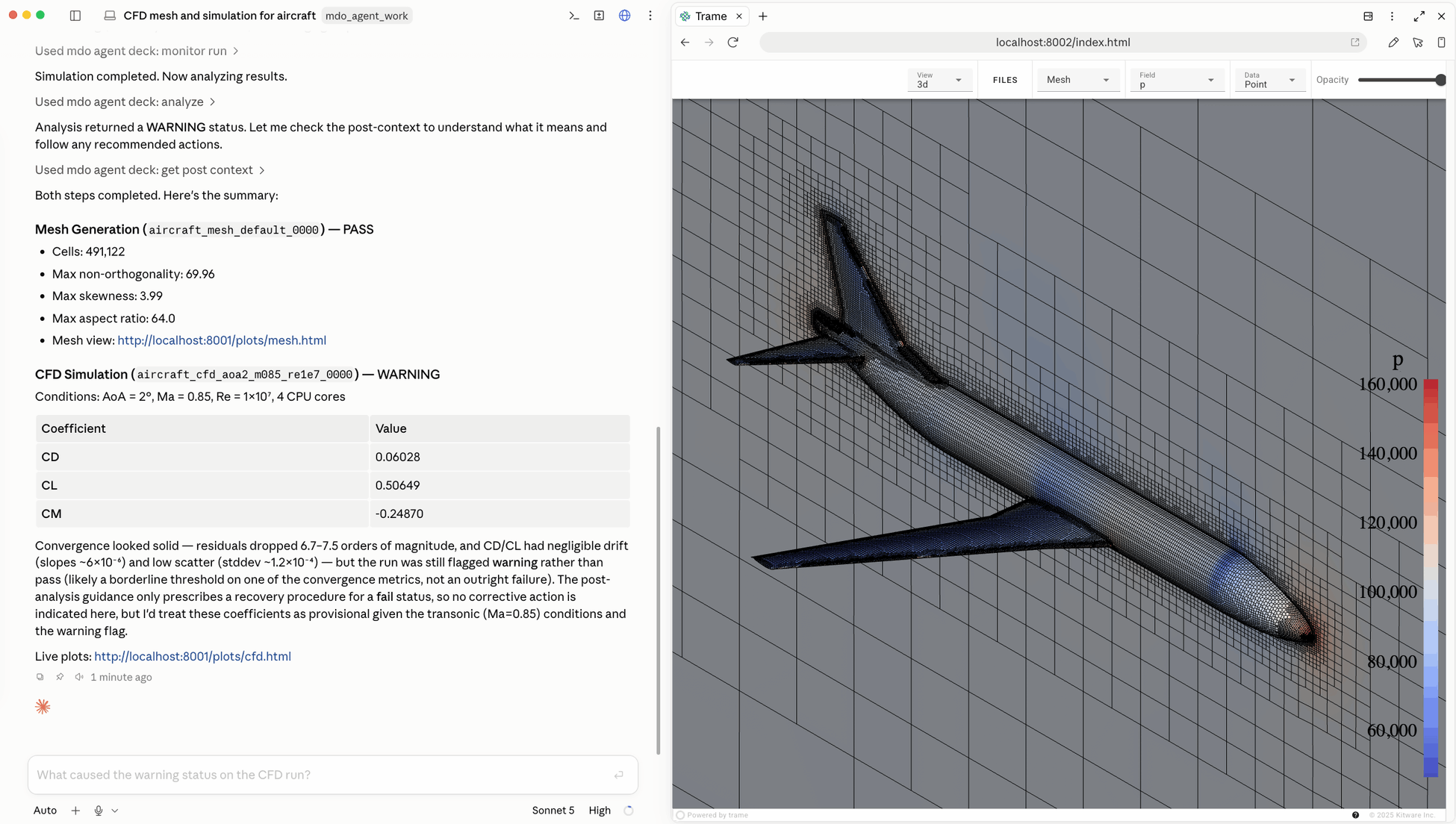}
  \caption{An example of the web-browser-based interactive Trame server for visualizing aircraft aerodynamic simulation results. The aircraft mesh and CFD simulation results are generated by the aircraft agent. The same interface works on both local and remote computers.}
  \label{fig_trame}
\end{figure*}

The third type of output is interactive visualization, which is implemented using custom Trame-based servers for airfoil, wing, and aircraft cases, as illustrated in Fig.~\ref{fig_trame}. A key feature of this approach is that the visualization server does not load the full raw three-dimensional simulation data. Instead, it reuses the lightweight surface VTK files generated during postprocessing, which makes the visualization much easier to transfer and inspect, especially when the simulations are executed on remote HPC systems. Through this interface, users can visualize different flow fields, switch between surface and mesh representations, zoom to local regions, change view angles, adjust transparency, and inspect multiple cases simultaneously, such as a baseline and an optimized configuration. The same framework can also visualize structural fields, including quantities such as displacement and maximum stress. In this way, the interactive server extends the static postprocessing results into a lightweight but flexible environment for deeper engineering inspection, without requiring users to transfer large raw simulation data from the HPC system to their local computer.

\subsection{Evaluation of agent performance}
\label{sec_method_eval}

In this section, we evaluate the performance of the proposed agentic AI framework from three perspectives: reproducibility, reliability, and token efficiency. Reproducibility assesses whether repeated executions of the same prompt consistently follow the intended, predefined workflow and produce the same simulation results despite the inherent stochasticity of LLM inference. Reliability evaluates whether the agents can successfully complete a broad range of CFD runs with different geometries and flow conditions. Finally, token scalability evaluates how LLM token usage varies with the type of requested design task and scales as the number of requested simulation cases increases.

\subsubsection{Reproducibility}

\begin{figure*}[!t]
  \centering
  \includegraphics[width=\linewidth]{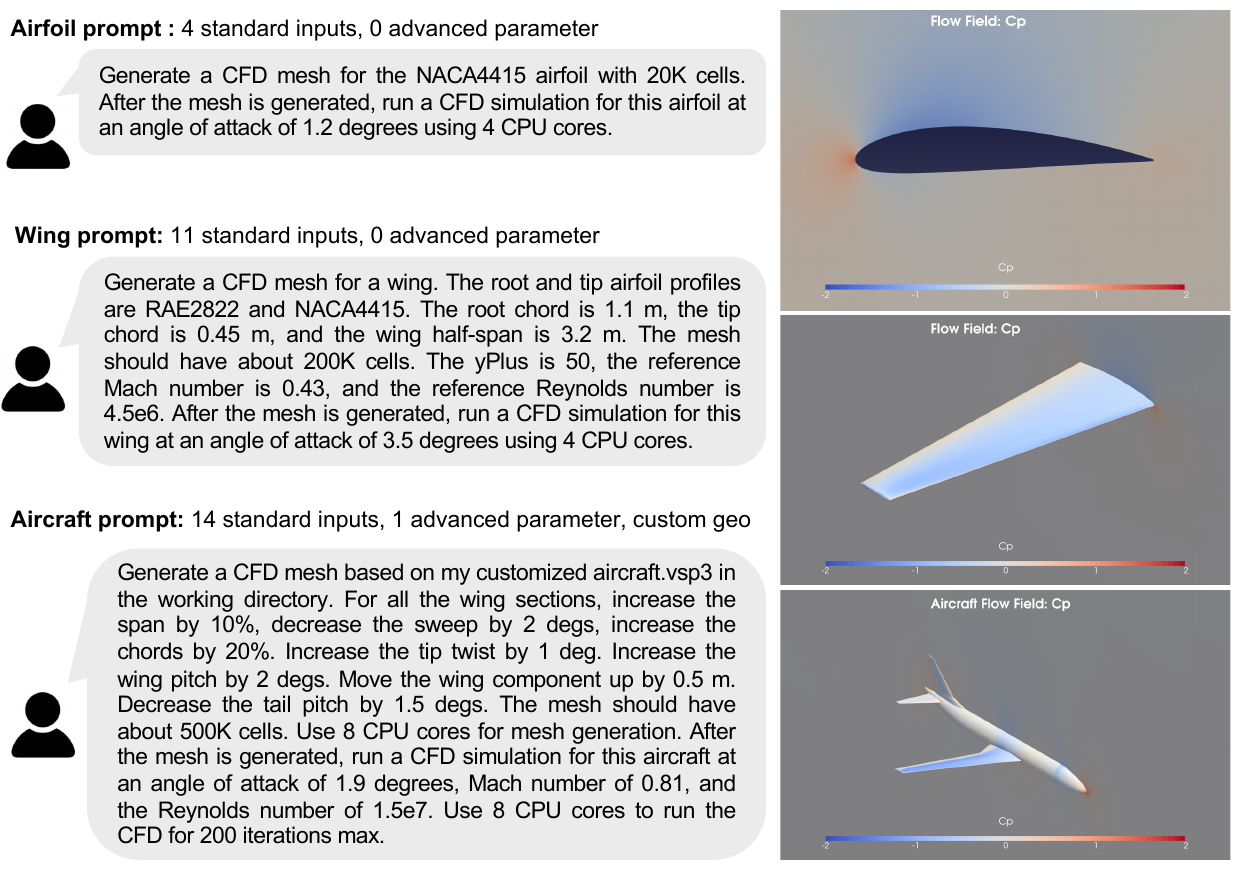}
  \caption{Left: Prompts used in the reproducibility tests. Each prompt is executed 50 times to evaluate run-to-run variation, with all specified parameters intentionally set to non-default values. Right: Agent-generated pressure contours for the airfoil, wing, and aircraft reproducibility tests, illustrating the range of geometries and CFD configurations covered in the tests. All 50 repeated runs generated the identical figures.}
  \label{fig_reprod_p}
\end{figure*}

We first evaluate the reproducibility of the airfoil, wing, and aircraft agents by repeatedly executing the same CFD task. For each agent, 50 independent runs are performed using the exact same natural-language prompt (see Fig.~\ref{fig_reprod_p}-left). The prompt explicitly specifies the mesh metrics, geometry parameters, and flow conditions of the CFD simulation, such that any run-to-run variation primarily originates from the stochastic nature of the LLM. The objective of this test is to evaluate whether the agent can: (1) correctly parse all user-specified inputs, including both standard inputs and advanced parameters, with the prompts intentionally prescribing non-default values; (2) select the correct skill and any required prerequisite skills (e.g., first generate the mesh and then run the CFD); (3) select the appropriate scenario; and (4) quantify the run-to-run variation in agent execution under an identical user request, including variations in token usage, tool calls, runtime, and maximum context size. The prompts for the airfoil, wing, and aircraft agents gradually increase in complexity to evaluate the sensitivity of reproducibility to prompt complexity. For the aircraft agent, we additionally evaluate whether it can correctly identify the user-requested geometry modifications and apply them to the custom aircraft geometry. The Codex-5.6-Luna LLM is used for all tests. Figure~\ref{fig_reprod_p}-right shows representative agent-generated pressure contours for the airfoil, wing, and aircraft cases, illustrating the range of geometries and CFD configurations covered in these reproducibility tests. All subfigures in Fig.~\ref{fig_reprod_p}, as well as all figures presented later in this paper, are plotted directly by the agent from the simulation data without any manual human intervention.

Table~\ref{table_reproducibility} reports the mean, maximum, minimum, and standard deviation of the per-run metrics over the 50 repeated runs. 
The airfoil, wing, and aircraft agents achieve success rates of 100\%, 100\%, and 94\%, respectively. To determine success, we first manually configure the input parameters and workflow for each case, run the corresponding reference simulation, and record the resulting drag, lift, and moment coefficients. The agent-generated results are then compared against these reference values. A run is considered successful if all three coefficients agree with the reference results to at least six significant digits; otherwise, it is classified as a failure.
The three failed runs in the more complex aircraft test were caused by incorrectly parsed input parameters. Although the verification mechanism substantially improves robustness, the agent can still occasionally misinterpret user-specified parameters. Nevertheless, the 94\% success rate demonstrates good reliability even for the most complex aircraft problem, while the simpler airfoil and wing problems maintain 100\% success rates.

The number of MCP tool calls and runtime show consistent workflows with small run-to-run variation, whereas token usage, maximal context window, and API cost exhibit higher variability (up to about 30\% in standard deviation) due to the stochastic nature of LLM reasoning.
In other words, all 50 repeated runs closely follow the predefined workflow (similar tool call sequence), with no excessive corrections or deviations. This consistency highlights the benefit of the constrained agent framework, which limits the propagation of LLM stochasticity into workflow execution. In a purely context-driven, open-ended agent, such variability would be expected to have a greater influence on the sequence of actions.
Another important observation is that, although the prompt and workflow complexity increases substantially from the airfoil to the aircraft agents, the run-to-run variation does not increase accordingly. In fact, the most complex aircraft case exhibits slightly lower variation. This favorable behavior suggests that the additional task complexity does not amplify the stochasticity of the agent reasoning. We speculate that this behavior results from most LLM-induced variability being confined to the internal reasoning process used to interpret the prompt and determine the required workflow inputs. Once these decisions are resolved, the agent framework executes a deterministic sequence of tool calls, thereby preventing variations in reasoning effort from propagating into the CFD workflow.
Overall, these results demonstrate that the proposed agents achieve reproducible CFD results while maintaining consistent execution behavior across repeated runs. Notably, each task incurs only a few cents in API costs, demonstrating the token efficiency of the proposed agentic framework.

\begin{table}[!t]
\centering
\small
\caption{Reproducibility test results for the airfoil, wing, and aircraft agents. Each agent performs 50 CFD simulations using the same prompt with the Codex-5.6-Luna LLM. The mean, maximum (Max), minimum (Min), and standard deviation (Std) summarize the per-run metrics over the 50 runs. The MCP tool calls and runtime show highly consistent workflows with minimal run-to-run variation, whereas token usage and API cost exhibit greater variability due to the stochastic nature of LLM reasoning.}
\begin{tabular}{ l l l l r}
\hline
 & Mean  & Max  & Min & Std  \\
\hline
Airfoil (100\%) \\ 
Tokens &  224K & 577K & 159K & 29.2\%\\
MaxContext & 30K & 50K & 24K & 16.1\% \\
API Cost (\$) & 0.011 & 0.023 & 0.008 & 23.8\% \\
MCPToolCalls & 4 & 4 & 4 & 0.0\% \\
Runtime (m) & 1.5 & 1.7 & 1.4 & 3.9\% \\
\hline
Wing (100\%)   \\
Tokens &  288K & 619K & 197K & 28.1\%\\
MaxContext & 31K & 50K & 24K & 18.1\% \\
API Cost (\$) & 0.013 & 0.024 & 0.009 & 22.1\% \\
MCPToolCalls & 4 & 5 & 4 & 7.9\% \\
Runtime (m) & 2.5 & 2.9 & 2.4 & 3.1\% \\
\hline
Aircraft (94\%)   \\
Tokens & 542K & 905K & 409K & 18.8\% \\
MaxContext &  35K & 46K & 30K & 9.4\%\\
API Cost (\$) &  0.022 & 0.032 & 0.017 & 15.9\% \\
MCPToolCalls & 9 & 11 & 6 & 13\% \\
Runtime (m) & 5.0 & 8.4 & 4.5 & 10.5\% \\
\hline
\end{tabular}
\label{table_reproducibility}
\end{table}

\subsubsection{Reliability}

\begin{figure*}[!t]
  \centering
  \includegraphics[width=\linewidth]{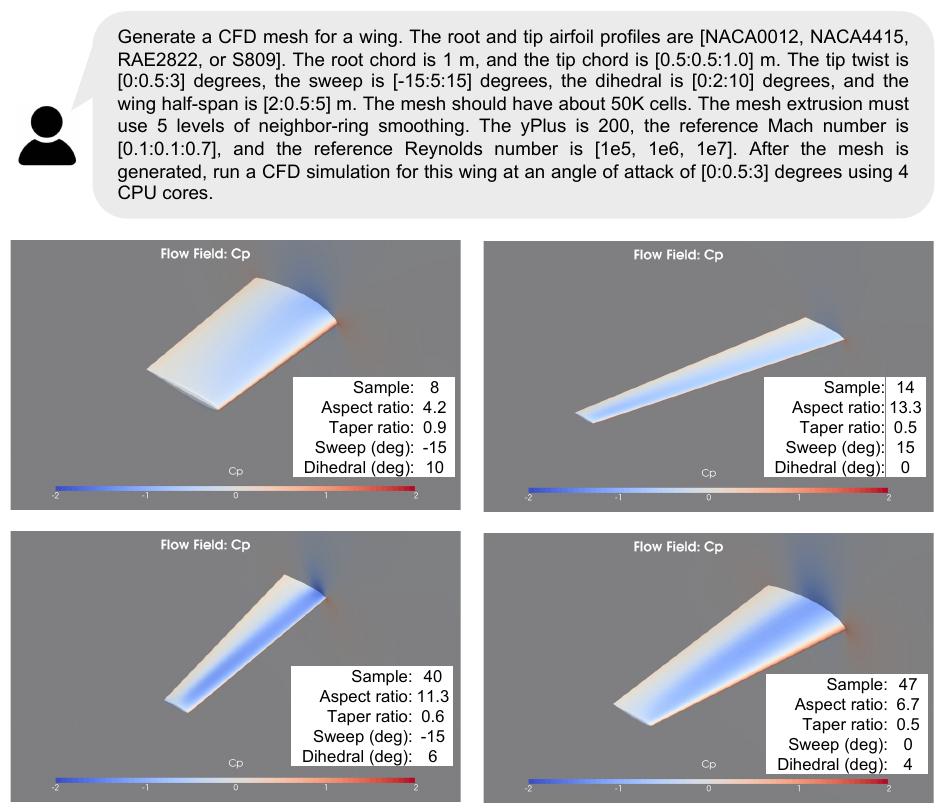}
  \caption{Prompt template used in the reliability tests. A total of 50 unique prompts are generated by randomly sampling the values enclosed in square brackets, covering a wide range of wing geometries and flow conditions. The notation $a:b:c$ represents discrete values ranging from $a$ to $c$ with an increment of $b$. The bottom figures illustrate the wing geometry variation in the 50 samples. All generated meshes satisfy the prescribed mesh-quality thresholds.}
  \label{fig_reliability_p}
\end{figure*}

Next, we evaluate the reliability of the wing agent across different LLMs. Each LLM is prompted to perform 50 different CFD simulations with \textit{unique} combinations of wing geometries and flow conditions, as shown in Fig.~\ref{fig_reliability_p}. The test space spans a broad range of configurations: root and tip airfoil profiles are selected from NACA0012, NACA4415, RAE2822, and S809; the tip chord ranges from 0.5 to 1.0 m with the root chord fixed at 1.0 m; tip twist, sweep, dihedral, and span vary over $0$ to $3^\circ$, $-15$ to $15^\circ$, $0$ to $10^\circ$, and 2 to 5 m, respectively. The flow conditions cover Mach numbers of 0.1 to 0.7, angles of attack of $0$ to $3^\circ$, and Reynolds numbers of $10^5$ to $10^7$. All test cases use meshes with about 50K cells. This broad test space is designed to assess whether the wing agent can reliably execute CFD simulations across diverse geometries and operating conditions. Similar to the reproducibility test, each of the 50 test cases is first manually executed and validated to establish reference drag, lift, and moment coefficients. Success is defined as reproducing the reference values of all three coefficients within six significant digits. All tests are initiated with a single prompt and proceed without any human intervention until the agent produces the final results.

\begin{table}[!t]
\centering
\small
\caption{Reliability test results using the wing agent. Each LLM performed 50 different CFD simulations with \textit{unique} combinations of flow conditions (Mach and Reynolds number) and wing geometries (sectional profiles, chord, twist, span, sweep, and dihedral). The reported values are the average per-run metrics over the 50 simulations. Both web-based and locally hosted LLMs are evaluated. Overall, the agent reliability is insensitive to the choice of web-based LLM family or version, while locally hosted LLMs achieve comparable reliability when the model size reaches approximately 30 billion parameters.}
\begin{tabular}{ lcccccc}
\hline
& Success  & Tokens & Context & Cost (\$)  & Calls & Time (m) \\
\hline
\textbf{Web-based LLMs} \\
Codex-5.6-sol & 100\% & 264K & 30K & 0.340 & 5 & 2.8  \\
Codex-5.6-luna & 100\% & 220K & 29K &  0.011 & 5 & 1.9 \\
Codex-5.5 & 100\% & 191K & 29K & 0.251 & 5 & 1.9  \\
Claude-Fable-5 & 100\% & 217K & 36K & 0.838 & 7 & 1.8  \\
Claude-Opus-5 & 100\% & 218K & 37K & 0.389 & 7 & 1.7 \\
Claude-Sonnet-5 & 100\% & 374K & 48K & 0.208 & 9 & 1.8  \\
Claude-Haiku-5.5 & 100\% & 319K & 49K & 0.010 & 7 & 1.6  \\
Gemini-3.6-flash & 100\% & 237K & 35K & 0.076 & 8 & 1.3  \\
Gemini-3.5-flash &  100\% & 261K & 35K & 0.098 & 9 &  1.3 \\ 
Gemini-3.1-flash-lite & 100\% & 192K & 32K  & 0.014 & 8 & 1.4\vspace{0.1in} \\ 
\textbf{Locally-hosted LLMs} \\
Gemma-4 (31b)  &  100\% & 66K & 15K & 0.000 & 5 & 8.9 \\
Qwen-3.6 (27b) & 100\% & 65K & 15K & 0.000 & 5 & 6.2 \\
Qwen-3.5 (27b) &  98\%  & 62K & 14K & 0.000 & 5 & 6.2\\
GPT-OSS (20b) & 74\% & 75K & 16K &  0.000 & 6 & 4.7 \\
Qwen-3.5 (9b) & 86\% & 135K & 20K  & 0.000 & 9 & 6.1 \\
\hline
\end{tabular}
\label{table_relability}
\end{table}

Table~\ref{table_relability} shows that the wing agent exhibits a consistent 100\% success rate and execution behavior across different LLM families and versions, indicating that its overall reliability is relatively insensitive to the choice of underlying LLM. In addition, the average token usage, maximum context length, and number of MCP tool calls are also generally similar across the tested LLMs, suggesting that different models consistently follow the same agentic workflows. 
The consistent performance across different LLM families also provides substantial flexibility in selecting the underlying model based on available budgets and subscription plans. The average LLM cost per CFD case ranges from \$0.01 for the least expensive model to \$0.84 for the most expensive one, while their performance remains the same. Therefore, relatively inexpensive LLMs can be selected to substantially reduce the cost of large numbers of agent-driven CFD simulations without compromising reliability. Moreover, because the proposed framework is built on the standardized Model Context Protocol (MCP), the same agent and CFD tools can be readily connected to a wide range of other LLMs not shown in this table.

In addition to web-hosted LLMs, we evaluate the framework reliability using local LLMs hosted on Stampede~3's Intel Data Center GPU Max 1550. To reduce model randomness, a temperature of 0.75 is used for all local models. As shown in Table~\ref{table_relability}, the performance of local LLMs becomes comparable to that of frontier web-hosted models once the model size reaches approximately 30 billion parameters. The most common local model failures include incorrect tool-call formatting, misinterpretation of user-specified inputs, and violations of the required tool-call sequence.
Overall, among the local LLMs, the Qwen models achieve the highest reliability at similar parameter counts.
As expected, locally hosted models generally achieve lower success rates than frontier web-hosted LLMs, but they still demonstrate practical reliability in executing the CFD workflow. More importantly, these results show that the proposed framework does not depend on frontier LLMs with extensive prior knowledge of the underlying design tools or workflows, as is common in many existing agentic AI approaches. Instead, our framework minimizes context-based instructions while embedding domain-specific workflows with strictly constrained agent actions. This substantially reduces the knowledge and reasoning burden on the LLM, enabling even relatively small local LLMs with limited prior knowledge of the code to execute complex design workflows. The same agentic architecture can therefore be readily extended to in-house or proprietary design tools that are largely unknown to the LLM. Combined with fully offline execution and zero LLM API cost, this capability is particularly attractive for industrial applications involving proprietary data, intellectual property, export-controlled information, or other confidentiality requirements.

\subsubsection{Scalability}

Table~\ref{table_tokens} evaluates how the LLM token usage and API cost scale with the size and type of the agentic workflow. Each test is initiated using a single natural-language prompt. For the single-CFD test, the agent is instructed to perform one CFD simulation. For the DOE tests, the agent is prompted to generate 4, 8, or 16 design points within prescribed ranges of Mach number and angle of attack, execute the corresponding CFD simulations, and analyze all cases after the simulations are completed. The optimization test similarly uses a single prompt to initiate and complete the entire optimization workflow.
The results show that the LLM overhead grows only moderately as the number of CFD cases increases. Increasing the number of CFD runs from 1 to 4 increases the token usage and API cost by factors of approximately 2.4 and 2.1, respectively. However, increasing the number of runs from 4 to 16, a fourfold increase in the number of CFD cases, increases the token usage by only 46\% and the API cost by only 33\%. The number of MCP tool calls also saturates for the multi-case workflows, increasing from seven calls for DOE4 to eight calls for DOE8 and remaining unchanged for DOE16. The optimization workflow requires 352K tokens and six tool calls, remaining comparable to the multi-case CFD workflows despite involving a different and more complex sequence of operations. These results demonstrate that the LLM overhead is primarily associated with workflow orchestration rather than the number of repeated simulations, enabling efficient execution of multi-case analyses with modest additional token and API costs. In implementation, this scalability is achieved by grouping all cases requested in a single prompt into one workflow, staging the corresponding case directories, and submitting them collectively as a single job for execution and subsequent analysis. This avoids repeatedly invoking the LLM to initiate, monitor, and analyze each CFD case individually, thereby substantially reducing the associated token overhead.

\begin{table}[!t]
\centering
\small
\caption{Token scalability test results using the Codex-5.6-Luna LLM. Total token usage, API cost, and MCP tool calls remain bounded as the workflow expands from a single case to multi-case DOE studies. Total tokens include non-cached input, cached input, and output tokens.}
\begin{tabular}{lcccc}
\hline
& Runs & TotalTokens & TotalCost (\$) & TotalCalls \\
\hline
CFD Single & 1  & 138K & 0.007 & 4 \\
CFD DOE4   & 4  & 338K & 0.015 & 7 \\
CFD DOE8   & 8  & 422K & 0.018 & 8 \\
CFD DOE16  & 16 & 492K & 0.020 & 8 \\
Optimization & 1 & 352K & 0.016 & 6 \\
\hline
\end{tabular}
\label{table_tokens}
\end{table}

\section{Results and Discussion}
\label{sec_results}

In this section, we demonstrate the proposed agentic AI framework on a broad range of representative aircraft analysis, design, and optimization cases.
The results are organized into two groups.
Section~\ref{sec_results_core} presents the core workflow-automation capabilities of the airfoil, wing, and aircraft agents, ranging from single and multi-case CFD simulations to aerodynamic and aerostructural design optimizations.
Section~\ref{sec_results_advanced} then presents more advanced capabilities in which the agent not only executes a predefined workflow but also reasons about the analysis or design results, such as assessing mesh convergence against experimental data, adaptively generating training data for surrogate modeling, comparing candidate designs, and verifying or reformulating optimization problems.

All results in this section follow the same presentation format.
The left side of each figure shows the natural-language interaction between the user and the agent, including the original user prompt, the agent-selected scenario, the user follow up questions, and the final summary returned by the agent.
The right side shows a subset of the static figures generated by the agent, such as meshes, flow-field and structural contours, pressure profiles, spanwise lift distributions, and convergence histories.
As mentioned in Sec.~\ref{sec_method_eval}, all of these figures are plotted directly by the agent from the simulation data without any manual editing.
The LLM used in each case is listed in the corresponding figure caption.

\subsection{Core capabilities for aircraft design workflow automation}
\label{sec_results_core}

This subsection demonstrates the core capability of the agentic AI framework: automating end-to-end aircraft design workflows, incluidng geometry creation and modificaiton, mesh generation, numerical simulations, design optimization, and post-processing. 

\subsubsection{Airfoil agent: CFD-based aerodynamic simulations and optimizations}
\label{sec_results_airfoil}

\begin{figure*}[!t]
  \centering
  \includegraphics[width=1.05\linewidth]{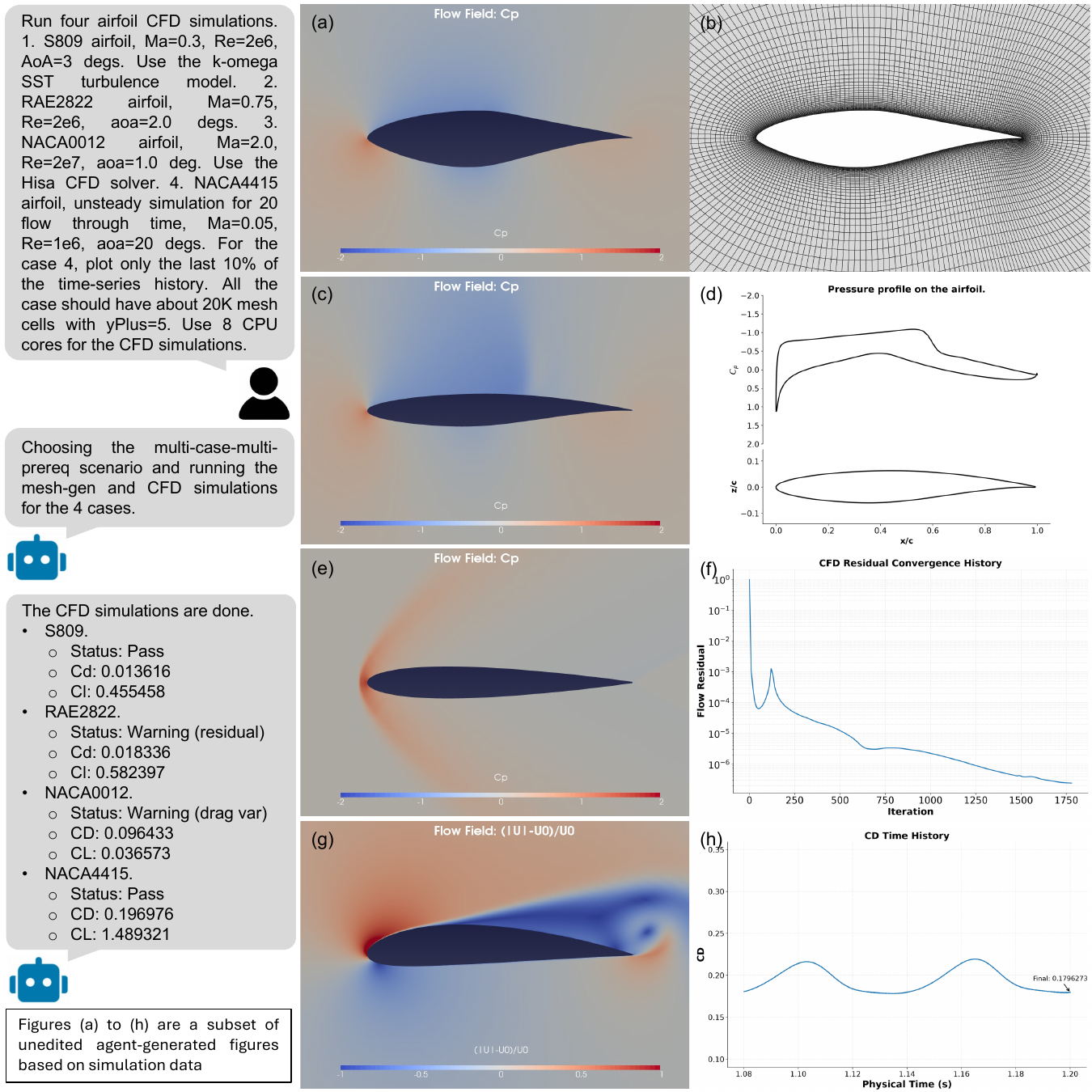}
  \caption{Multi-case airfoil CFD workflow initiated by a single prompt. Left: user--agent interaction. Right: agent-generated figures. (a) Pressure coefficient contour and (b) mesh for the S809 airfoil at $Ma=0.3$. (c) Pressure coefficient contour and (d) pressure profile for the RAE2822 airfoil at $Ma=0.75$. (e) Pressure coefficient contour and (f) CFD residual history for the NACA0012 airfoil at $Ma=2.0$. (g) Normalized velocity contour and (h) drag time history over the last 10\% of the simulated time for the unsteady NACA4415 airfoil at $\alpha=20^\circ$. LLM: Codex-5.6-Luna.}
  \label{fig_result_airfoil_cfd}
\end{figure*}

\begin{figure*}[!t]
  \centering
  \includegraphics[width=1.05\linewidth]{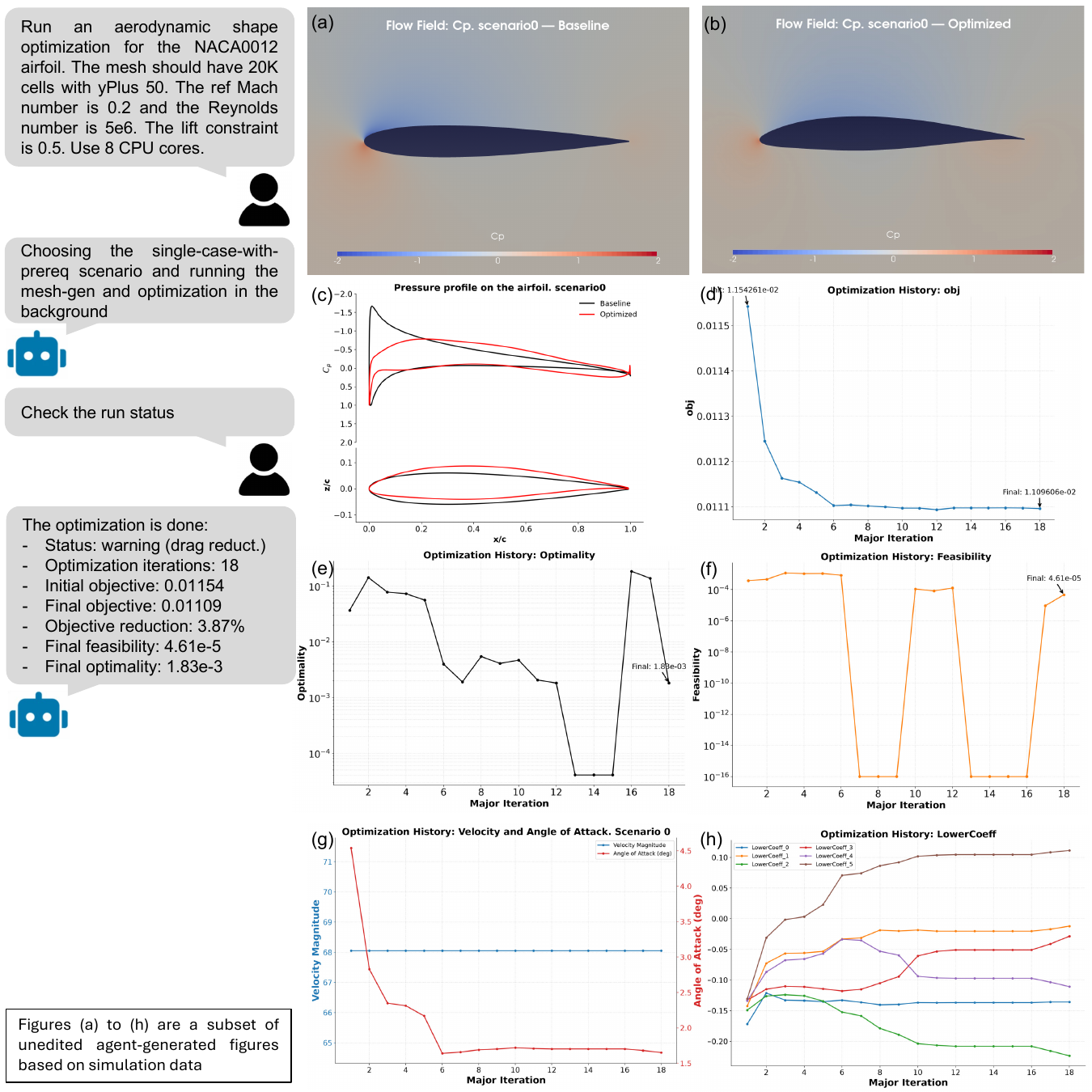}
  \caption{Aerodynamic shape optimization of the NACA0012 airfoil initiated by a single prompt. Left: user--agent interaction. Right: agent-generated figures. Pressure coefficient contours for the (a) baseline and (b) optimized airfoils. (c) Baseline and optimized pressure profiles and airfoil shapes. Optimization histories of the (d) objective, (e) optimality, (f) feasibility, (g) velocity magnitude and angle of attack, and (h) lower-surface CST coefficients. LLM: Codex-5.6-Luna.}
  \label{fig_result_airfoil_opt}
\end{figure*}

The airfoil agent is demonstrated using two workflows: a multi-case CFD analysis spanning a wide range of airfoil geometries and flow regimes (Fig.~\ref{fig_result_airfoil_cfd}), and a gradient-based aerodynamic shape optimization (Fig.~\ref{fig_result_airfoil_opt}).
The key capabilities demonstrated by these two workflows are summarized in Table~\ref{tab_airfoil_demo}.

\begin{table}[!t]
\centering
\small
\caption{Key capabilities demonstrated by the airfoil agent.}
\begin{tabular}{>{\raggedright\arraybackslash}p{3.6cm} p{7.4cm}}
\hline
Workflow & Key capabilities demonstrated \\
\hline
\textbf{Multi-case CFD} (Fig.~\ref{fig_result_airfoil_cfd}) & \vspace{-0.08in}
\begin{itemize}[leftmargin=*, nosep, topsep=-0pt]
    \item Arbitrary airfoil geometries
    \item Incompressible to supersonic flow regimes
    \item Steady and unsteady simulations
    \item User-selected solver and turbulence model
    \item Multiple cases from a single prompt
\end{itemize}
\\
\hline
\textbf{Shape optimization} (Fig.~\ref{fig_result_airfoil_opt}) & \vspace{-0.08in}
\begin{itemize}[leftmargin=*, nosep, topsep=-0pt]
    \item Adjoint-based aerodynamic shape optimization
    \item Aerodynamic and geometric constraints
    \item Automated convergence review and warnings
    \item Baseline vs.\ optimized design comparison
\end{itemize}
\\
\hline
\end{tabular}
\label{tab_airfoil_demo}
\end{table}

We first describe the full capabilities of the airfoil CFD workflow, which consists of three skills: \texttt{generate-cfd-mesh}, \texttt{run-cfd-simulation} for steady simulations, and \texttt{run-cfd-simulation-unsteady} for time-accurate simulations.
Every standard and advanced input of these skills has a predefined default value, so a minimal prompt such as ``run a CFD simulation for the NACA0012 airfoil'' is sufficient to launch a complete workflow, and all user-specified and default values are recorded in the workflow JSON file; the full list of available inputs is documented in the framework repository.
The airfoil geometry is specified by its profile name and is automatically downloaded from the UIUC airfoil database if not available locally; alternatively, the user can prescribe the CST coefficients directly, e.g., to re-analyze an optimized shape.
The mesh skill extrudes the volume mesh with a prescribed number of cells and target $y^+$, and the user can optionally refine the mesh within a prescribed box, e.g., to resolve a wake or shock region.
The flow conditions are specified by the Mach number and either the Reynolds number or the flight altitude, in which case the Reynolds number is computed from the standard atmosphere model.
After the mesh is generated, the agent evaluates the mesh quality, i.e., the maximum non-orthogonality, skewness, and aspect ratio, against predefined thresholds and regenerates the mesh with adjusted settings if the check fails.

For the CFD simulations, the user prescribes either the angle of attack or a target lift coefficient, in which case the angle of attack is automatically adjusted to match it.
Both steady and unsteady simulations are supported, and the flow solver is selected automatically based on the Mach number, ranging from an incompressible solver at low Mach numbers to compressible solvers for subsonic and transonic flows and the density-based HiSA solver for supersonic flows; the user can also override this selection and choose between the SA and $k$-$\omega$ SST turbulence models.
After each simulation, the agent evaluates the convergence based on the residual drop and force-coefficient oscillations and reports a pass, warning, or fail status.
If a steady simulation fails to converge, e.g., at a high angle of attack, the agent first runs a low-angle-of-attack case on the same mesh and then reruns the failed case using that solution as the initial condition; if the case still fails, the agent reports the failure instead of repeating the recovery.
Finally, the agent returns a case summary with the aerodynamic coefficients and convergence metrics, together with convergence histories, flow-field contours, and pressure profiles, which are collected in an HTML gallery and can be further inspected through the interactive Trame server.

Figure~\ref{fig_result_airfoil_cfd} shows the multi-case airfoil CFD workflow.
In a single prompt, the user requests four CFD simulations with distinct airfoil profiles and flow conditions: (1) the S809 airfoil at $Ma=0.3$, $Re=2\times10^6$, and $\alpha=3^\circ$ using the $k$-$\omega$ SST turbulence model; (2) the RAE2822 airfoil at $Ma=0.75$, $Re=2\times10^6$, and $\alpha=2^\circ$; (3) the NACA0012 airfoil at $Ma=2.0$, $Re=2\times10^7$, and $\alpha=1^\circ$ using the HiSA solver; and (4) an unsteady simulation of the NACA4415 airfoil at $Ma=0.05$, $Re=10^6$, and $\alpha=20^\circ$ for 20 flow-through times.
All cases share the same mesh specification of about 20K cells with $y^+=5$, and all simulations use 8 CPU cores.
These four cases are intentionally chosen to cover the subsonic, transonic, supersonic, and low-speed post-stall regimes, which typically require different solvers, turbulence models, and solution strategies when set up manually.
The agent selects the \texttt{multi-case-multi-prereq} scenario, which first generates the four meshes using the prerequisite \texttt{generate-cfd-mesh} skill and then runs the four CFD simulations as a single batch.
Once the simulations are completed, the agent returns the case summaries and post-processing figures.
For each case, the agent generates a full set of post-processing figures, including the mesh, flow-field contours, pressure profiles, residual convergence histories, and force time histories.
For brevity, Fig.~\ref{fig_result_airfoil_cfd} shows only a subset of these figures, namely one flow-field contour for each case, together with one additional figure per case, i.e., the mesh, pressure profile, residual history, and drag time history.
The figures capture the main flow features of each regime, such as the upper-surface shock of the transonic RAE2822 airfoil (Figs.~\ref{fig_result_airfoil_cfd}c and d), the bow shock ahead of the supersonic NACA0012 airfoil (Fig.~\ref{fig_result_airfoil_cfd}e), and the massive flow separation and vortex shedding of the post-stall NACA4415 airfoil (Fig.~\ref{fig_result_airfoil_cfd}g).
The user can also customize the post-processing through the prompt; e.g., as requested, the drag time history of the unsteady case is plotted only for the last 10\% of the simulated time (Fig.~\ref{fig_result_airfoil_cfd}h).
In addition, the case summaries report a convergence status for each case following Principle 3: the S809 and NACA4415 cases pass the convergence check, whereas the agent flags a residual drop warning for the RAE2822 case and a drag-variation warning for the NACA0012 case, so that the user is aware of these cases before using their results.

\begin{table}[!t]
\centering
\caption{Adjoint-based airfoil aerodynamic shape optimization problem setup with the default settings. The superscript ``bl" refers to the baseline configuration, and $C_L^*$ is the user-prescribed lift coefficient.}
\begin{tabular}{ p{2.4cm} p{4.1cm} p{6.1cm} r }
\hline
& Function/Variable & Description & Quantity \\
\hline
Minimize & $C_D$ & Airfoil drag coefficient & 1 \\
 & & & \\
with respect to & $0^{\circ} \leq \alpha \leq 10^{\circ}$ & Angle of attack & 1 \\
 & $-0.5\leq x_\textrm{CST} \leq 0.5 $ & CST coefficients for airfoil shape & 12\\
 & & $\textbf{Total Design Variables}$ & $\textbf{13}$\\ 
 & & & \\
subject to  & $C_L \ge C_L^*$ & Lift constraint & 1\\
  & $V \ge V^\textrm{bl} $ & Volume constraint & 1\\
  & $0.5t^\textrm{bl} \le t \le 1.5t^\textrm{bl} $ & Thickness constraint & 5\\
  & $C_\textrm{LE}^1 = 0 $ & Leading edge C1 continuity constraint  & 1\\
  & $r_\textrm{LE} \ge 0.7 r_\textrm{LE}^\textrm{bl} $ & Leading edge radius constraint  & 1\\
 & & $\textbf{Total Constraint Functions}$ & $\textbf{9}$\\
\hline
\end{tabular}
\label{tab_opt_summary_airfoil}
\end{table}

Next, we demonstrate the airfoil aerodynamic shape optimization skill, whose default problem formulation is summarized in Table~\ref{tab_opt_summary_airfoil}.
The objective function is the drag coefficient computed by CFD, which is currently the only supported objective for the airfoil agent.
The skill also supports multipoint optimization, in which the user prescribes multiple target lift coefficients together with their weights, and the objective becomes the weighted sum of the drag coefficients at these operating points.
The user can choose among the gradient-based optimizers UNO (default), SNOPT, and SLSQP, which use the DAFoam adjoint derivatives, and the gradient-free EGO optimizer described in Sec.~\ref{sec_method_components}.
The design variables are the angle of attack and the class-shape transformation (CST) coefficients that parameterize the airfoil shape.
By default, six CST coefficients are used for each of the upper and lower surfaces, resulting in 12 shape design variables, and the user can adjust this number through the prompt to obtain a coarser or finer shape parameterization.
The lift constraint requires $C_L$ to be no less than the user-prescribed value, while the remaining geometric constraints ensure that the optimized airfoil remains structurally and practically feasible.
The thickness and volume constraints are active by default, but the user can switch them off or prescribe different bounds through the prompt.
The thickness constraints are implemented as linear constraints on the CST coefficients.
Because each pair of upper and lower CST coefficients controls the local airfoil thickness near a corresponding chordwise location, we constrain the difference between each pair of upper and lower coefficients to be between 50\% and 150\% of its baseline value, excluding the first pair that is associated with the leading edge.
These linear constraints have exact and constant derivatives and therefore incur negligible computational cost.
The volume constraint requires the volume of the airfoil geometry to be no less than its baseline value.
The volume is computed by the mass-properties tool of OpenVSP and normalized by its baseline value, and its derivatives with respect to the CST coefficients are computed by finite differences, whose cost is negligible compared with that of the CFD adjoint computation.
The leading-edge $C^1$ continuity constraint requires the first upper and lower CST coefficients to have equal magnitudes, such that the upper and lower surfaces join smoothly.
In addition, the leading-edge radius constraint bounds the difference between the first pair of upper and lower CST coefficients relative to its baseline value and prevents the optimizer from producing a sharp leading edge that could degrade the off-design performance.
With the default settings, the optimization problem has 13 design variables and 9 constraints.

Figure~\ref{fig_result_airfoil_opt} shows the airfoil aerodynamic shape optimization workflow.
The user prompt specifies only the baseline NACA0012 airfoil, the mesh size (20K cells) and $y^+$ (50), the flow conditions ($Ma=0.2$ and $Re=5\times10^6$), a lift constraint of 0.5, and the number of CPU cores.
All remaining settings, including the CST shape parameterization, geometric constraints, adjoint solver configuration, and optimizer settings, are taken from the predefined defaults of the optimization skill, and these defaults are recorded in the workflow JSON file as described in Principle 4.
The agent selects the \texttt{single-case-with-prereq} scenario, generates the CFD mesh, and runs the gradient-based optimization in the background using DAFoam adjoint derivatives and the default UNO optimizer.
After the user checks the run status, the agent returns the optimization summary.
After 18 optimization iterations, the drag coefficient is reduced by 3.87\%, while all constraints are satisfied with a final feasibility of $4.61\times10^{-5}$ (Figs.~\ref{fig_result_airfoil_opt}d and f).
The optimized airfoil develops camber, which allows the required lift to be generated at a smaller angle of attack (Fig.~\ref{fig_result_airfoil_opt}g).
As a result, the leading-edge suction peak of the baseline airfoil is replaced by a flatter pressure distribution on the upper surface (Figs.~\ref{fig_result_airfoil_opt}a--c).
The evolution of the CST design variables, e.g., the lower-surface CST coefficients, is also reported (Fig.~\ref{fig_result_airfoil_opt}h), allowing the user to inspect how the shape changes during the optimization.

An important observation from Fig.~\ref{fig_result_airfoil_opt} is that the agent reports the optimization status as ``warning'' rather than simply reporting a successful completion.
This is because the drag reduction (3.87\%) falls between the warning and pass thresholds of the objective-reduction criterion (1\% and 5\%, respectively; see Table~\ref{tab_review_criteria}), even though the flow and adjoint solutions converge, all constraints are satisfied, and the objective has plateaued.
This behavior follows Principle 3: the acceptance criteria for an optimization, i.e., the objective reduction, final feasibility, and flow and adjoint residual drops, are predefined by the developer and evaluated deterministically, and any criterion that is not fully met is explicitly flagged to the user instead of being hidden behind a seemingly successful run.
The user can then decide whether the modest drag reduction is acceptable for this design problem, or whether the optimization should be revisited, for example, by using a finer shape parameterization.

\subsubsection{Wing agent: CFD+FEA-based aerodynamic and aerostructural simulations and optimizations}
\label{sec_results_wing}

\begin{figure*}[!t]
  \centering
  \includegraphics[width=1.05\linewidth]{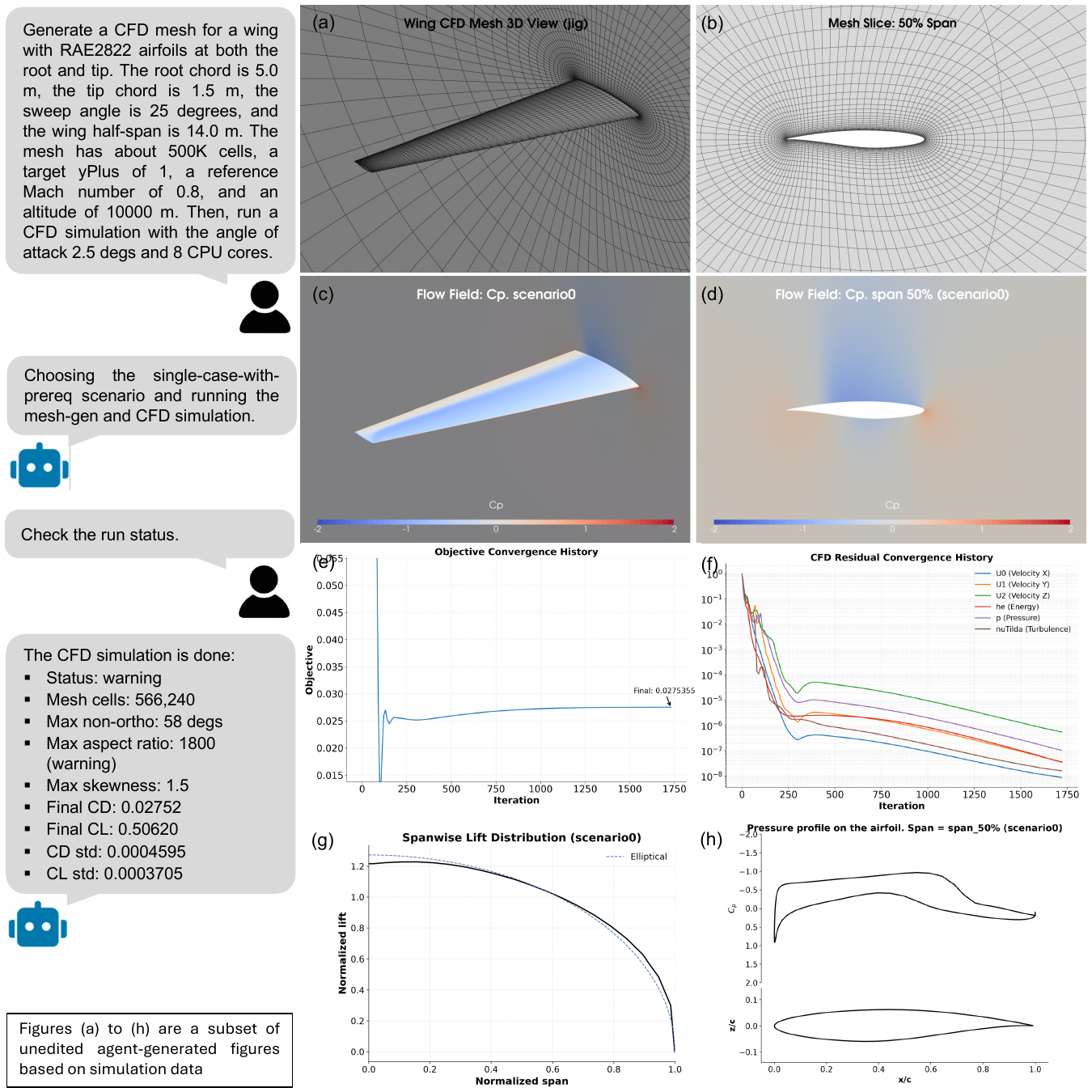}
  \caption{CFD simulation of a swept and tapered transonic wing initiated by a single prompt. Left: user--agent interaction. Right: agent-generated figures. (a) Three-dimensional view of the CFD mesh and (b) mesh slice at 50\% span. Pressure coefficient contours (c) on the wing surface and (d) at 50\% span. (e) Drag coefficient convergence history and (f) CFD residual history. (g) Spanwise lift distribution and (h) pressure profile at 50\% span. LLM: Codex-5.6-Luna.}
  \label{fig_result_wing_cfd}
\end{figure*}

\begin{figure*}[!t]
  \centering
  \includegraphics[width=1.05\linewidth]{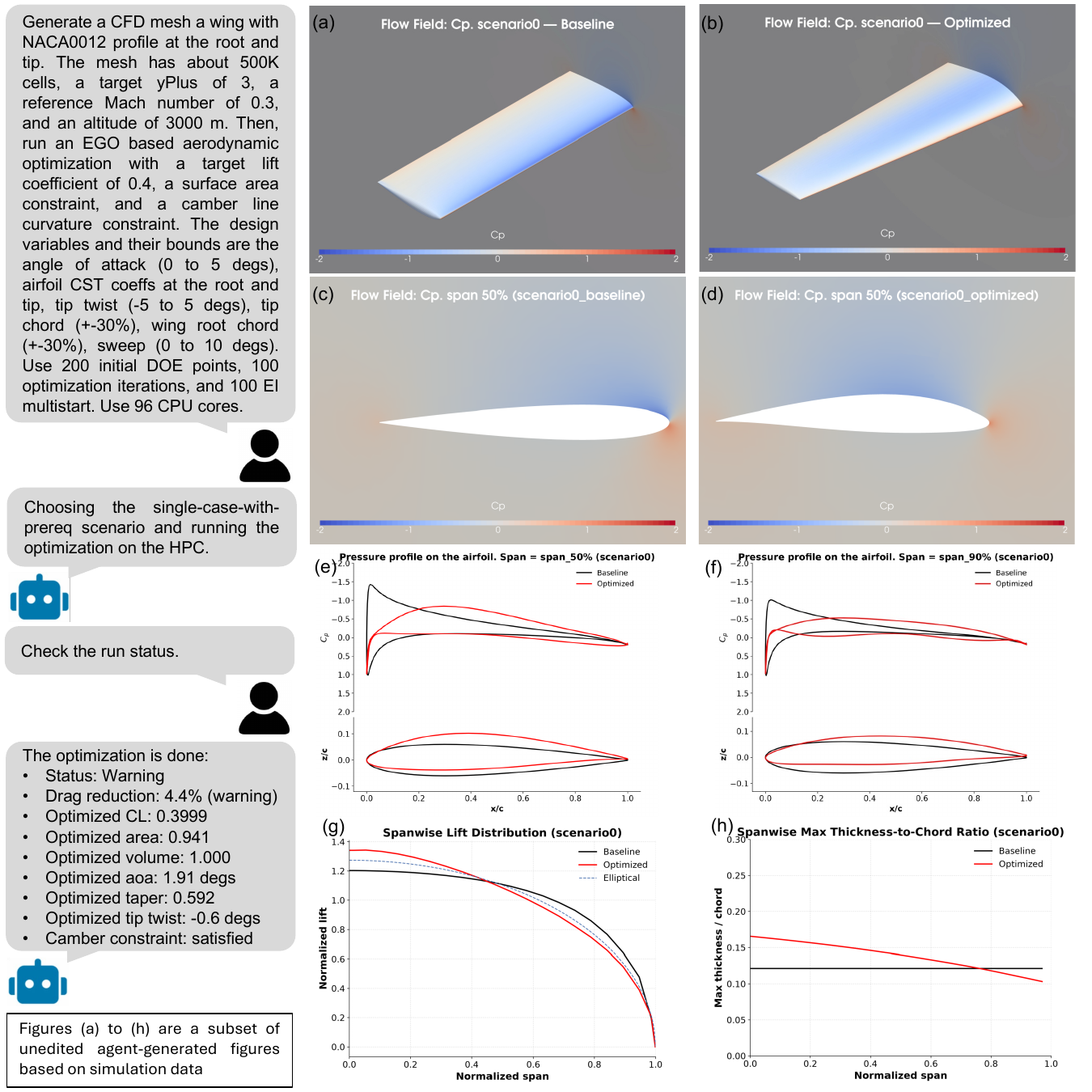}
  \caption{EGO-based aerodynamic optimization of a wing with combined shape and planform design variables initiated by a single prompt. Left: user--agent interaction. Right: agent-generated figures. Pressure coefficient contours of the (a) baseline and (b) optimized wings and (c, d) at 50\% span. Baseline and optimized pressure profiles at (e) 50\% and (f) 90\% span. (g) Spanwise lift distributions and (h) spanwise maximum thickness-to-chord ratios. LLM: Claude-Sonnet-5.}
  \label{fig_result_wing_opt}
\end{figure*}

\begin{figure*}[!t]
  \centering
  \includegraphics[width=1.05\linewidth]{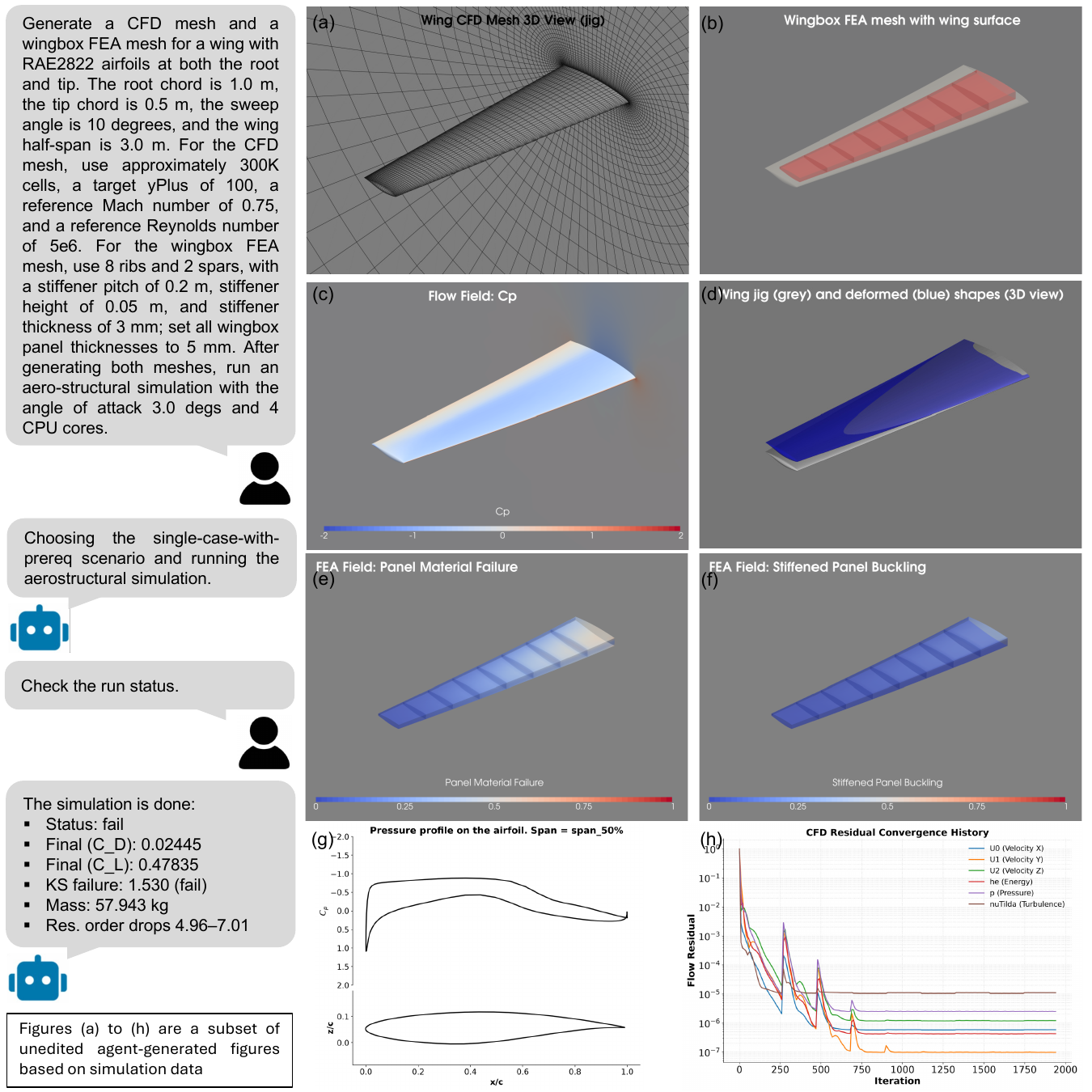}
  \caption{Aerostructural simulation of a wing with a stiffened wingbox initiated by a single prompt. Left: user--agent interaction. Right: agent-generated figures. (a) CFD mesh and (b) wingbox FEA mesh. (c) Pressure coefficient contour. (d) Jig (grey) and deformed (blue) wing shapes. (e) Panel material failure and (f) stiffened panel buckling indices. (g) Pressure profile at 50\% span and (h) CFD residual history. LLM: Codex-5.6-Luna.}
  \label{fig_result_wing_cfd_fea}
\end{figure*}

\begin{figure*}[!t]
  \centering
  \includegraphics[width=1.05\linewidth]{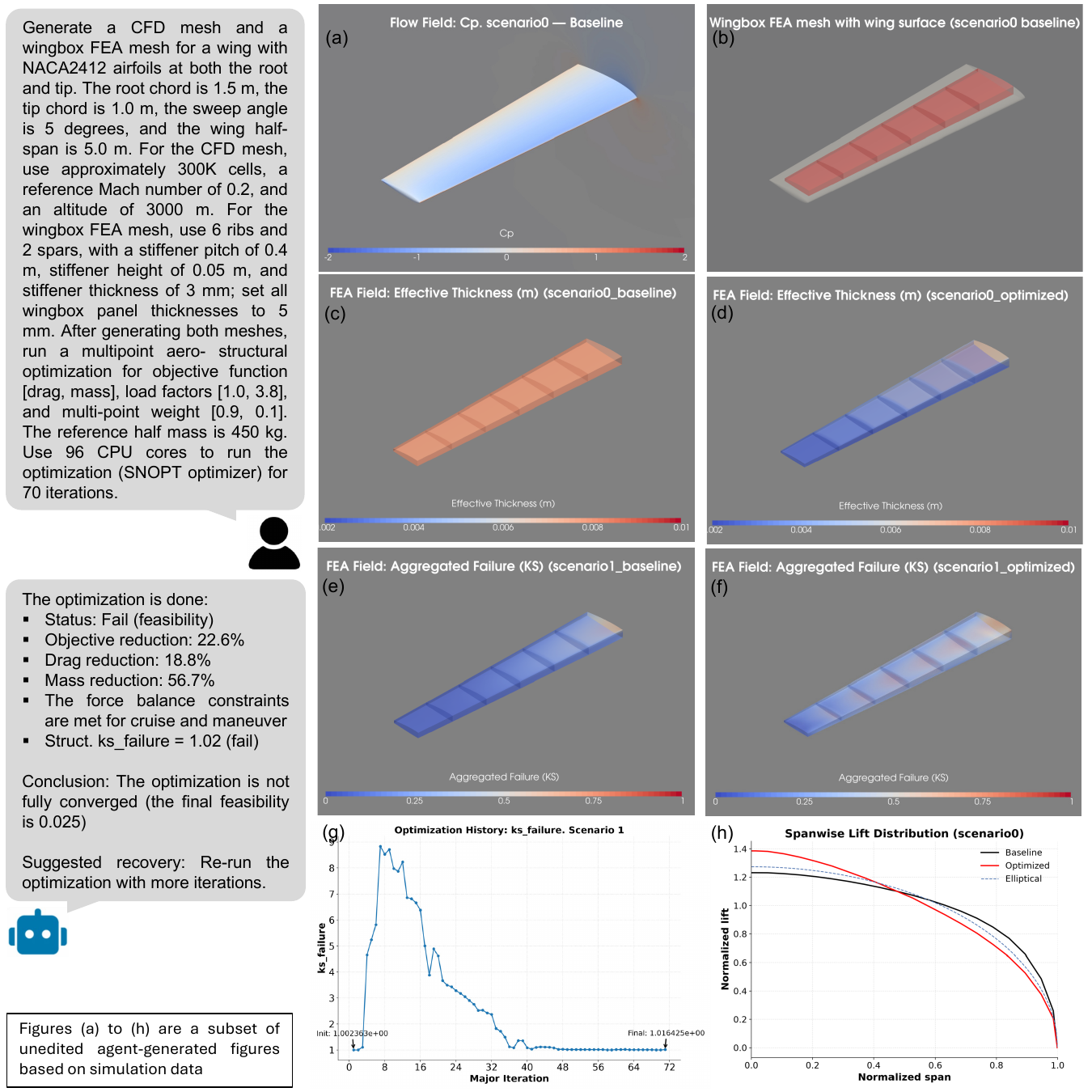}
  \caption{Multipoint aerostructural optimization of a wing with simultaneous shape and structural sizing initiated by a single prompt. Left: user--agent interaction. Right: agent-generated figures. (a) Baseline wing pressure contours. (b) CFD and FEA meshes. (c, d) Wingbox thickness distributions for the baseline and optimized designs, respectively. (e, f) Aggregated structural failure (KS) distributions for the baseline and optimized designs, respectively. (g) Optimization history of the aggregated structural failure index (KS) at the maneuver condition. (h) Spanwise lift distributions for the baseline and optimized designs. LLM: Claude-Sonnet-5.}
  \label{fig_result_wing_fsi_opt}
\end{figure*}

The wing agent is demonstrated using four workflows: a CFD analysis of a transonic wing (Fig.~\ref{fig_result_wing_cfd}), an EGO-based aerodynamic optimization with combined shape and planform design variables (Fig.~\ref{fig_result_wing_opt}), a coupled aerostructural simulation (Fig.~\ref{fig_result_wing_cfd_fea}), and a multipoint aerostructural optimization (Fig.~\ref{fig_result_wing_fsi_opt}).
The key capabilities demonstrated by these workflows are summarized in Table~\ref{tab_wing_demo}.
The wing agent shares the default-input handling, mesh-quality and convergence review, flow-solver selection, and recovery procedures of the airfoil agent described in Sec.~\ref{sec_results_airfoil}; therefore, we focus here on the capabilities that are specific to three-dimensional wings and aerostructural analysis.

\begin{table}[!t]
\centering
\small
\caption{Key capabilities demonstrated by the wing agent.}
\begin{tabular}{>{\raggedright\arraybackslash}p{3.6cm} p{7.4cm}}
\hline
Workflow & Key capabilities demonstrated \\
\hline
\textbf{CFD simulation} (Fig.~\ref{fig_result_wing_cfd}) & \vspace{-0.08in}
\begin{itemize}[leftmargin=*, nosep, topsep=-0pt]
    \item Multi-section wing geometry definition
    \item Transonic flow at a prescribed flight altitude
    \item Spanwise lift and sectional pressure distributions
\end{itemize}
\\
\hline
\textbf{Aero-optimization (EGO)} (Fig.~\ref{fig_result_wing_opt}) & \vspace{-0.08in}
\begin{itemize}[leftmargin=*, nosep, topsep=-0pt]
    \item Gradient-free EGO optimization
    \item Combined shape and planform design variables
    \item Lift, planform area, and geometric constraints
\end{itemize}
\\
\hline
\textbf{Aerostructural simulation} (Fig.~\ref{fig_result_wing_cfd_fea}) & \vspace{-0.08in}
\begin{itemize}[leftmargin=*, nosep, topsep=-0pt]
    \item Coupled CFD and FEA simulation
    \item Wingbox with prescribed ribs, spars, and stiffeners
    \item Structural deformation, failure, and buckling
\end{itemize}
\\
\hline
\textbf{Aerostructural optimization} (Fig.~\ref{fig_result_wing_fsi_opt}) & \vspace{-0.08in}
\begin{itemize}[leftmargin=*, nosep, topsep=-0pt]
    \item Adjoint-based coupled aerostructural optimization
    \item Multipoint cruise and maneuver conditions
    \item Simultaneous shape and structural sizing
    \item Force balance and structural failure constraints
\end{itemize}
\\
\hline
\end{tabular}
\label{tab_wing_demo}
\end{table}

The wing geometry is defined by an arbitrary number of spanwise sections, each with its own airfoil profile and chord, together with the span, leading-edge sweep, dihedral, and twist.
This parameterization allows the user to describe rectangular, tapered, and swept wings directly in the prompt.
The mesh skill generates the wing geometry in OpenVSP and extrudes a three-dimensional structured volume mesh from the wing surface, with mesh clustering near the leading edge, trailing edge, and wing tip that can be adjusted as advanced parameters.
When a flight altitude is prescribed, the Reynolds number is computed from the standard atmosphere model based on the mean aerodynamic chord of the generated wing.
Only steady simulations are currently supported for the wing agent.
In addition to the outputs of the airfoil agent, the wing agent reports the spanwise lift distribution together with the elliptical distribution, and pressure profiles at user-selected spanwise locations (default to 10\%, 50\%, and 90\%), which are commonly used to assess the performance of three-dimensional wings.

Figure~\ref{fig_result_wing_cfd} shows a CFD simulation of a swept and tapered wing with RAE2822 sections, a root chord of 5.0~m, a tip chord of 1.5~m, a sweep angle of $25^\circ$, and a half-span of 14.0~m, at $Ma=0.8$, an altitude of 10,000~m, and $\alpha=2.5^\circ$.
The prompt prescribes a mesh with about 500K cells and $y^+=1$, and the agent selects the \texttt{single-case-with-prereq} scenario to generate the mesh and run the simulation.
In the returned summary, the agent reports the status as ``warning'' and explicitly flags that the maximum mesh aspect ratio (1800) exceeds the predefined pass threshold, although it remains below the failure threshold.
Such high-aspect-ratio cells are expected near the wall for a $y^+=1$ mesh on a large wing, and reporting them allows the user to make an informed decision on whether to accept the result or refine the mesh.
Figure~\ref{fig_result_wing_cfd} shows a subset of the agent-generated figures, including the three-dimensional and sectional mesh views, the surface and sectional pressure contours, the convergence histories, the spanwise lift distribution, and the pressure profile at 50\% span.

\begin{table}[!t]
\centering
\caption{EGO-based wing aerodynamic optimization problem setup for the case in Fig.~\ref{fig_result_wing_opt}. The superscript ``bl" refers to the baseline configuration.}
\begin{tabular}{ p{2.4cm} p{4.1cm} p{6.1cm} r }
\hline
& Function/Variable & Description & Quantity \\
\hline
Minimize & $C_D$ & Wing drag coefficient & 1 \\
 & & & \\
with respect to & $0^{\circ} \leq \alpha \leq 5^{\circ}$ & Angle of attack & 1 \\
 & $-0.4\leq x_\textrm{CST} \leq 0.4 $ & CST coefficients at the root and tip & 24\\
 & $ -5^{\circ}\leq \gamma \leq 5^{\circ} $ & Wing tip twist & 1\\
 & $ 0.7c^\textrm{bl} \leq c \leq 1.3c^\textrm{bl} $ & Wing root and tip chords & 2\\
 & $ 0^{\circ}\leq \beta \leq 10^{\circ} $ & Wing sweep & 1\\
 & & $\textbf{Total Design Variables}$ & $\textbf{29}$\\ 
 & & & \\
subject to  & $C_L \ge 0.4$ & Lift constraint & 1\\
  & $A \le A^\textrm{bl}$ & Planform area constraint & 1\\
  & $V \ge V^\textrm{bl}$ & Volume constraint & 1\\
  & $0.5t^\textrm{bl} \le t \le 1.5t^\textrm{bl} $ & Thickness constraint & 10\\
  & $r_\textrm{LE} \ge 0.7r_\textrm{LE}^\textrm{bl} $ & Leading-edge radius constraint & 2\\
  & $C_\textrm{LE}^1 = 0 $ & Leading edge C1 continuity constraint  & 2\\
  & $c_\textrm{tip} \le c_\textrm{root} $ & Monotonic chord constraint  & 1\\
  & $C_\textrm{airfoil} < C^\textrm{bl}_\textrm{airfoil} $ & Airfoil camber curvature constraint  & 34\\
 & & $\textbf{Total Constraint Functions}$ & $\textbf{52}$\\
\hline
\end{tabular}
\label{tab_aero_opt_summary_wing}
\end{table}

Next, we demonstrate the wing aerodynamic optimization skill.
Compared with the airfoil agent, the wing optimization skill supports additional planform design variables.
Through the prompt, the user selects the active design variables from the sectional CST coefficients, twists, sweeps, dihedrals, and chords, and can adjust their bounds. If no design variables are specified, the shape and twist are used by default.
The thickness, leading-edge continuity, leading-edge radius, and volume constraints are applied to every wing section in the same manner as for the airfoil agent.
In addition, the user can activate a planform area constraint and a same-profile constraint, which keeps the airfoil profiles of all spanwise sections identical.
When the chords are design variables, linear monotonicity constraints are automatically added to ensure that the chord does not increase from root to tip.
An optional camber line curvature constraint can be imposed to avoid wavy sectional airfoil profiles.
Both single-point and multipoint optimizations are supported using either the gradient-based optimizers or the EGO optimizer.
For gradient-based optimization, if the adjoint linear equation fails to converge, the post-context instructions direct the agent to increase the maximum number of linear iterations or the fill level of the preconditioner, depending on the observed residual convergence trend.

Figure~\ref{fig_result_wing_opt} shows an EGO-based aerodynamic optimization of the default rectangular wing with NACA0012 sections at $Ma=0.3$ and an altitude of 3000~m.
The prompt prescribes a target lift coefficient of 0.4, a planform area constraint, a camber curvature constraint, and the active design variables and their bounds, together with 200 initial DOE samples, 100 EGO iterations, and 100 EI multi-start.
The resulting problem, with 29 design variables and 52 constraints, is summarized in Table~\ref{tab_aero_opt_summary_wing}.
The agent selects the \texttt{single-case-with-prereq} scenario, generates the mesh, and runs the optimization on the HPC system.
The optimized wing reduces the drag by 4.4\% while satisfying the lift, volume, and area constraints.
The agent-generated figures show how the optimizer modifies both the sectional shapes and the planform: the optimized wing has a thicker root section and a thinner tip section (Fig.~\ref{fig_result_wing_opt}h), and its spanwise lift distribution moves closer to the elliptical distribution (Fig.~\ref{fig_result_wing_opt}g). The remaining deviation from the elliptical distribution is primarily due to the limited number of spanwise sections available for geometry parameterization.
This case also shows that switching from gradient-based to gradient-free optimization requires only changing the optimizer name in the prompt, while the problem setup, constraints, and post-processing remain the same. Similar to the airfoil optimization, the wing optimization returns a warning for drag reduction magnitude. 

For aerostructural analysis, the \texttt{generate-aero-struct-mesh} skill generates both the CFD mesh and a wingbox FEA mesh.
The user prescribes the number of ribs and spars, the target number of shell elements, the spanwise extent of the wingbox, and the chordwise positions of the front and rear spars.
The wingbox skins, ribs, and spars are modeled as stiffened shell panels with smeared stiffeners, whose pitch, height, thickness, and flange width, together with the panel thickness, can be specified through the prompt.
The user prescribes either the angle of attack or a force balance condition, in which case the angle of attack is adjusted until the lift equals the aircraft weight. The aircraft weight is based on the prescribed reference aircraft mass (excluding the wingbox) and the computed wingbox mass.
In addition to the CFD convergence checks, the agent evaluates the convergence of the coupled aerostructural solution based on the drop of the coupled residuals and the changes of the drag and lift coefficients between coupling iterations.
The returned results include the wingbox mass, the Kreisselmeier--Steinhauser (KS) aggregated failure index with a prescribed safety factor, the jig and deformed wing shapes, and the material failure and buckling fields of the wingbox.

Figure~\ref{fig_result_wing_cfd_fea} shows an aerostructural simulation of a tapered and swept wing with RAE2822 sections at $Ma=0.75$, $Re=5\times10^6$, and $\alpha=3^\circ$.
The prompt prescribes a CFD mesh with about 300K cells and a wingbox with 8 ribs and 2 spars, together with the stiffener pitch, height, thickness, and the panel thickness.
The agent selects the \texttt{single-case-with-prereq} scenario, generates both meshes, and runs the coupled simulation.
The returned summary includes the drag and lift coefficients, the wingbox mass, the KS failure index, and the residual drops of the coupled solution.
Notably, the simulation status is ``fail'':  although the coupled solution has converged, the reported KS failure index (1.53) exceeds the threshold, which indicates that the prescribed wingbox would fail at this flight condition.
Separating the convergence status from the design evaluation in this way allows the user to trust the computed results while still identifying that the structure must be resized, which motivates the aerostructural optimization presented next.
Compared with the aerodynamic-only wing CFD case in Fig.~\ref{fig_result_wing_cfd}, the aerostructural workflow returns additional structural figures, including the wingbox FEA mesh with the prescribed ribs and spars embedded in the wing surface (Fig.~\ref{fig_result_wing_cfd_fea}b), the jig and deformed wing shapes (Fig.~\ref{fig_result_wing_cfd_fea}d), and the panel material failure and stiffened panel buckling contours on the wingbox (Figs.~\ref{fig_result_wing_cfd_fea}e and f).
In addition to the figures shown here, the agent generates a full set of structural contours for each aerostructural simulation, namely the vertical displacement; the effective, panel, and stiffener thicknesses and the stiffener height; the panel and stiffener material failure; the local panel buckling between stiffeners; and the KS-aggregated failure.
For brevity, only a subset of these figures is shown in Fig.~\ref{fig_result_wing_cfd_fea}.

Next, we demonstrate the aerostructural optimization skill.
In addition to the shape and planform design variables of the aerodynamic optimization, the structural sizing design variables include the length, panel thickness, stiffener height, and stiffener thickness of each wingbox panel.
Because each panel has four sizing variables, the number of structural design variables grows quickly with the number of panels and can easily reach hundreds.
To reduce this number, the user can optionally use piecewise linear interpolation.
In this approach, the sizing variables (panel thickness, stiffener height, and stiffener thickness) are defined only at a few user-prescribed spanwise stations, e.g., the wing root and tip.
The sizing variables of each panel are then linearly interpolated from these stations based on the panel's spanwise location.
This interpolation is done separately for the upper skin, lower skin, spars, and ribs.
This method reduces the structural sizing variables to 12 per spanwise station, independent of the number of panels; the panel lengths are then either kept as design variables tied to the geometry (gradient-based) or computed directly from the deformed structural mesh at each evaluation (gradient-free).
This compact parameterization enables EGO-based aerostructural optimization, although only the gradient-based optimization with per-panel sizing variables is demonstrated in this paper.
Multipoint optimization is defined by prescribing multiple load factors together with their weights.
For the load factor of 1.0 (cruise), the angle of attack is adjusted to satisfy the force balance, i.e., the lift equals the weight; for the other load factors (maneuver), the far-field velocity is adjusted instead to satisfy the corresponding force balance, which avoids the convergence difficulties associated with high angles of attack.
The structural constraints include the KS aggregated material failure and buckling constraints at each flight condition and the stiffener sizing constraints, in addition to the geometric constraints of the aerodynamic optimization.
In addition, empirical linear constraints are imposed on the stiffener height-to-thickness and stiffener-to-panel thickness ratios. For the smeared-stiffener model, an equality linear constraint is imposed to ensure that the stiffener length matches the panel length.
Before the optimization, a feasible baseline design is found using the Newton method in Eq.~\eqref{eq:ffd_newton}.
For the two-point case, three variables are adjusted to satisfy three constraints: the angle of attack for the cruise force balance, the far-field velocity for the maneuver force balance, and a uniform offset added to all panel and stiffener thicknesses for the maneuver structural failure constraint ($f_\textrm{FEA}=1$).
The uniform offset preserves the initial thickness distribution while making the failure constraint active.
\begin{table}[!t]
\centering
\caption{Multipoint wing aerostructural optimization problem setup for the case in Fig.~\ref{fig_result_wing_fsi_opt}. The superscript ``bl" refers to the baseline configuration.}
\begin{tabular}{ p{2.4cm} p{4.1cm} p{6.1cm} r }
\hline
& Function/Variable & Description & Quantity \\
\hline
Minimize & $0.9 C_D / C_D^\textrm{ref}  + 0.1 W/W^\textrm{ref}$ & Weighted drag (cruise) and weight (maneuver) & 1 \\
 & & & \\
with respect to & $0^{\circ} \leq \alpha \leq 10^{\circ}$ & Angle of attack (cruise) & 1 \\
 & $ 0.5U_\textrm{0}  \leq U_\textrm{far} \leq 3U_\textrm{0} $ & Far field velocity (maneuver) & 1 \\
 & $-0.5\leq x_\textrm{CST} \leq 0.5 $ & CST coefficients for sectional wing shape & 24\\
 & $ -10^{\circ}\leq \gamma \leq 10^{\circ} $ & Wing tip twist & 1\\
 & $ 2 ~\textrm{mm} \leq t_\textrm{panel} \leq 50 ~\textrm{mm} $ & Wingbox panel thickness & 30\\
  & $ 2 ~\textrm{mm} \leq t_\textrm{stif} \leq 50 ~\textrm{mm} $ & Wingbox stiffener thickness  & 30\\
 & $ l_\textrm{panel} \ge 0 $ & Wingbox panel length & 30\\
 & $ h_\textrm{stif} \ge 10 ~\textrm{mm}  $ & Wingbox stiffener height & 30\\
 & & $\textbf{Total Design Variables}$ & $\textbf{147}$\\ 
 & & & \\
subject to  & $L = W$ & Force balance constraint (cruise) & 1\\
  & $L = 3.8W$ & Force balance constraint (maneuver) & 1\\
  & $f_\textrm{FEA} < 1.0 $ & Aggregated buckling and material failure constraint (cruise and maneuver) & 2\\
  & $ 5 \leq h_\textrm{stif}/t_\textrm{stif} \leq 30 $ & Stiffener height to thickness ratio & 60\\
  & $ t_\textrm{stif}/t_\textrm{panel} \le 15 $ & Stiffener to panel thickness ratio & 30\\
  & $ l_\textrm{panel} = l_\textrm{panel}^\textrm{geo} $ & Panel length consistency constraint & 30\\
  & $V \ge V^\textrm{bl} $ & Wing volume constraint & 1\\
  & $0.5t^\textrm{bl} \le t \le 1.5t^\textrm{bl} $ & Wing thickness constraint & 10\\
  & $r_\textrm{LE} \ge 0.7r_\textrm{LE}^\textrm{bl} $ & Leading-edge radius constraint & 2\\
  & $C_\textrm{LE}^1 = 0 $ & Wing leading edge continuity constraint  & 2\\
 & & $\textbf{Total Constraint Functions}$ & $\textbf{139}$\\
\hline
\end{tabular}
\label{tab_opt_summary_wing}
\end{table}

Figure~\ref{fig_result_wing_fsi_opt} shows a multipoint aerostructural optimization of a tapered and swept wing with NACA2412 sections at $Ma=0.2$ and an altitude of 3000 m.
The prompt prescribes the CFD and FEA meshes, the initial stiffener and panel dimensions, a reference half-aircraft mass of 450~kg, and two flight conditions with load factors of 1.0 (cruise) and 3.8 (maneuver) and weights of 0.9 (drag) and 0.1 (mass), respectively.
The resulting problem, with 147 design variables and 139 constraints, is summarized in Table~\ref{tab_opt_summary_wing}, and the agent runs it on the HPC system using the SNOPT optimizer requested by the user.
While the initial panel and stiffener thickness are uniform, the optimizer reduces the thickness at the tip and increases it at the root to reduce weight (Figs.~\ref{fig_result_wing_fsi_opt}c and d), leading to a more uniform failure distribution (Figs.~\ref{fig_result_wing_fsi_opt}f), compared with the baseline design where a high failure index region is found primarily near the root.
Because the lighter wingbox reduces the aircraft weight and therefore the lift required for force balance, the structural sizing also contributes to the cruise drag reduction, a coupled tradeoff that can only be captured by the aerostructural optimization.
The optimization reduces the cruise drag by 18.8\% and the wingbox mass by 56.7\%, and the force balance constraints are satisfied at the optimized point.
However, the structural failure constraint is violated (the final \texttt{ks\_failure} is slightly above 1.0; see Fig.~\ref{fig_result_wing_fsi_opt}g), and the agent reports a failure. Following the post-context instructions, the agent analyzes the cause of the violation and recommends rerunning the optimization with more iterations to achieve tighter constraint satisfaction.
Note that the maximum number of optimization iterations was intentionally limited in this case to demonstrate the agent's ability to identify and diagnose an unconverged optimization; with more iterations, the failure constraint can be satisfied.

\subsubsection{Aircraft agent: CFD-based aerodynamic simulations and optimizations}
\label{sec_results_aircraft}

\begin{figure*}[!t]
  \centering
  \includegraphics[width=1.05\linewidth]{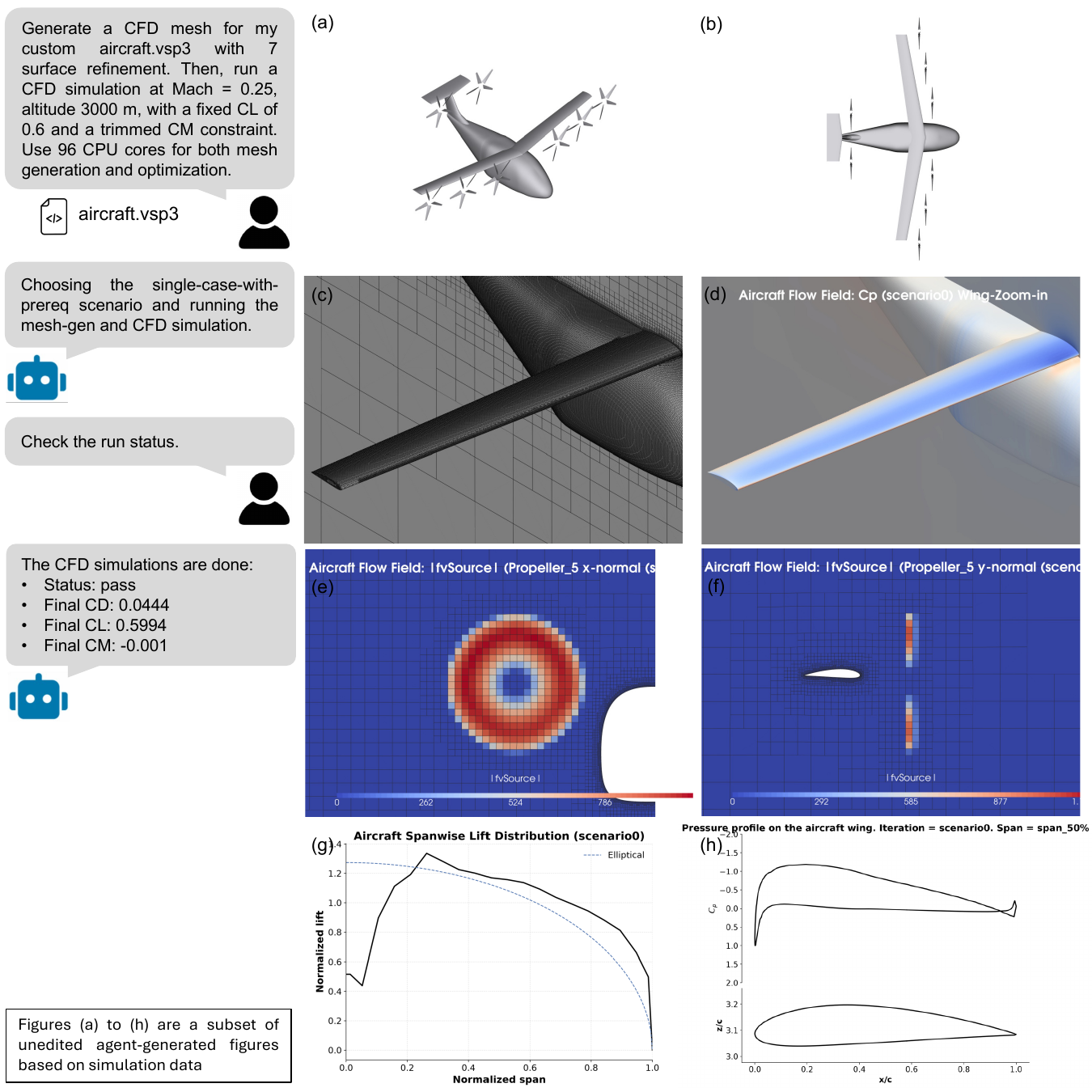}
  \caption{Trimmed CFD simulation of a user-provided distributed-propulsion aircraft initiated by a single prompt. The geometry is based on the NASA tilt-wing eVTOL concept~\cite{whiteside2021design} and is downloaded and modified from VSP Airshow. Left: user--agent interaction. Right: agent-generated figures. (a) Three-dimensional and (b) top views of the aircraft geometry. (c) CFD mesh near the wing and (d) pressure coefficient contour on the wing surface. Actuator-disk source magnitude on the (e) $x$-normal and (f) $y$-normal slices through one propeller. (g) Spanwise lift distribution and (h) pressure profile at 50\% span. LLM: Claude-Sonnet-5.}
  \label{fig_result_aircraft_cfd}
\end{figure*}

\begin{figure*}[!t]
  \centering
  \includegraphics[width=1.05\linewidth]{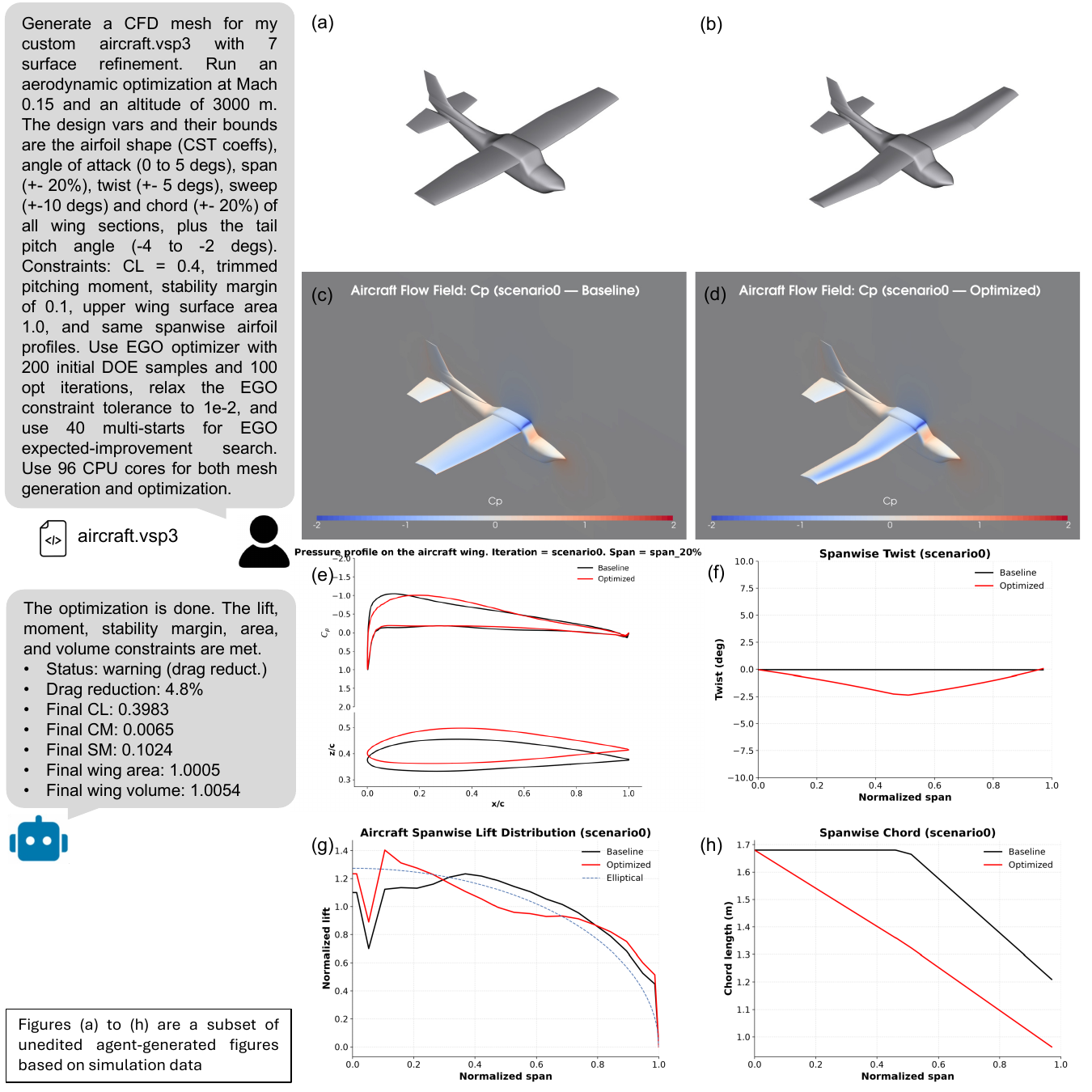}
  \caption{EGO-based aerodynamic optimization of a user-provided general-aviation aircraft with trim and stability constraints initiated by a single prompt. The geometry is based on the Cessna 172 and is downloaded and modified from VSP Airshow. Left: user--agent interaction. Right: agent-generated figures. (a) Baseline and (b) optimized aircraft geometries. Pressure coefficient contours of the (c) baseline and (d) optimized aircraft. (e) Baseline and optimized pressure profiles and airfoil shapes at 20\% span. Spanwise distributions of the (f) twist, (g) lift, and (h) chord. LLM: Claude-Sonnet-5.}
  \label{fig_result_aircraft_opt}
\end{figure*}

The aircraft agent is demonstrated using two workflows: a trimmed CFD analysis of a user-provided distributed-propulsion electric aircraft (Fig.~\ref{fig_result_aircraft_cfd}) and an EGO-based aerodynamic optimization of a user-provided light general-aviation aircraft with trim and stability constraints (Fig.~\ref{fig_result_aircraft_opt}).
The key capabilities demonstrated by these workflows are summarized in Table~\ref{tab_aircraft_demo}.
The aircraft agent shares the default-input handling, convergence review, flow-solver selection, and recovery procedures of the airfoil and wing agents; therefore, we focus here on the capabilities that are specific to full aircraft configurations.

\begin{table}[!t]
\centering
\small
\caption{Key capabilities demonstrated by the aircraft agent.}
\begin{tabular}{>{\raggedright\arraybackslash}p{3.6cm} p{7.4cm}}
\hline
Workflow & Key capabilities demonstrated \\
\hline
\textbf{Trimmed CFD} (Fig.~\ref{fig_result_aircraft_cfd}) & \vspace{-0.08in}
\begin{itemize}[leftmargin=*, nosep, topsep=-0pt]
    \item User-provided OpenVSP aircraft geometry
    \item CFD mesh generation for complex geometries
    \item Propellers modeled as actuator disks
    \item Fixed-lift and trimmed simulation
\end{itemize}
\\
\hline
\textbf{EGO optimization} (Fig.~\ref{fig_result_aircraft_opt}) & \vspace{-0.08in}
\begin{itemize}[leftmargin=*, nosep, topsep=-0pt]
    \item Gradient-free EGO optimization
    \item Junction-preserving mesh deformation
    \item Wing shape, planform, and tail design variables
    \item Trim, static stability, and geometric constraints
\end{itemize}
\\
\hline
\end{tabular}
\label{tab_aircraft_demo}
\end{table}

Unlike the airfoil and wing agents, the aircraft agent can start from a user-provided OpenVSP model, as described in Sec.~\ref{sec_method_components}.
When the user refers to their own geometry in the prompt, the agent follows the pre-context instructions to map the requested geometry changes, e.g., span, chord, twist, and sweep of each wing section or the tail pitch angle, to the exact component names in the user's OpenVSP file before generating the mesh.
The mesh skill exports the components as surface triangulations (STL) and generates an unstructured volume mesh using \texttt{snappyHexMesh}, where a single surface refinement level controls the overall mesh size and the user can optionally prescribe the number of prism layers and a local refinement box.
Propellers defined in the OpenVSP model are not meshed; instead, each OpenVSP propeller component is automatically converted into an actuator disk whose inputs are read directly from that component's parameters and attributes.
Specifically, the disk center is taken from the component location, the outer radius from the propeller diameter, the inner (hub) radius from the radius fraction of the root blade section, and the target thrust from a user-defined \texttt{Thrust} attribute of the component.
The thrust is distributed over a smoothed cylindrical annulus, and its magnitude is adjusted during the CFD simulation to match the target thrust.
During meshing, a refinement region is automatically added around each disk, with its refinement level chosen such that the disk diameter is resolved by a sufficient number of cells.
If the mesh-quality check fails, the post-context instructions direct the agent to reduce the number of prism layers and regenerate the mesh.
For the CFD simulation, the user can prescribe either a fixed angle of attack or a fixed-lift, trimmed condition; in the latter case, the angle of attack and the tail pitch angle are adjusted simultaneously using the Newton method in Eq.~\eqref{eq:ffd_newton} until the target lift coefficient and zero pitching moment are reached.
In addition to the outputs of the wing agent, the aircraft agent reports the pitching moment coefficient and the actuator-disk source fields on slices through each propeller.

Figure~\ref{fig_result_aircraft_cfd} shows a CFD simulation of a user-provided distributed-propulsion electric aircraft with eight wing-mounted propellers at $Ma=0.25$ and an altitude of 3000~m.
The aircraft is based on the NASA tilt-wing electric vertical takeoff and landing (eVTOL) concept~\cite{whiteside2021design}, whose OpenVSP geometry is downloaded and modified from the VSP Airshow repository\footnote{\url{https://airshow.openvsp.org}}.
The prompt specifies only the user's OpenVSP file, a surface refinement level of 7, the flow conditions, and a fixed-lift and trimmed condition, together with the number of CPU cores on the HPC system.
The agent sets the tail pitch angle as a geometry input of the mesh skill, as required by the trim procedure, selects the \texttt{single-case-with-prereq} scenario, and runs the mesh generation and CFD simulation.
The returned summary reports a ``pass'' status, the drag and lift coefficients, and a pitching moment coefficient of $-0.001$, indicating that the aircraft is trimmed.
The agent-generated figures show the propeller actuator disks (Figs.~\ref{fig_result_aircraft_cfd}e and f) and a spanwise lift distribution that deviates noticeably from the elliptical distribution because of the fuselage and the propellers (Fig.~\ref{fig_result_aircraft_cfd}g).
Setting up such a case manually, i.e., meshing a complete aircraft with propellers, defining the actuator disks, and trimming the aircraft, typically requires substantial expertise and effort, whereas here it is initiated by a single prompt.

\begin{table}[!t]
\centering
\caption{EGO-based aircraft aerodynamic optimization problem setup for the case in Fig.~\ref{fig_result_aircraft_opt}. The superscript ``bl" refers to the baseline configuration.}
\begin{tabular}{ p{2.4cm} p{5.1cm} p{5.1cm} r }
\hline
& Function/Variable & Description & Quantity \\
\hline
Minimize & $C_D$ & Aircraft drag coefficient & 1 \\
 & & & \\
with respect to & $0^{\circ} \leq \alpha \leq 5^{\circ}$ & Angle of attack & 1 \\
 & $x_\textrm{CST}$ & CST coefficients of wing sections & 36\\
 & $ -5^{\circ}\leq \gamma - \gamma^\textrm{bl} \leq 5^{\circ} $ & Wing twists & 2\\
 & $ 0.8c^\textrm{bl} \leq c \leq 1.2c^\textrm{bl} $ & Wing chords & 2\\
 & $ 0.8b^\textrm{bl}\leq b \leq 1.2b^\textrm{bl} $ & Wing spans & 2\\
 & $ -10^{\circ}\leq \beta - \beta^\textrm{bl} \leq 10^{\circ} $ & Wing sweeps & 2\\
 & $ -4^{\circ}\leq \theta_\textrm{tail} \leq -2^{\circ} $ & Tail pitch angle & 1\\
 & $ -0.05 \leq \Delta x_\textrm{cg}/\textrm{MAC} \leq 0.05  $ & Center of gravity & 1\\
 & & $\textbf{Total Design Variables}$ & $\textbf{47}$\\
 & & & \\
subject to  & $C_L = 0.4$ & Lift constraint & 1\\
  & $C_M = 0$ & Pitching moment constraint & 1\\
  & $SM \ge 0.1$ & Static stability margin constraint & 1\\
  & $A \le A^\textrm{bl}$ & Wing surface area constraint & 1\\
  & $V \ge V^\textrm{bl}$ & Wing volume constraint & 1\\
  & $x_\textrm{CST} = x_\textrm{CST}^\textrm{root}$ & Same-profile constraint & 24\\
 & & $\textbf{Total Constraint Functions}$ & $\textbf{29}$\\
\hline
\end{tabular}
\label{tab_aero_opt_summary_aircraft}
\end{table}

Next, we demonstrate the aircraft aerodynamic optimization skill.
The design variables include the angle of attack, the sectional CST coefficients, and the span, chord, twist, and sweep of each wing section, as in the wing agent, together with the tail pitch angle.
In addition to the lift and geometric constraints of the wing agent, the user can activate a pitching moment constraint, which trims the aircraft with the tail pitch angle, and a static stability margin constraint.
The pitching moment is computed about the center of gravity, which is located at 25\% of the mean aerodynamic chord (MAC) by default.
The static stability margin is defined as $SM=-\partial C_M/\partial C_L$, where $C_M$ is normalized by the MAC.
To compute it, the agent adds a second OpenMDAO scenario with the angle of attack perturbed by $0.1^\circ$ and evaluates $\partial C_M/\partial C_L$ by finite differences between the two scenarios.
This relatively large perturbation is chosen so that the resulting changes in $C_L$ and $C_M$ are well above the residual oscillations of the aircraft flow solutions.
For the same reason, $C_D$, $C_L$, and $C_M$ are averaged over the last 20\% of the flow iterations, because steady RANS solutions of complete aircraft with propellers often do not converge to machine precision.
When the stability constraint is active, the streamwise location of the center of gravity is added as a design variable and can move within $\pm5\%$ of the MAC.
An important feature of the aircraft optimization is that the CFD mesh is generated only once for the baseline aircraft and is never regenerated during the optimization.
Instead, every new design is obtained by deforming the baseline mesh using the junction blending method described in Sec.~\ref{sec_method_components}, which moves the mesh points near the wing--fuselage and tail--fuselage junctions along the updated intersection curves.
This keeps the mesh closed and of good quality at the component junctions even for simultaneous changes of the wing span, chord, sweep, twist, and tail pitch angle, while avoiding the cost and the potential failures of remeshing a complete aircraft at every design evaluation.
Because the blending is not included in the geometric derivatives, only the EGO optimizer is supported for the aircraft agent.

Figure~\ref{fig_result_aircraft_opt} shows an EGO-based aerodynamic optimization of a user-provided general-aviation aircraft at $Ma=0.15$ and an altitude of 3000~m.
The aircraft is based on the Cessna 172, whose OpenVSP geometry is downloaded and modified from the VSP Airshow repository.
The prompt prescribes the active design variables and their bounds, the lift, trim, stability margin, wing area, and same-profile constraints, and the EGO settings, including 200 initial DOE samples, 100 EGO iterations, a relaxed constraint tolerance of $10^{-2}$, and 40 multistart points for the expected-improvement search.
The resulting problem is summarized in Table~\ref{tab_aero_opt_summary_aircraft}, and the agent selects the \texttt{single-case-with-prereq} scenario to generate the mesh and run the optimization on the HPC system.
The optimized aircraft reduces the drag by 4.8\% while satisfying the lift, trim, stability margin, area, and volume constraints within the prescribed tolerance.
The optimizer reduces the chords along the entire span (Fig.~\ref{fig_result_aircraft_opt}h); because the wing area is kept at its baseline value, this corresponds to a larger span and aspect ratio (Figs.~\ref{fig_result_aircraft_opt}a and b).
It also introduces a negative twist of up to about $2.5^\circ$ near mid-span (Fig.~\ref{fig_result_aircraft_opt}f) and redistributes the spanwise lift toward the inboard sections (Fig.~\ref{fig_result_aircraft_opt}g).
This case shows that the trim and stability requirements of a complete aircraft, which are absent in the airfoil and wing agents, are handled through the same prompt-driven workflow, and that the user can tune the EGO settings directly through the prompt.

\subsection{Advanced capabilities with analysis and design reasoning}
\label{sec_results_advanced}

The workflows in Sec.~\ref{sec_results_core} demonstrate that the agents can reliably automate prescribed analysis and optimization tasks.
In practical aircraft design, however, engineers spend considerable effort on tasks that go beyond running a single prescribed workflow, such as judging whether a result is sufficiently accurate, deciding whether additional simulations are needed, quantifying design tradeoffs, and revising an optimization problem based on its outcome.
This subsection demonstrates that the proposed framework can also support these higher-level tasks.

As described in Sec.~\ref{sec_method_features}, these advanced tasks rely on expert-guided design reasoning: all simulations are executed deterministically through the predefined workflows, whereas the agent plans the cases, compares the results, and draws conclusions by following the expert-defined procedures in the playbook.
Accordingly, in this subsection, the figures that compare multiple cases are generated by the agent, whereas all single-case figures are produced by the deterministic post-processing described in Sec.~\ref{sec_method_components}.

\subsubsection{Mesh sensitivity analysis and experimental validation}
\label{sec_results_mesh_convg}

Unlike the cases in Sec.~\ref{sec_results_core}, a mesh sensitivity study cannot be completed by a single skill.
The agent must plan several meshes, run the corresponding simulations, read external reference data, create comparison plots that are not part of any predefined post-processing, and finally judge whether the results are mesh-converged.
Leaving these steps entirely to the agent's own knowledge would allow different runs to choose different mesh levels, plots, or convergence criteria.
Therefore, the agent follows the mesh sensitivity procedure in the playbook, which prescribes the scenario, the default number of mesh levels and refinement ratio, plots of the force coefficients against the cell count on a logarithmic axis, an overlay of the pressure profiles from all mesh levels, and the criterion for assessing convergence, i.e., whether each output approaches an asymptotic value with small and monotonic changes.
The agent's reasoning is thus confined to interpreting the user request and the reference data within this predefined procedure.

\begin{figure*}[!t]
  \centering
  \includegraphics[width=1.05\linewidth]{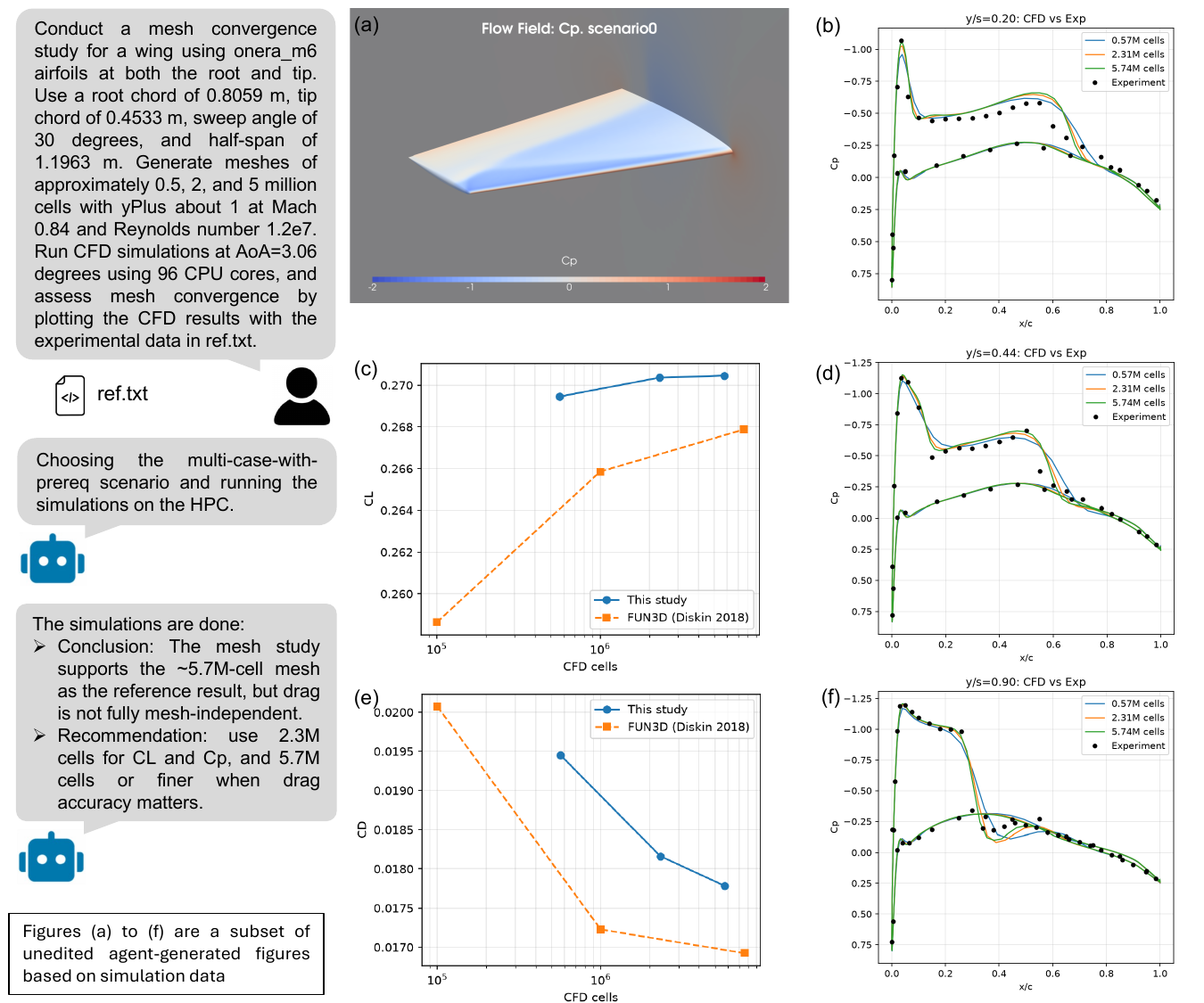}
  \caption{Mesh sensitivity analysis and experimental validation for the ONERA M6 wing initiated by a single prompt with a user-provided reference data file. Left: user--agent interaction. Right: agent-generated figures. (a) Pressure coefficient contour on the wing surface for the finest mesh. Comparison of the pressure profiles from three mesh levels with the experimental data~\cite{schmitt1979pressure} at the experimental spanwise stations of (b) 20\%, (d) 44\%, and (f) 90\%. Mesh convergence of (c) $C_L$ and (e) $C_D$ compared with the FUN3D results of \citet{diskin2018grid}. Figures (b)--(f) are generated by agent-written scripts and are therefore not deterministic. LLM: Claude-Sonnet-5.}
  \label{fig_result_mesh_convg}
\end{figure*}

Figure~\ref{fig_result_mesh_convg} shows a mesh sensitivity study for the ONERA M6 wing, a widely used transonic validation case, at $Ma=0.84$, $Re=1.2\times10^7$, and $\alpha=3.06^\circ$.
The prompt prescribes the wing geometry, three target mesh sizes of about 0.5, 2, and 5 million cells with $y^+\approx1$, and a reference file (\texttt{ref.txt}) to compare against.
This file is written in free-form text and contains the wing geometry and flow conditions, the experimental pressure coefficients at three spanwise stations~\cite{schmitt1979pressure}, and the FUN3D mesh convergence results of \citet{diskin2018grid}.
The agent retrieves the playbook, selects the \texttt{multi-case-with-prereq} scenario, and runs the mesh generation and CFD simulations for the three mesh levels on the HPC system.
It then parses the reference file and generates new comparison plots, overlaying the computed pressure profiles of all mesh levels on the experimental data (Figs.~\ref{fig_result_mesh_convg}b, d, and f) and plotting $C_L$ and $C_D$ against the cell count together with the FUN3D results (Figs.~\ref{fig_result_mesh_convg}c and e).
Note that, unlike Fig.~\ref{fig_result_mesh_convg}a, which is produced by the deterministic post-processing, Figs.~\ref{fig_result_mesh_convg}b--f are generated by scripts written by the agent itself; therefore, their appearance, e.g., layout, labels, and styling, is not deterministic and may differ between repeated runs, although the underlying data are produced deterministically by the workflows.
The computed pressure profiles agree well with the experiment, including the shock location at the outboard station, and the lift coefficient changes by less than 0.1\% between the two finest meshes, whereas the drag coefficient still changes by about 2\%, a trend also observed in the FUN3D results.
The computed $C_D$ is overall higher than that of FUN3D, which is likely because our simulations use a pressure-based compressible solver, whereas FUN3D uses a density-based solver with a shock-capturing scheme that is better suited for resolving the shocks on the wing.

The final summary returned by the agent goes beyond reporting the simulation results.
Based on the playbook criterion, the agent concludes that the finest mesh can serve as the reference result but that the drag is not yet fully mesh-independent, and it recommends the 2.3M-cell mesh for lift and pressure predictions and the 5.7M-cell mesh or finer when drag accuracy matters.
This is the kind of judgment that an engineer typically makes manually after a mesh study.
This case therefore demonstrates that, guided by developer-defined instructions, the agent can combine the predefined workflows with user-provided data to perform a validation study and provide an actionable recommendation, while the steps and criteria behind that recommendation remain fixed and reviewable.

\subsubsection{Rapid analysis of design tradeoffs}
\label{sec_results_design_change}

In early-stage design, engineers frequently ask ``what-if'' questions, e.g., how the aerodynamic performance changes if a certain geometric parameter is modified, and how this change trades one performance metric against another.
Answering such a question manually requires modifying the geometry for each design, regenerating the meshes, rerunning the simulations under consistent flow conditions, and then post-processing all the cases on the same plots, which typically takes considerable time and effort even for an experienced engineer.
With the proposed framework, the user can request such a study for any combination of the geometric parameters exposed by the skills, e.g., the span, chord, sweep, twist, dihedral, and sectional profiles of the wing or the relative position of the components, as well as any change of the flow conditions, in a single prompt.
The agent decomposes the request into a set of cases, executes all of them through the deterministic workflows, and generates comparison plots so that the user can quickly gain insight into the effect of the requested changes and the associated design tradeoffs.

\begin{figure*}[!t]
  \centering
  \includegraphics[width=1.05\linewidth]{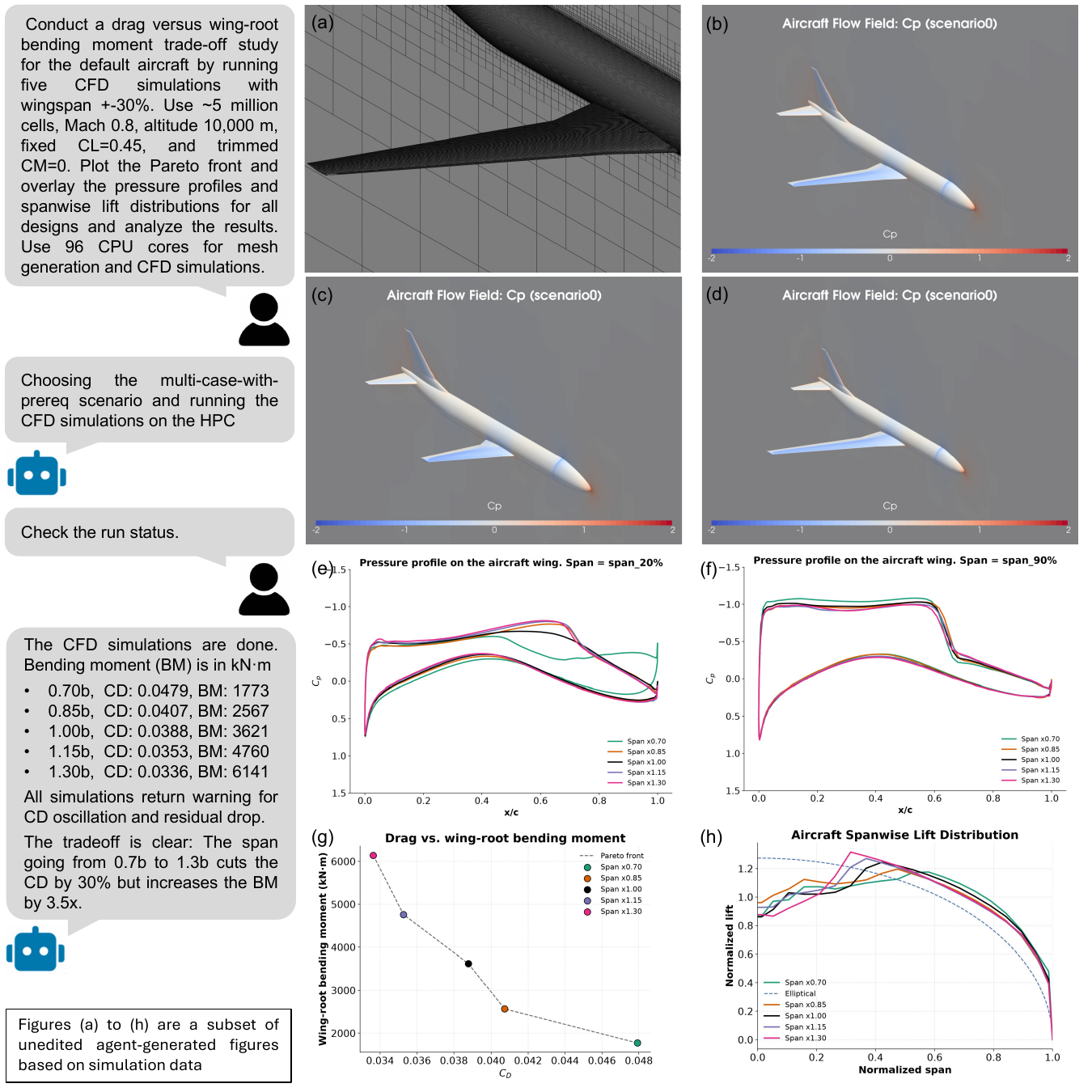}
  \caption{Drag versus wing-root bending moment tradeoff study for the default transport aircraft initiated by a single prompt. Left: user--agent interaction. Right: agent-generated figures. (a) Mesh near the wing of the baseline aircraft. Pressure coefficient contours of the aircraft with (b) 0.70, (c) 1.00, and (d) 1.30 times the baseline span. Comparison of the pressure profiles of the five designs at (e) 20\% and (f) 90\% span. (g) Trade-off of $C_D$ versus the wing-root bending moment. (h) Comparison of the spanwise lift distributions with the elliptical distribution. Figures (e)--(h) are generated by agent-written scripts and are therefore not deterministic. LLM: Claude-Sonnet-5.}
  \label{fig_result_design_tradeoff_737}
\end{figure*}

Figure~\ref{fig_result_design_tradeoff_737} demonstrates this capability for the default transport aircraft similar to Boeing 737 at $Ma=0.8$ and an altitude of 10,000~m, in which the user asks for a tradeoff study between the drag and the wing-root bending moment by varying the wingspan by $\pm30\%$, i.e., five designs with 0.70, 0.85, 1.00, 1.15, and 1.30 times the baseline span $b$.
The prompt prescribes a mesh of about 5 million cells and a fixed-lift and trimmed condition with $C_L=0.45$ and $C_M=0$, so that all five designs are compared at the same lift and trim state.
The agent selects the \texttt{multi-case-with-prereq} scenario, which generates the meshes for the five geometries and runs the five trimmed CFD simulations on the HPC system.
It then reports the drag coefficient and wing-root bending moment of all designs and, as requested, plots the trade-off and overlays their pressure profiles and spanwise lift distributions on the same plots (Figs.~\ref{fig_result_design_tradeoff_737}e--h).
Similar to Sec.~\ref{sec_results_mesh_convg}, Figs.~\ref{fig_result_design_tradeoff_737}a--d are produced by the deterministic post-processing, whereas Figs.~\ref{fig_result_design_tradeoff_737}e--h are generated by scripts written by the agent.
In addition, the agent reports a warning status for all five simulations due to the $C_D$ oscillation and the residual drop, following the convergence review in Table~\ref{tab_review_criteria}, so that the user is aware of these warnings before drawing conclusions from the results.

The comparison provides a clear design insight.
Increasing the span from $0.70b$ to $1.30b$ reduces the drag coefficient by 30\% but increases the wing-root bending moment by about 3.5 times (Fig.~\ref{fig_result_design_tradeoff_737}g).
The trade-off curve also shows diminishing returns: the drag reduction becomes smaller as the span increases, e.g., 15\% from $0.70b$ to $0.85b$ but only 4.8\% from $1.15b$ to $1.30b$, whereas the increment in the bending moment grows.
The pressure profiles at 90\% span nearly coincide for all designs, with the shock located at about 60\% chord (Fig.~\ref{fig_result_design_tradeoff_737}f), whereas at 20\% span the $0.70b$ design deviates noticeably from the others, with a weaker suction plateau and an incomplete pressure recovery toward the trailing edge (Fig.~\ref{fig_result_design_tradeoff_737}e).
The normalized spanwise lift distributions of the five designs also remain similar (Fig.~\ref{fig_result_design_tradeoff_737}h), indicating that the drag reduction is mainly caused by the reduction in induced drag with the larger span rather than by a redistribution of the spanwise loading or a change in the shock.
Although only the span is varied in this demonstration, the same prompt-based procedure applies to any other combination of supported geometric parameters and flow conditions, allowing the user to explore the design tradeoffs rapidly before committing to a formal optimization.

\subsubsection{Generation of training data for surrogate modeling}
\label{sec_results_gen_samples}

Surrogate models are widely used in aircraft design to replace expensive CFD simulations, e.g., for rapid design space exploration and uncertainty quantification.
A practical difficulty in building such a model is that the number of training samples required to achieve a target accuracy is generally unknown in advance.
Engineers therefore often train a surrogate with an initial sample set, evaluate its accuracy, add more samples, and repeat this process until the accuracy is acceptable, or they simply want to know the accuracy that a given number of samples can achieve.
This iterative process involves many CFD runs and repeated bookkeeping of the samples, and is thus tedious and error-prone when performed manually.
The proposed framework automates this process through two utility tools, \texttt{generate\_doe\_samples} and \texttt{train\_surrogate}, together with the corresponding procedure in the playbook.
The first tool generates sample points within the user-prescribed parameter bounds using either Latin hypercube or Halton sampling. 
The Halton sequence is used to enable incremental sampling, as larger sample sets retain all previous samples, allowing completed simulations to be reused.
The agent then converts all samples into cases of a multi-run scenario and submits them as a single job, so that all CFD simulations of a sample set are executed by one deterministic workflow.
After the simulations are completed, the agent collects the outputs into a training data file following the playbook, and the second tool trains a Kriging surrogate model for each output using SMT~\cite{bouhlel2019pythonsurrogate} and reports its leave-one-out root-mean-square error (RMSE) normalized by the sampled output range.
If the normalized RMSE is above the user target, the playbook directs the agent to generate additional Halton samples, run only the new samples, append their results to the existing training data, and retrain the surrogate; if the RMSE stops decreasing as samples are added, the agent reports a likely noise floor, e.g., due to solver convergence or mesh resolution, instead of adding more samples.

\begin{figure*}[!t]
  \centering
  \includegraphics[width=1.05\linewidth]{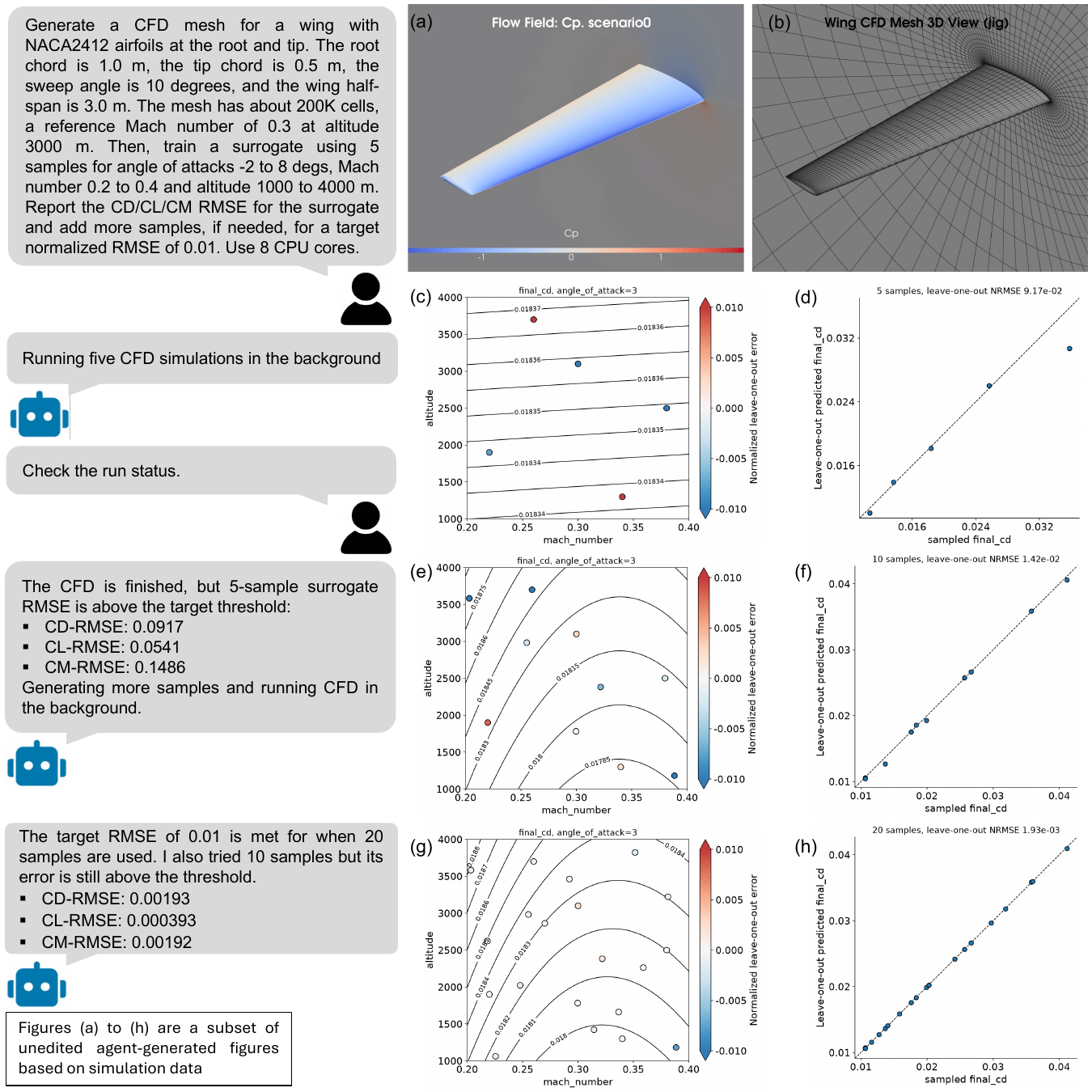}
  \caption{Adaptive generation of training data for surrogate modeling of a wing initiated by a single prompt. Left: user--agent interaction. Right: agent-generated figures. (a) Pressure coefficient contours and (b) CFD mesh of the wing. (c) Surrogate contours of $C_D$ at $\alpha=3^\circ$ and (d) leave-one-out predictions of $C_D$ for the surrogate trained with 5 samples. (e, f) and (g, h) The same plots for the surrogates trained with 10 and 20 samples, respectively. The circles in the contour plots denote the samples, colored by their normalized leave-one-out errors. Figures (c)--(h) are generated by agent-written scripts and are therefore not deterministic. LLM: Codex-5.6-Luna.}
  \label{fig_result_gen_samples}
\end{figure*}

Figure~\ref{fig_result_gen_samples} demonstrates this capability for a tapered and swept wing with NACA2412 sections.
The user requests a mesh of about 200K cells and a surrogate model of $C_D$, $C_L$, and $C_M$ with respect to the angle of attack ($-2^\circ$ to $8^\circ$), the Mach number (0.2 to 0.4), and the altitude (1000 to 4000~m), starting with 5 samples and adding more samples, if needed, to reach a target normalized RMSE of 0.01.
The agent generates the 5 samples and runs the corresponding CFD simulations as a single background job.
After the user queries the run status, the agent trains the surrogate models and reports that the normalized RMSEs for $C_D$, $C_L$, and $C_M$ are well above the target threshold. Following the playbook, the agent generates five additional samples, but the desired accuracy is still not achieved. The agent then generates 10 more samples and retrains the surrogate models using all 20 samples. This reduces the normalized RMSEs to 0.00193, 0.000393, and 0.00192, respectively, meeting the accuracy target for all three outputs.
The improvement is also evident in the agent-generated figures: with 5 samples, the leave-one-out predictions deviate noticeably from the sampled values and the $C_D$ contours show an almost linear dependence on the altitude (Figs.~\ref{fig_result_gen_samples}c and d), whereas with 20 samples, the predictions collapse onto the diagonal and the contours capture the nonlinear dependence of $C_D$ on both the Mach number and the altitude (Figs.~\ref{fig_result_gen_samples}g and h).

This case highlights two aspects of the framework.
First, it automates a many-case task that adapts to its own results: the user only prescribes the parameter ranges and the accuracy target, while the agent decides, based on the playbook, whether more samples are needed and reuses all previously completed simulations.
Second, the same procedure can be used simply to quantify the accuracy achievable with a given number of samples, which provides the user with a practical estimate of the computational cost required for a surrogate model before committing to a large sampling campaign.

\subsubsection{Evaluate the impact of geometry parameterization complexity}
\label{sec_results_eval_dv}

The optimization cases demonstrated above use a fixed formulation prescribed by the user.
In practice, however, the formulation of an optimization problem is itself a design decision, and one of the most common questions is how much design freedom is needed.
Too few design variables may limit the achievable improvement, whereas too many design variables increase the computational cost and the risk of convergence difficulties without necessarily providing additional benefit.
Answering this question requires reformulating the optimization problem several times with progressively finer geometry parameterizations, running all the optimizations under otherwise identical settings, and comparing the results, which is a tedious process when performed manually.
The framework supports this task through the corresponding procedure in the playbook.
The agent first identifies the design variables supported by the optimization skill and then adds them gradually such that the design space of each case contains that of the previous case, e.g., from a few global variables such as twist and planform variables, to the addition of shape variables, and finally to more spanwise sections.
The baseline geometry, mesh density, objective, constraints, and optimizer settings are kept identical or consistent across all cases, so that only the number of design variables changes.
After each optimization, the agent checks the convergence, optimality, and feasibility, compares only the valid cases, and identifies the smallest set of design variables that captures most of the improvement.

\begin{figure*}[!t]
  \centering
  \includegraphics[width=1.05\linewidth]{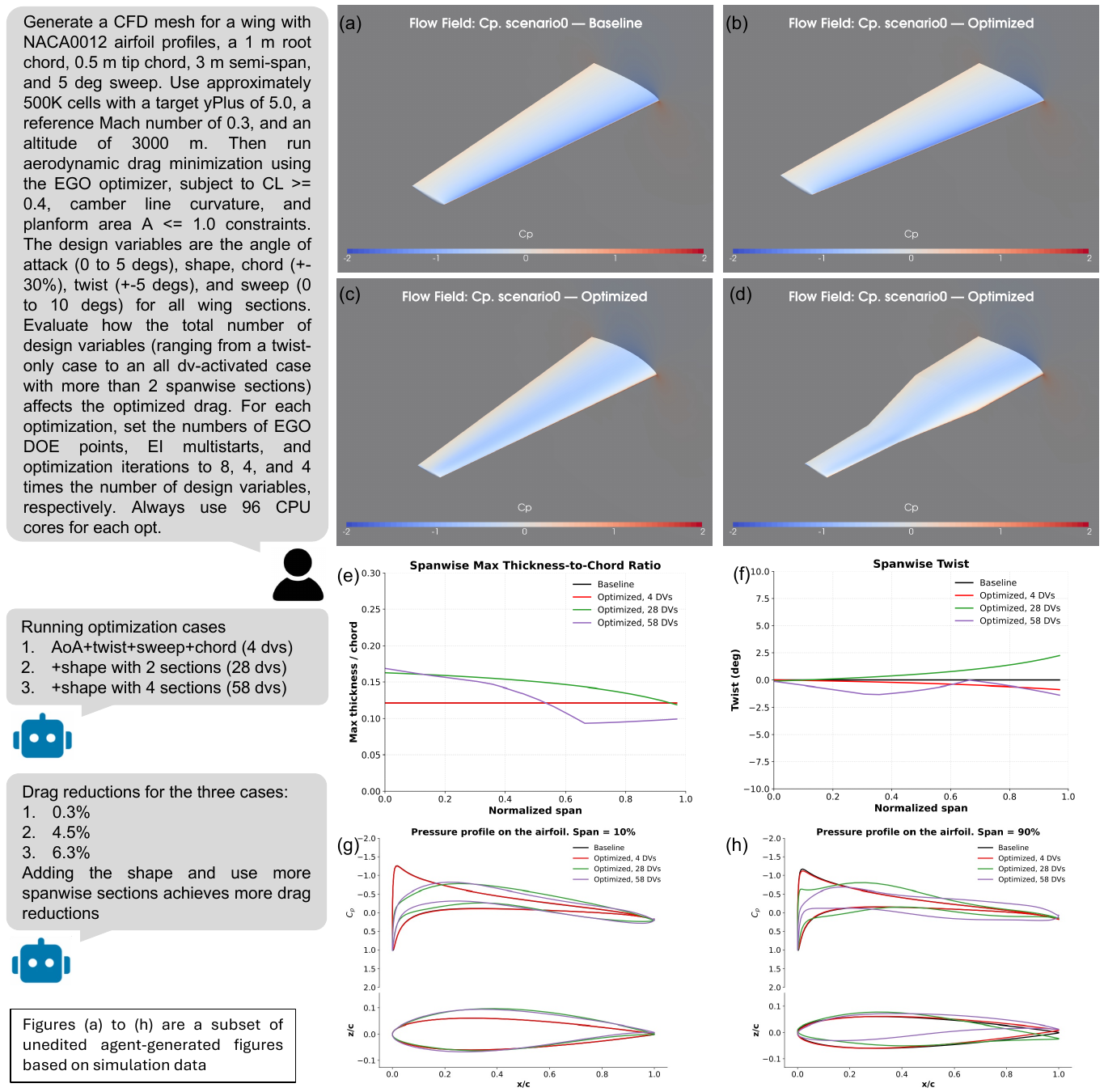}
  \caption{Evaluation of the impact of geometry parameterization complexity on wing aerodynamic optimization initiated by a single prompt. Left: user--agent interaction. Right: agent-generated figures. Pressure coefficient contours of (a) the baseline wing and the optimized wings with (b) 4, (c) 28, and (d) 58 design variables. Comparison of the three optimizations: spanwise distributions of the (e) maximum thickness-to-chord ratio and (f) twist, and pressure and airfoil profiles at (g) 10\% and (h) 90\% span. Figures (e)--(h) are generated by agent-written scripts and are therefore not deterministic. LLM: Claude-Sonnet-5.}
  \label{fig_result_eval_dv}
\end{figure*}

Figure~\ref{fig_result_eval_dv} demonstrates this capability using a tapered and swept wing with NACA0012 airfoil profiles, a 1~m root chord, a 0.5~m tip chord, a 3~m semi-span, and a 5$^\circ$ sweep at $Ma=0.3$ and an altitude of 3000~m.
The user prescribes a mesh of about 500K cells, the EGO optimizer, the lift ($C_L \geq 0.4$), camber line curvature, and planform area constraints, and the candidate design variables, i.e., the angle of attack and the shape, chord, twist, and sweep of all sections, and then asks the agent to evaluate how the total number of design variables affects the optimized drag.
Because the cost of EGO grows with the dimension of the design space, the user also specifies the numbers of DOE points, EI multistarts, and optimization iterations as 8, 4, and 4 times the number of design variables, respectively.
Note that the user does not specify the individual optimization problems.
The agent retrieves the playbook and follows the instructions and sets up three optimizations: (1) angle of attack, twist, sweep, and chord (4 design variables), (2) the addition of shape variables with two sections (28 design variables), and (3) the addition of shape variables with four sections (58 design variables), and it runs them on the HPC system.
After the optimizations are completed, the agent checks their convergence, optimality, and feasibility, and reports drag reductions of 0.3\%, 4.5\%, and 6.3\%, respectively.
Finally, the agent concludes that incorporating shape design variables and increasing the number of spanwise sections lead to greater drag reduction, demonstrating that increased design freedom enables lower drag coefficients.
The agent-generated comparison plots support this conclusion: without shape variables, the optimizer can only adjust the angle of attack and the global twist, sweep, and chord, so the sectional thickness-to-chord ratio and pressure profiles remain nearly identical to the baseline (Figs.~\ref{fig_result_eval_dv}e, g, and h).
Once the shape design variables are activated, the optimizer modifies the airfoil sections to weaken the leading-edge suction peak. Increasing the number of spanwise sections to four provides additional design freedom to fine-tune the spanwise thickness and twist distributions, resulting in the largest drag reduction.

This case demonstrates that the agent can reformulate an optimization problem, rather than only execute a prescribed one, and answer a common design question that otherwise requires multiple manually configured optimizations.
Because the reformulation follows the expert-defined procedure in the playbook, the resulting comparison is consistent, i.e., the design spaces are nested, and all other settings are kept consistent, which is essential for drawing a valid conclusion about the required design freedom.

\subsubsection{Verify coarse-mesh optimization results using refined meshes}
\label{sec_results_opt_verify}

Aerodynamic shape optimization typically requires hundreds of CFD evaluations, particularly when a gradient-free optimizer such as EGO is used.
To keep the computational cost affordable, the optimization is therefore often performed on a relatively coarse mesh, e.g., with wall functions instead of a fully resolved boundary layer.
However, the discretization error of a coarse mesh can be comparable to the design improvement itself, so a drag reduction obtained on a coarse mesh is not necessarily retained on a finer mesh.
A common practice is to re-evaluate the baseline and optimized designs on a refined mesh after the optimization, which requires extracting the optimized design variables, regenerating the meshes for both designs, rerunning the simulations under the same conditions, and comparing the results with those of the optimization, which is tedious and error-prone when performed manually.
The framework supports this task through the corresponding procedure in the playbook.
The agent first reads the baseline and optimized design variables from the completed optimization and then prepares the meshes for both designs; if the user requests finer meshes without specifying a refinement factor, the playbook directs the agent to propose a mesh with about 10 times more cells and ask the user to confirm.
Both designs are then simulated on the refined meshes under the same operating conditions, with fixed-lift simulations used when needed to match the optimization constraints.
Finally, the agent compares the baseline-to-optimized change in the objective and the constraint satisfaction with the original coarse-mesh results and reports how the mesh refinement changes the conclusion of the optimization.

\begin{figure*}[!t]
  \centering
  \includegraphics[width=1.05\linewidth]{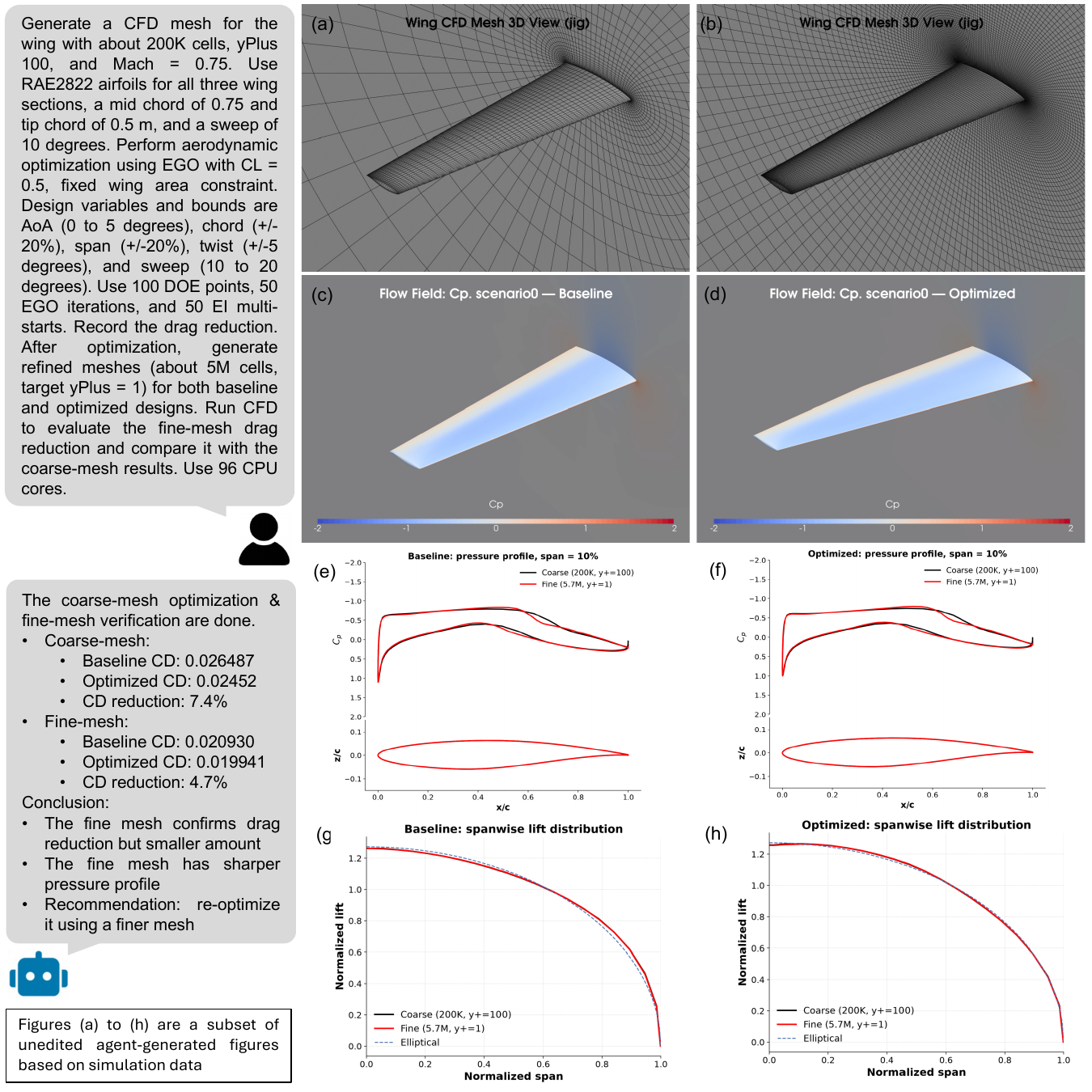}
  \caption{Verification of a coarse-mesh EGO-based wing aerodynamic optimization using refined meshes initiated by a single prompt. Left: user--agent interaction. Right: agent-generated figures. Three-dimensional views of the baseline wing with the (a) coarse mesh of about 200K cells and $y^+\approx100$ and (b) fine mesh of about 5.7M cells and $y^+\approx1$. Pressure coefficient contours of the (c) baseline and (d) optimized wings on the coarse mesh. Comparison of the coarse- and fine-mesh pressure profiles at 10\% span for the (e) baseline and (f) optimized wings, and the corresponding spanwise lift distributions for the (g) baseline and (h) optimized wings. Figures (e)--(h) are generated by agent-written scripts and are therefore not deterministic. LLM: Claude-Sonnet-5.}
  \label{fig_result_opt_verify_fine_mesh}
\end{figure*}

Figure~\ref{fig_result_opt_verify_fine_mesh} demonstrates this capability using a three-section wing with RAE2822 sections, a mid chord of 0.75~m, a tip chord of 0.5~m, and a sweep angle of $10^\circ$ at $Ma=0.75$.
The user requests an EGO-based aerodynamic optimization on a coarse mesh of about 200K cells with $y^+\approx100$, subject to a lift constraint of $C_L=0.5$ and a fixed wing area constraint.
The design variables are the angle of attack ($0^\circ$ to $5^\circ$), the chord ($\pm20\%$), the span ($\pm20\%$), the twist ($\pm5^\circ$), and the sweep ($10^\circ$ to $20^\circ$), and the EGO settings are 100 DOE points, 50 infill iterations, and 50 EI multistarts.
In the same prompt, the user asks the agent to generate refined meshes of about 5 million cells with $y^+\approx1$ for both the baseline and optimized designs after the optimization, evaluate the fine-mesh drag reduction, and compare it with the coarse-mesh result.
The agent first runs the coarse-mesh optimization on the HPC system (Figs.~\ref{fig_result_opt_verify_fine_mesh}a, c, and d), which reduces the drag coefficient by 7.4\%.
It then retrieves the playbook, reads the baseline and optimized design variables from the completed optimization, generates the fine meshes with about 5.7M cells for both designs (Fig.~\ref{fig_result_opt_verify_fine_mesh}b shows the baseline), and runs the corresponding CFD simulations under the same flow conditions at a fixed lift of $C_L=0.5$, consistent with the lift constraint of the optimization.
On the fine mesh, the drag coefficient decreases by only 4.7\%.
Following the playbook, the agent compares the two sets of results and concludes that the fine mesh confirms the drag reduction of the optimized design but with a smaller magnitude, and recommends re-optimizing the wing on a finer mesh if a more accurate estimate of the achievable improvement is required.

The agent-generated comparison plots explain this discrepancy.
The spanwise lift distributions obtained on the coarse and fine meshes are nearly identical for both designs, and the optimized design moves the lift distribution closer to the elliptical distribution, reducing the outboard loading of the baseline wing (Figs.~\ref{fig_result_opt_verify_fine_mesh}g and h).
This indicates that the coarse mesh adequately captures the spanwise loading, and thus the reduction in induced drag achieved through the planform and twist changes.
In contrast, the pressure profiles show that the fine mesh resolves a sharper shock and pressure recovery on the upper surface near 55\%--60\% chord, which the coarse mesh smears over a wider chordwise region (Figs.~\ref{fig_result_opt_verify_fine_mesh}e and f).
Together with the wall-function treatment of the boundary layer on the coarse mesh, this difference in the shock resolution likely explains why the absolute drag coefficients on the coarse mesh are about 23\%--27\% higher than those on the fine mesh and why the drag reduction, which partly results from changes in the shock, is overestimated on the coarse mesh.

This case demonstrates that the agent can assess the credibility of an optimization result, rather than only report it, by combining a completed optimization with additional high-fidelity simulations in a single prompt.
Because the verification follows the expert-defined procedure in the playbook, the baseline and optimized designs are always re-evaluated on consistent meshes and operating conditions, so that the reported difference between the coarse- and fine-mesh results reflects the mesh resolution rather than an inconsistent setup.
The same procedure also applies to other verification requests supported by the playbook, e.g., re-evaluating the optimized design with a different turbulence model or verifying aerostructural optimizations with refined CFD and FEA meshes.

\section{Conclusions}
\label{sec_conclusion}

This paper presented a trustworthy agentic AI framework for high-fidelity aircraft aerodynamic and aerostructural design.
Rather than granting the agent open-ended freedom to edit configuration files, write scripts, and devise its own correction strategies, the framework bounds agent behavior through four principles: narrowly scoped agents for specific design tasks, strictly constrained agent actions, robust review and correction mechanisms, and fully transparent and reproducible workflows.
In implementation, the LLM is responsible only for selecting the agent, skill, and scenario, parsing the input parameters from the user prompt, and following predefined recovery instructions, whereas all remaining operations are executed deterministically through MCP tools with predefined inputs and outputs.
Every workflow is recorded as explicit bash scripts and state files that users can inspect, rerun, and reuse outside the agent environment.

The evaluation results show that this design makes agent behavior highly reliable and reproducible.
In 50 repeated runs of the same prompt, the airfoil, wing, and aircraft agents reproduced the reference force coefficients to six significant digits with success rates of 100\%, 100\%, and 94\%, respectively.
In 50 CFD simulations with unique wing geometries and flow conditions, all ten tested web-hosted LLMs from three providers achieved 100\% success rates, and locally hosted LLMs with approximately 30 billion parameters achieved comparable reliability, enabling fully offline execution for applications involving proprietary or export-controlled data.
Because the workflow logic, solver knowledge, and correction procedures are encoded in the framework rather than in the LLM context, a typical prompt-to-result workflow costs only a few cents, and the token usage grows only moderately as the number of simulations increases.

The framework was demonstrated on a broad range of analysis, design, and optimization tasks involving airfoils, wings, and customized full aircraft configurations, each initiated by a single natural-language prompt.
The core capabilities include multi-case CFD simulations across incompressible to supersonic flow regimes, coupled aerostructural simulations with stiffened wingboxes, gradient-based and EGO-based aerodynamic shape optimizations, multipoint aerostructural optimization with simultaneous shape and structural sizing, and trimmed analysis and optimization of complete aircraft configurations with stability constraints.
Building on these deterministic workflows, the agent also performed higher-level design tasks guided by expert-defined playbooks, including mesh sensitivity analysis with experimental validation, rapid analysis of design trade-offs, adaptive generation of surrogate-model training data, assessment of geometry parameterization complexity, and verification of optimized designs with refined meshes.
In these tasks, the agent decided which cases to run, compared the results, and drew engineering conclusions, while every simulation and its associated data were still produced by the same deterministic workflows.

The constrained design also has limitations.
New capabilities must be explicitly implemented as agents, skills, and scenarios by developers; failure modes not covered by the predefined recovery instructions are reported rather than automatically resolved; and the agent-generated comparison plots and conclusions in the advanced tasks are not fully deterministic.
We consider these tradeoffs worthwhile for high-consequence engineering design, in which reliability, verifiability, and controlled execution are more important than unrestricted flexibility.
Future work will extend the framework to additional disciplines, fidelity levels, and in-house design tools, and expand the playbooks to support more advanced design reasoning.
The proposed framework is publicly available, and we expect that its design principles can be applied to build trustworthy agents for other high-fidelity engineering design workflows.

\section{Acknowledgments}

This material is based upon work supported by the National Science Foundation under Grant Number 2541867. 
This work used the Stampede~3 supercomputer at Texas Advanced Computing Center
through allocation ATM-140019 from the Advanced Cyberinfrastructure Coordination Ecosystem:
Services \& Support (ACCESS) program, which is supported by U.S. National Science Foundation
grants \#2138259, \#2138286, \#2138307, \#2137603, and \#2138296. 
Portions of this manuscript benefited from the use of artificial intelligence tools, which were used primarily to improve readability, grammar, and clarity of language. All intellectual content, analysis, and conclusions remain solely the work of the authors.

\bibliography{refs}

\end{document}